\documentclass{article}

\usepackage[T1]{fontenc}
\usepackage{research_preprint,times}

\usepackage{amsmath,amsfonts,bm}

\def\eqref#1{equation~\ref{#1}}

\def\1{\bm{1}}

\DeclareMathAlphabet{\mathsfit}{\encodingdefault}{\sfdefault}{m}{sl}
\SetMathAlphabet{\mathsfit}{bold}{\encodingdefault}{\sfdefault}{bx}{n}

\newcommand{\OutputHeadShare}{99.22\%}
\newcommand{\InputEmbeddingShare}{0.70\%}

\newcommand{\NaturalGapSpearman}{0.641}

\newcommand{\NegativeFeedbackCount}{60/60}
\newcommand{\NetGainCount}{58/60}
\newcommand{\MatchedQSpearman}{0.986}
\newcommand{\FixedBetaOneUpperDecline}{40/40}
\newcommand{\FixedBetaTwoUpperDecline}{34/40}

\newcommand{\ExternalUpperStages}{2/2}
\newcommand{\QLoadIncrease}{38/40}
\newcommand{\QDefectIncrease}{38/40}
\newcommand{\QPairingProtective}{40/40}
\newcommand{\QGapDecline}{34/40}
\newcommand{\QLogLoadMedian}{0.079}
\newcommand{\QLogDefectMedian}{0.603}
\newcommand{\QLogPairingMedian}{-0.998}
\newcommand{\QLogGapMedian}{-0.190}

\newcommand{\FreshTargetPositions}{97,920}
\newcommand{\FreshValidationSequences}{384}
\newcommand{\ContinuationPositions}{2.09 million}
\newcommand{\FreshCalibrationSlope}{1.004}
\newcommand{\FreshCalibrationCCC}{0.9999}
\newcommand{\FreshIdentityMAE}{0.022}
\newcommand{\LongEndpointMedian}{0.1068}

\newcommand{\LongTailSignedMedian}{32.95\%}
\newcommand{\LongLateHalfMedian}{9.90\%}

\newcommand{\TrimOneSignedRetained}{68.41\%}
\newcommand{\TrimFiveSignedRetained}{55.82\%}

\newcommand{\SelectiveRepairSeventyFaultMean}{2.3362}

\newcommand{\SelectiveRepairSeventyMean}{0.01051}

\newcommand{\SelectiveRepairSeventyFraction}{99.52\%}
\newcommand{\SelectiveRepairOneBFaultMean}{0.1297}

\newcommand{\SelectiveRepairOneBMean}{0.01082}

\newcommand{\SelectiveRepairOneBFraction}{92.45\%}

\newcommand{\DirectionUpperMedian}{1.3887}
\newcommand{\DirectionLowerMedian}{0.1246}
\newcommand{\DirectionRandomMedian}{0.00773}

\newcommand{\DirectionRetentionMedian}{2.318}
\newcommand{\GapPeakShift}{0.25}
\newcommand{\GapPeakShiftPrevalence}{3/4}
\newcommand{\KernelForcingSpearman}{0.744}

\newcommand{\SystemSensitivityComparisons}{24/24}
\newcommand{\SystemSensitivityMedianReduction}{99.760\%}
\newcommand{\SystemSensitivityMinimumReduction}{98.427\%}

\usepackage{hyperref}
\hypersetup{hidelinks,
pdftitle={Newer Is Not Always Better: The Joint Role of AdamW Moment Histories},
pdfauthor={Mingyu Gao, Changhong Cai, Yijun Liu, Qingfu Zhu, Wanxiang Che},
pdfsubject={AdamW moment histories, history coverage, and selective checkpoint recovery},
pdfkeywords={AdamW, optimization, training recovery, selective checkpointing}}
\usepackage{url}
\usepackage{graphicx}
\usepackage{booktabs}
\usepackage{tabularx}
\usepackage{amsmath,amssymb,amsthm}
\usepackage{microtype}
\usepackage{xcolor}
\usepackage{enumitem}
\usepackage{multirow}
\usepackage{placeins}
\usepackage{flafter}
\usepackage{float}
\newcommand{\Deltam}{\Delta_m}
\newcommand{\Deltav}{\Delta_v}
\newcommand{\tavg}{\overline{\Delta\mathrm{NLL}}_{0:128}}

\newcommand{\fullfigure}[3]{  \begin{figure}[H]
    \centering
    \includegraphics[width=\linewidth]{#1}
    \caption{#2}
    \label{#3}
  \end{figure}}

\title{Newer Is Not Always Better:\\The Joint Role of AdamW Moment Histories}
\author{%
\large Mingyu Gao\textsuperscript{1},\quad Changhong Cai\textsuperscript{2},\quad Yijun Liu\textsuperscript{1}\\[3pt]
\large Qingfu Zhu\textsuperscript{1},\quad Wanxiang Che\textsuperscript{1,*}\\[6pt]
\normalsize\textsuperscript{1}Harbin Institute of Technology\\
\normalsize\textsuperscript{2}Dalian University of Technology\\[5pt]
\small\texttt{2023112968@stu.hit.edu.cn,\quad 2700365806@qq.com}\\
\small\texttt{\{yijunliu,qfzhu,car\}@ir.hit.edu.cn}\\[3pt]
\small\textsuperscript{*}Corresponding author: Wanxiang Che
}


\begin{document}
\raggedbottom
\maketitle

\begin{abstract}
A full AdamW checkpoint stores the model weights and two running averages:
one of past gradients and one of their squares. Which of these two moments
can we leave out and rebuild after recovery?
We find that keeping the second moment lets us rebuild the first during
ordinary training. To see why the choice matters, we vary the two
histories independently at fixed current weights and training settings.
Replacing an older first moment with a newer one can make recovery much worse if the second
moment stays old. The reason is that the second moment may not yet
include the gradients that the newer first moment uses. This
\emph{history coverage} explains the asymmetry and suggests how to repair
a mismatch. Under shared future gradients, we show why losing the
second moment costs more recovery information. A separate local
analysis bounds the loss effect of a full first-moment reset when the
branches follow their own gradients. These results motivate
\textsc{Rebuild\_M}: keep the second moment and rebuild the first.
In native OLMo-2 1B and 7B recovery, it saves one third of the
checkpoint payload while keeping validation loss close to full-state
recovery, including after repeated
interruptions.
\end{abstract}

\section{Introduction}

To resume AdamW training after an interruption, a full checkpoint saves
the model weights and two optimizer tensors, the first moment $m$ and
the second moment $v$, each with one entry per weight
\citep{kingma2015adam,loshchilov2019decoupled}. At the same storage
precision, leaving out either tensor saves the same amount. But what does
each choice cost once training resumes? We ask which history is worth storing and which
can be rebuilt from the gradients that arrive after recovery.

Our answer is to keep the second moment and rebuild the first. We call
this policy \textsc{Rebuild\_M}. In disk-only recovery of native OLMo-2
1B and 7B training, it saves one third of the checkpoint payload---about
29 GB per 7B checkpoint---and
keeps validation loss close to \textsc{Full}, which restores both moments.
The training algorithm stays the same: only the state saved and loaded
at an interruption changes.

Why is this choice not obvious? AdamW uses the first moment as a
running average of gradients and the second moment to scale that average
coordinate by coordinate. These histories normally grow together. To
learn whether their value can be judged separately, we change where
each moment comes from without changing the current model weights.
In a 34M model, a pair of moments taken 16 updates earlier gives a
validation loss gap to full recovery of $0.0053$ nats/token, averaged
over the first 128 updates and eight source checkpoints. Keep that
same older $v$ and swap in the current $m$, and the gap
rises to $2.54$ (Figure~\ref{fig:counterexample}). How the two histories
fit together matters more than freshness alone.

The example separates two questions. First, which pairings keep the
update well scaled? History coverage gives a constraint and a way to
repair a mismatched pair. Second, among states that satisfy the
constraint, which choice retains information that is hard to rebuild?
We compare the two one-moment choices under shared future gradients,
then analyze how a full first-moment reset affects loss when each branch
follows its own gradients. This distinction leads to the checkpoint
rule, whose storage--quality trade-off we test under actual interruptions.

\section{Recovery Depends on How the Histories Are Paired}
\label{sec:setup}
\label{sec:compatibility}

To decide which history can be left out, we first ask whether the
effect of refreshing the first moment depends on the second moment paired
with it. Ordinary training cannot isolate this: both moments change
as new gradients arrive. We therefore take each moment independently
from a selected time on the same training run. The model weights,
optimizer clock, schedule, random state, and future batches stay
fixed at the recovery point. After the swap, each branch trains at
its own weights. A pair of older moments is thus used with the
\emph{current} weights; this is not a rollback of the whole checkpoint.

\begin{figure}[!htbp]
\centering
\includegraphics[width=\linewidth]{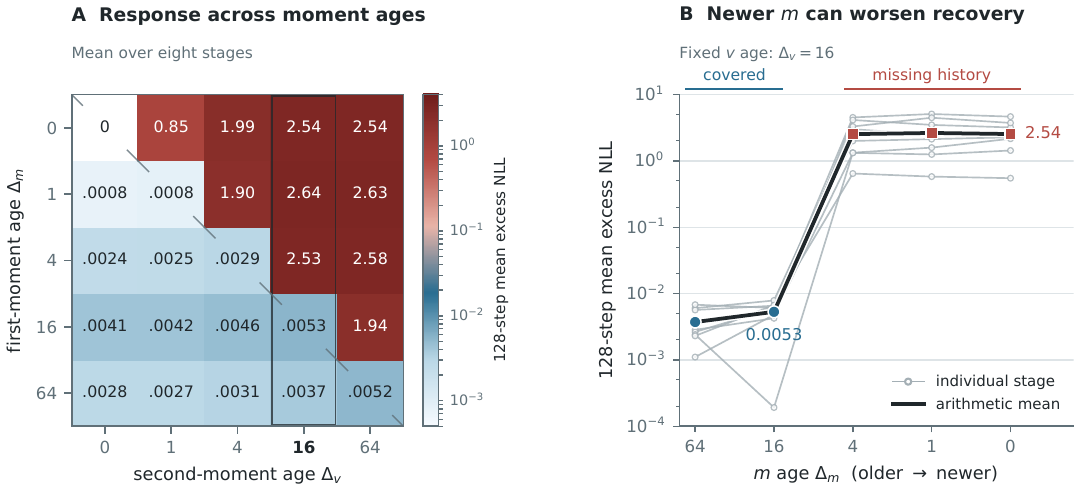}
\caption{\textbf{Refreshing only the first moment can hurt recovery.}
Left: signed NLL minus \textsc{Full}, time-averaged over the first 128
updates and averaged across eight stages of a 34M run (nats/token), varying
the source ages of the two moments at fixed current weights.
Right: fix the second moment at age 16 and vary the first moment.
Moving the first moment from age 16 to age 0 raises the mean from
$0.0053$ to $2.54$. Ages describe where a moment was taken from, not
time after recovery. Both panels use logarithmic displays; the zero
reference cell is uncolored.}
\label{fig:counterexample}
\end{figure}

\paragraph{A newer first moment can make an older pair worse.}
Figure~\ref{fig:counterexample} shows the full source-age grid behind
the example in the introduction. The contrast holds the age of the
second moment fixed and changes only the source of the first. We measure
loss by negative log-likelihood (NLL) per token and compare it
with \textsc{Full} at the same update on the same evaluation tokens.
A positive gap means worse recovery. For the source-age grids, we
average the signed gaps over the first 128 updates
(Appendix~\ref{app:pairing-definitions}).

\begin{figure}[H]
\centering
\includegraphics[width=\linewidth]{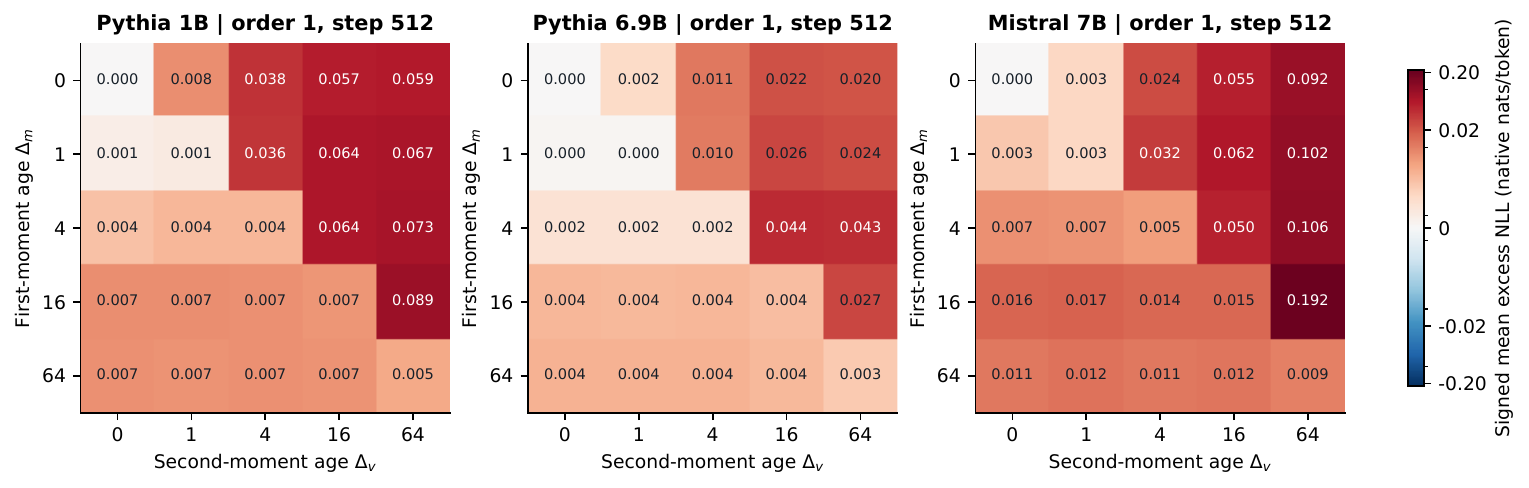}\\[4pt]
\includegraphics[width=\linewidth]{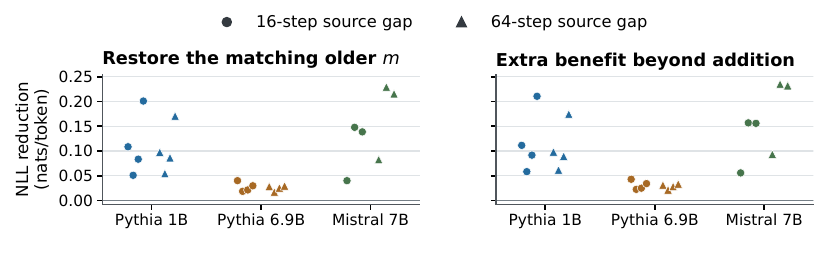}
\caption{\textbf{The same pairing pattern appears across models.}
Top: source-age grids at step 512 on data order 1; the upper triangle
pairs a newer first moment with an older second moment. Color shows
signed NLL minus \textsc{Full}, averaged over the first 128 updates,
on a symmetric-log scale (linear within $\pm0.005$).
Bottom left: the gain from replacing the new $m$ with the matching old
$m$ while holding old $v$ fixed. Bottom right: the gain from matching
beyond the sum of the two individual swaps. Both contrasts use the
same 128-update means (nats/token); positive values indicate gains.
Circles and triangles show source ages 16 and 64.
See Appendix~\ref{app:pairing-definitions} for the exact contrasts.}
\label{fig:cross-scale}
\end{figure}

\paragraph{The effect depends on the pairing, not just the age.}
The crossed comparison asks whether the effect of changing one moment
is the same when the other moment changes. It is not. The large
responses tend to occur when the first moment is newer than the second;
the reverse ordering is generally milder. Figure~\ref{fig:cross-scale}
shows this pattern when we build local moment histories from pretrained
Pythia-1B/6.9B and Mistral-7B weights
\citep{biderman2023pythia,jiang2023mistral}. In all 16 tested
Pythia comparisons and all six Mistral comparisons at source ages
16 and 64, restoring the older matching first moment improves on the
mismatch. The benefit of keeping the two histories matched is also
larger than predicted by adding the effects of changing them separately.
Independent small-model runs give the same pattern. Response sizes
vary across settings; the recurring result is the asymmetry.
Appendices~\ref{app:independent-histories} and~\ref{app:profiles}
give the comparisons, and Table~\ref{tab:pythia-transport} reports
the cross-scale profile correlations.

These results change how we evaluate checkpoint contents: the value of
one history depends on what is available alongside it. What is missing
when a newer first moment is paired with an older second moment?

\section{Why Some History Pairings Hurt Recovery}
\label{sec:mechanism}

\paragraph{The second moment needs to account for the gradients used by the first.}
Consider a single coordinate. The first moment is a weighted sum of past gradients; the
second is a weighted sum of their squares. If $m$ comes from an earlier
time on the same run, every gradient that contributed to it is also
represented in $v$. We call this \emph{history coverage}. For the
zero-initialized moments before bias correction, a first moment from
step $s$ and a second moment from step $r$ on that run satisfy
\begin{equation}
 m_s^2\le C_{s,r}v_r \qquad (s\le r),
 \label{eq:coverage}
\end{equation}
where the bound depends on the decay rates, the history length $s$, and the source gap, not the
sizes of the individual gradients. This follows from a weighted
Cauchy--Schwarz inequality (Appendix~\ref{app:coverage}).
If the first moment comes from a later step, a gradient can change
$m$ without contributing to $v$. The same type of amplitude-independent
bound is then unavailable.

\begin{figure}[H]
\centering
\includegraphics[width=\linewidth]{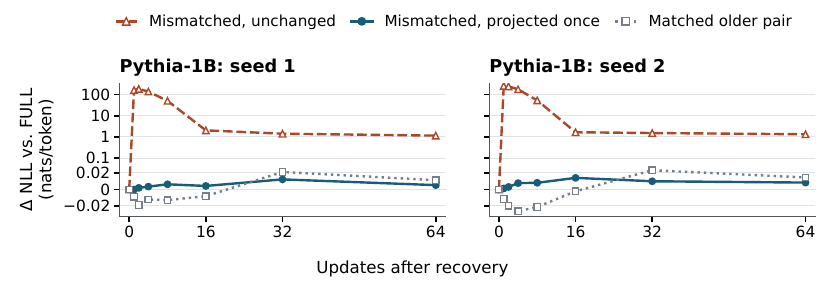}
\caption{\textbf{Repairing the first moment removes most of the excess loss from a mismatch.}
Two Pythia-1B runs at source step 512. The mismatch pairs current $m$ with $v$
from 64 updates earlier; the repair keeps this $v$ and clips only the
violating coordinates of $m$. The matched older pair takes both moments
from 64 updates earlier. Points show signed NLL minus \textsc{Full}
on the same 48 validation sequences. The loss axis is symmetric-log,
linear within $\pm0.02$ nats/token.}
\label{fig:repair-main}
\end{figure}

\paragraph{From a history relation to a state we can repair.}
The same-source case gives a convenient test on the restored tensors.
Let $\beta_1$ and $\beta_2$ be the decay rates of the first and second
moments. For $q=\beta_1^2/\beta_2<1$, moments from the same source satisfy
\begin{equation}
 m_i^2\le Cv_i,\qquad C=\frac{(1-\beta_1)^2}{(1-\beta_2)(1-q)}
 \quad\text{(each coordinate)}.
 \label{eq:recovery-envelope-main}
\end{equation}
Once the state meets this constraint, subsequent ordinary moment updates preserve it
(Appendix~\ref{app:application-envelope}).
The gap-dependent bound in Equation~\ref{eq:coverage} applies to
covered histories from different times; the same-source constraint
is the one we use to construct a recovery state. This gives a direct
test: keep $v$ and clip the magnitude of $m_i$ to $\sqrt{Cv_i}$ only
where the constraint is violated, keeping its sign. In two mismatched
Pythia-1B recoveries, this repair reduces the 64-update mean NLL gap
from $19.41$ to $0.0074$ and from $24.32$ to $0.0096$ nats/token.
It leaves intact and matched older controls unchanged
(Figure~\ref{fig:repair-main}; Appendix~\ref{app:application-envelope}).

The bound also predicts greater sensitivity among covered pairs when
$q$ crosses one. Raising $q$ from $0.95$ to $1.05$ increases the measured
response under both decay-rate changes in the 70M test and at both
checkpoints in a separate Pythia-1B test (Figure~\ref{fig:q-prediction}).

\subsection{How an update affects the rest of training}
\label{sec:dynamics}
\begin{figure}[!t]
\centering
\includegraphics[width=\linewidth]{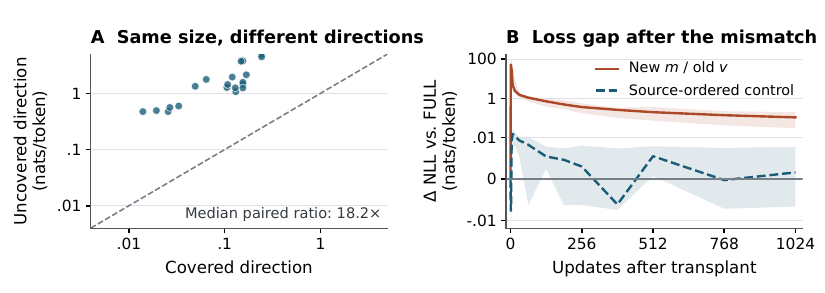}
\caption{\textbf{Direction and persistence both matter after recovery.}
Left: 20 matched, equal-size perturbations of the output head; both
axes report the 128-update time mean of absolute NLL differences from
the matched reference. The diagonal marks equal responses.
Right: median and full range of signed NLL gaps to \textsc{Full} for
an age-16 mismatch and a source-ordered control, pooled across four
stages on each of two 70M runs.
The vertical scale is symmetric-log, linear within $\pm0.001$.
Full controls: Figures~\ref{fig:directional-detail} and~\ref{fig:long-horizon}.}
\label{fig:directional}
\end{figure}

Does a bad pairing hurt simply because it produces a larger update?
To separate size from direction, we take directions from different
pairings, make the displacements the same size, and apply them to the
70M model's output head. Across 20 matched comparisons, the median
loss-response ratio is $18.2\times$ for uncovered versus covered
directions. We then ask whether the mismatch simply washes out as the
inherited moments fade. After 1,024 updates, its median NLL gap is still
$+0.1068$ nats/token (Figure~\ref{fig:directional}). Neither the size of
the first step nor the decay of the old moments tells us how the
recovered model will train. We therefore evaluate the recovery trajectory.

The state constraint tells us how to make a pair compatible, but
several constructions meet it. Even setting both moments to zero
does. To decide what to save, we need to ask which history is more
costly to lose.

\section{Which History Should a One-Moment Checkpoint Keep?}
\label{sec:system}

\paragraph{A compatible state can be built in more than one way.}
We can keep the second moment and set the first to zero. We can also
keep the first and construct a second moment from the boundary of
Equation~\ref{eq:recovery-envelope-main}: set $v_i=m_i^2/C$. Both
use one stored moment tensor at the same precision. Setting both to
zero meets the constraint with an even smaller checkpoint. To
choose among these options, we must distinguish meeting the
constraint from retaining information about the old training run.

\subsection{The cost of leaving out a history}

We first hold future gradients equal across the recovery rules.
This isolates the value of the stored moment from differences that
arise later because the weights diverge. With the second moment
retained, the missing first moment contributes a decaying term to
the numerator of the update. If the second moment is missing
instead, we lose the old scale in the denominator, which still
determines how strongly the incoming gradients are applied.

\begin{samepage}
\interlinepenalty=10000
\textbf{Proposition 1 (information at recovery).}
Let $\mathfrak R_H$ be the smallest worst-case sum of absolute
deviations from \textsc{Full}'s adaptive updates over $H$ steps, among
recovery rules that observe new gradients only as they arrive. In the
scalar model with common future gradients, fix the source clock at
$t\ge 2$, use a constant positive learning rate and $0<q<1$, and set the
denominator stabilizer and weight decay to zero. Both choices use the
same reachable source class, with second moments in a fixed, bounded
interval of positive width away from zero
(Appendix~\ref{app:recovery-information}). Then
\begin{equation}
 \mathfrak R_H^{\mathrm{keep}\,v}=\Theta(1),\qquad
 \mathfrak R_H^{\mathrm{keep}\,m}=\Theta(\sqrt H).
 \label{eq:recovery-information-main}
\end{equation}
Keeping $v$ bounds the cumulative error independently of the horizon.
In this model and source class, \textsc{Rebuild\_M} attains the exact
minimax risk for keeping $v$. The appendix gives the finite-window
result with a positive stabilizer.
\par
\end{samepage}

\subsection{The recovery rule}

\noindent\textbf{\textsc{Rebuild\_M}.}
Save the model weights, the second moment, and the training metadata
as usual. On loading, set the first moment to zero once. Restore the
original optimizer clock, schedule, and data position, and then
continue ordinary AdamW updates. Rebuilding means accumulating a new
first moment from the incoming gradients, rather than recovering the
discarded tensor.

\subsection{What the reset does when training continues}

Once the branches follow their own gradients, the loss response
depends on what the reset does to the subsequent training path.
We delete the entire first moment, not just a small part of it.
We can write this full reset exactly as a decaying input to the
parameter updates. History coverage bounds the input; local training
dynamics determine how it propagates.

\textbf{Proposition 2 (local loss response).}
Let $\Delta L_h$ be the validation-loss difference from \textsc{Full}
after $h$ steps. Write $\theta_h^F$ for \textsc{Full}'s weights and
$z_{h,\theta}$ for the first-order parameter displacement computed
along that trajectory. Under the local smoothness and stability
conditions in Appendix~\ref{app:natural-response}, uniform over the
window of interest, for fixed $T>0$ and sufficiently small learning-rate
scale $\eta$,
\begin{equation}
 \sup_{0\le h\le T/\eta}|\Delta L_h|=O(\eta),\qquad
 \Delta L_h=\nabla L(\theta_h^F)^\top z_{h,\theta}+O(\eta^2).
 \label{eq:natural-response-main}
\end{equation}
Thus even a complete first-moment reset has a locally small loss
effect over this window. The leading term can be positive or negative,
depending on how the displacement aligns with the validation gradient.

The information comparison gives a reason to keep the second
moment; the loss analysis describes what dropping the first can
do along a training path. We now test the policy by interrupting
training and resuming from the smaller checkpoint.

\section{Storage and Recovery Quality in Practice}
\label{sec:validation}

\subsection{Can we save one moment and still train close to FULL?}

We test recovery on the original training recipes of OLMo-2 1B
and 7B \citep{olmo2025olmo2,allenai2025olmo1b}. The sources are
the 1B ingredient-1 stage-2 step-5,000 and 7B stage-1 step-500,000 checkpoints.
Each run retains the original batch size, learning-rate schedule,
and data position, with no adaptation prefix or added warmup.
We terminate the process and start a new one that loads only the
saved checkpoint. Table~\ref{tab:native-direct-main} compares
validation loss after 128 updates with the matched \textsc{Full} run.
At 1B the payload falls from $17.819$ to $11.879$ GB; at 7B, from
$87.584$ to $58.389$ GB. The NLL differences are $-0.000300$ and
$-0.000369$ nats/token, respectively.

\begin{table}[!htbp]
\centering\small
\caption{Native recovery at update 128. All policies save the model weights
and training metadata and retain the original AdamW clock. $\Delta$NLL is
relative to FULL on 352 (1B) or 512 (7B) validation sequences
($10^{-3}$ nats/token; paired 95\% intervals).}
\label{tab:native-direct-main}
\setlength{\tabcolsep}{5pt}
\begin{tabular}{@{}lccrrl@{}}
\toprule
Policy & Moments saved & At restart $(m,v)$ & Payload (GB) & $\Delta$NLL & 95\% interval \\
\midrule
\multicolumn{6}{@{}l}{A: OLMo-2 1B, five policies / 5k source} \\
FULL & $m,v$ & $(m,v)$ & 17.819 & $0$ & --- \\
REBUILD\_M & $v$ & $(0,v)$ & 11.879 & $-0.300$ & $[-0.479,-0.098]$ \\
REBUILD\_MV & --- & $(0,0)$ & 5.940 & $+1.202$ & $[+0.611,+2.206]$ \\
REBUILD\_V & $m$ & $(m,0)$ & 11.879 & $+5.679$ & $[+5.172,+6.303]$ \\
V\_FROM\_M & $m$ & $(m,m^2/C)$ & 11.879 & $+1.149$ & $[+0.940,+1.382]$ \\
\midrule
\multicolumn{6}{@{}l}{B: OLMo-2 7B, FULL / REBUILD\_M, 500k} \\
FULL & $m,v$ & $(m,v)$ & 87.584 & $0$ & --- \\
REBUILD\_M & $v$ & $(0,v)$ & 58.389 & $-0.369$ & $[-0.611,-0.138]$ \\
\bottomrule
\end{tabular}
\end{table}

\FloatBarrier

\begingroup
\setlength{\intextsep}{3pt}
\begin{figure}[H]
\centering
\setlength{\abovecaptionskip}{3pt}
\includegraphics[width=\linewidth]{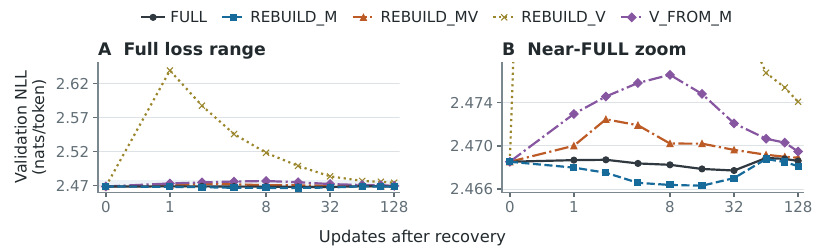}
\caption{\textbf{Native recovery on OLMo-2 1B.} Validation NLL on 44 fixed
sequences; right, zoom of the shaded range. Updates are log-scaled after
step 1. Table~\ref{tab:native-direct-main} uses a larger set.}
\label{fig:native-single}
\end{figure}
\endgroup

\begin{samepage}
\paragraph{Why keep the second moment rather than the first?}
The five-policy 1B comparison separates three questions.
\textsc{Rebuild\_V} and \textsc{V\_From\_M} both save the first
moment. The former zeros the second; the latter constructs it as
described in Section~\ref{sec:system}, removing about four fifths of the excess loss at
update 128. Next compare \textsc{V\_From\_M} with
\textsc{Rebuild\_M}: the two policies save the same number of bytes,
but the latter, which keeps the real second moment, is closer to
\textsc{Full}. Finally, \textsc{Rebuild\_M} and
\textsc{Rebuild\_MV} both clear the first moment. The latter saves
more by dropping the second as well, but incurs higher validation
loss. These comparisons show what state construction can repair,
and what is gained by retaining the actual history.
\par
\end{samepage}
\FloatBarrier

\subsection{Does the trade-off hold after repeated interruptions?}

\begin{figure}[!ht]
\centering
\setlength{\abovecaptionskip}{4pt}
\includegraphics[width=.91\linewidth]{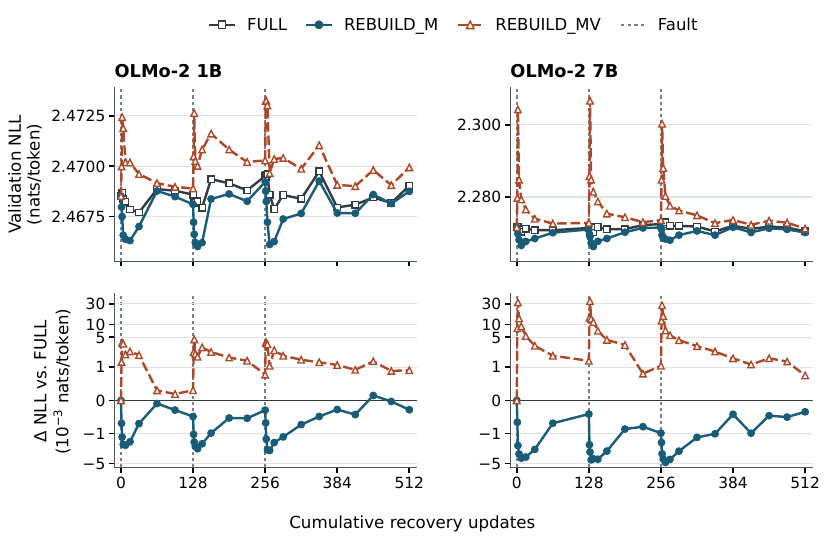}
\caption{\textbf{Repeated native recovery and extended continuation at 1B and 7B.}
Top: absolute validation NLL on separate linear ranges. Bottom: signed
NLL minus the matched \textsc{Full} run at the same update. The bottom
axes are symmetric-log, linear within $\pm 1$ in the displayed
$10^{-3}$ units. Both rows use the same fixed 44 (1B) and 64 (7B)
sequences. Dotted lines mark faults at 0, 128, and 256; no further
resets occur after 256. Table~\ref{tab:native-repeat-extension}
reports the 512-update endpoint on 352 and 512 sequences, respectively.}
\label{fig:native-repeat-512}
\end{figure}

We compare the same three policies on native 1B and 7B over 512 updates.
After real process terminations and disk recoveries at updates 0,
128, and 256, each arm trains for 256 more updates without another
moment reset. Figure~\ref{fig:native-repeat-512} shows absolute losses and
the signed differences from \textsc{Full}. At both scales,
\textsc{Rebuild\_M} moves back toward \textsc{Full} and is at or below
it at nearly all evaluated points after the last fault.
\textsc{Rebuild\_MV} has larger post-fault excursions, especially at 7B,
and remains above \textsc{Full} at every evaluated continuation point.
On the larger evaluation sets at update 512, the signed differences
are $-0.000537$ and $-0.000874$ for \textsc{Rebuild\_M}, and
$+0.000965$ and $+0.000620$ for \textsc{Rebuild\_MV}, at 1B and 7B
respectively (nats/token; Table~\ref{tab:native-repeat-extension}).

\FloatBarrier

\newcommand{\PythiaGapEndA}{+0.00075}
\newcommand{\PythiaTailAmpA}{+0.00024}
\newcommand{\PythiaGapEndB}{+0.00086}
\newcommand{\PythiaTailAmpB}{+0.00001}
\newcommand{\PythiaGapMeanCells}{ & $-0.219\;[-0.735,+0.296]$ & $+0.495\;[+0.006,+0.989]$}
\newcommand{\PythiaGapEndCells}{ & $+0.753\;[-0.995,+2.431]$ & $+0.859\;[-1.474,+2.902]$}
\newcommand{\PythiaTailFCells}{ & $-0.645\;[-0.800,-0.493]$ & $-0.969\;[-1.282,-0.716]$}
\newcommand{\PythiaTailMCells}{ & $-0.409\;[-0.575,-0.239]$ & $-0.956\;[-1.139,-0.780]$}
\newcommand{\PythiaTailDiffCells}{ & $+0.236\;[+0.053,+0.432]$ & $+0.013\;[-0.220,+0.277]$}
\newcommand{\PythiaTailEndCells}{ & $+0.019\;[-0.306,+0.341]$ & $+0.371\;[-0.054,+0.816]$}

\paragraph{What if the interruptions are farther apart?}
In two randomly initialized Pythia-1B runs, we separate two disk
recoveries by 10,000 updates. Just before the second recovery, the
validation NLL gaps of \textsc{Rebuild\_M} relative to \textsc{Full}
are $\PythiaGapEndA$ and $\PythiaGapEndB$ nats/token. At the second
recovery, we compare clearing $m$ with keeping it on each of the two
histories. At this spacing, we observe almost no accumulation:
the first reset adds only $\PythiaTailAmpA$ and $\PythiaTailAmpB$
nats/token to the time-averaged NLL effect of the second reset
over the next 1,024 updates
(Appendix~\ref{app:pythia-longgap}).

\subsection{Does the choice hold across source checkpoints?}

We test all five policies from four OLMo-2 1B sources and two 7B
sources. This comparison uses matched reduced-batch continuation
rather than the original training recipes
(Appendix~\ref{app:native-recovery}). In all six cases, the late NLL
of \textsc{Rebuild\_M} stays within $10^{-4}$ nats/token of
\textsc{Full} and is lower than that of the equal-payload
\textsc{V\_From\_M} policy (Table~\ref{tab:native-main}).

\FloatBarrier
\begin{table}[!htbp]
\centering
\caption{\textbf{Six starting checkpoints, matched reduced-batch continuation.} NLL differences from FULL ($10^{-3}$ nats/token; lower is better) average updates 384/448/512 with weights $1/4,1/2,1/4$. I1/I2 denote the two 1B ingredients. Saving one or zero moments reduces payload by one or two thirds, respectively.}
\label{tab:native-main}
\small
\setlength{\tabcolsep}{4pt}
\begin{tabular}{@{}lrrrr@{}}
\toprule
Source & \textbf{REBUILD\_M} & REBUILD\_MV & REBUILD\_V & V\_FROM\_M \\
\midrule
1B / I1 / 5k & +0.036 & +0.246 & +22.106 & +0.180 \\
1B / I2 / 5k & -0.013 & +0.256 & +37.503 & +0.273 \\
1B / I1 / 10k & -0.005 & +0.174 & +13.059 & +0.111 \\
1B / I2 / 10k & +0.095 & +0.232 & +14.927 & +0.241 \\
7B / 500k & +0.044 & +0.133 & +0.827 & +0.101 \\
7B / 800k & -0.087 & +0.190 & +0.478 & +0.032 \\
\bottomrule
\end{tabular}
\end{table}

\FloatBarrier

\subsection{Write frequency and storage precision}

\paragraph{Can more frequent weight saves replace the second moment?}
At matched write budgets in Pythia-1B, S5 saves only weights every
16 updates and S3 saves weights and the second moment every 32; actual
totals are nearly equal. After the same repeated faults, reevaluation
on 2,048 documents gives two seed-wise NLL differences from
\textsc{Full} of $+0.0628$ and $+0.0504$ for S5, versus $+0.0006$
and $-0.0015$ for S3 (nats/token; Appendices~\ref{app:application}
and~\ref{app:fresh-holdout}). Saving weights twice as often does
not make up for the missing second moment here.

\paragraph{Combining state selection with lower precision.}
In the four tested
1B settings, leaving out the first moment saves a further
$33.3\%$ with BF16 storage and $25.2\%$ with blockwise 8-bit
moment storage. Late validation differences from full-state
recovery at the same encoding stay within $6.0\times10^{-5}$
nats/token; training computation is unchanged
(Appendix~\ref{app:precision-composition}).

\section{Related Work}

\paragraph{Reducing checkpoint cost.}
Asynchronous writes and distributed formats change how training
checkpoints are saved
\citep{maurya2024datastates,wan2025bytecheckpoint,lian2025ucp,sun2026llmtailor}.
LayerCheck saves layers at different times, but restores each layer's
weights and matching optimizer state together \citep{sun2026layercheck}.
We hold the current weights fixed and vary the sources of the two
moments independently to see how their pairing affects recovery.
Lossy checkpointing and ExCP reduce how much
needs to be written through compression and state shrinking
\citep{chen2020checkpoints,li2024excp}. We ask which of the two AdamW
moment histories needs to be saved. That choice can be combined with
lower-precision storage of the tensors that remain.

\paragraph{Changing optimizer history.}
Work on optimizer resets and adaptive dynamics shows that past
gradients can shape later updates
\citep{sevetlidis2026trainingmemory,asadi2023resetting,guo2026delayed,
reddi2018convergence,nguyen2026betas,bai2026adaptive}, and \citet{ziyin2020laprop} study
momentum--adaptivity coupling and the $\beta_1<\sqrt{\beta_2}$ boundedness regime in normal Adam training.
SPAM combines momentum resets with spike-aware gradient clipping
during training \citep{huang2025spam}. Adafactor factors the second
moment to reduce training memory and uses update clipping and a
changing decay rate to handle oversized updates when the second moment
adapts slowly \citep{shazeer2018adafactor}. Quantized states and gradient
projection also change the optimizer used during training
\citep{dettmers2022eightbit,zhao2024galore,tang2026quantization}.
Our policy changes what is saved and restored, then resumes ordinary
AdamW. Our analysis compares information available at
recovery, in the spirit of optimal recovery \citep{foucart2024radius},
then tracks the loss response to a complete reset during continuation
\citep{liu2026finite}.

\section{Conclusion}

The usefulness of an AdamW moment depends on the history paired
with it. History coverage explains why a newer first moment can
be harmful next to an older second moment, and how a mismatched
state can be repaired. Choosing what to save requires one more
step: distinguish a compatible construction from preserving
information that is hard to rebuild. In the language-model
recovery settings we test, keeping the second moment and rebuilding
the first reduces checkpoint payload by one third while keeping
validation loss close to full recovery. The result makes optimizer
history a practical choice in checkpoint design, alongside how
the saved tensors are encoded and written.

\FloatBarrier

\section*{AI Use Statement}
OpenAI Codex and ChatGPT assisted with hypothesis and experimental-design
discussions, mathematical formulation and proof drafting, implementation,
result interpretation, literature search, figure preparation, writing, and
translation. Numerical results come from executed experiments and retained
evaluation records. The empirical findings are supported by matched
comparisons, state-consistency checks, and recomputation of reported
statistics from saved measurements, as documented in the paper. The
authors take responsibility for the mathematical arguments, empirical
claims, and final manuscript.

\section*{Reproducibility Statement}
Appendix~\ref{app:experiments} details experimental configurations, paired
evaluation, and outcome definitions. Appendices~\ref{app:additional-summaries},
\ref{app:mechanisms}, and~\ref{app:recovery-applications} document source-state
interventions, derivations, and recovery protocols, including checkpoint
contents, fault schedules, and paired estimates. Appendix~\ref{app:native-repeat-extension}
specifies the extended native runs and their evaluation sets.

\bibliography{references}
\bibliographystyle{references}

\clearpage
\appendix
\renewcommand{\fullfigure}[3]{\begin{figure}[!htbp]\centering\includegraphics[width=\linewidth]{#1}\caption{#2}\label{#3}\end{figure}}
\clearpage
\section{Experiments and Measurement}
\label{app:experiments}
\subsection{Experimental Overview and Shared Controls}
\label{app:measurement}

\paragraph{Experimental overview.}
The experiments connect source-pairing structure, its mechanism, and recovery
design (Table~\ref{tab:evidence-roles}). We evaluate each training trajectory
at multiple checkpoints, applying the same set of moment-source interventions
within each checkpoint. Profile correlations summarize each response matrix;
recovery confidence intervals resample paired evaluation documents or sequences,
as specified with the corresponding results.

\begin{table}[h]
\caption{Experimental overview: each group addresses a part of the
source-pairing, mechanism, and recovery argument.}
\label{tab:evidence-roles}
\centering
\footnotesize
\setlength{\tabcolsep}{4pt}
\begin{tabularx}{\linewidth}{@{}>{\raggedright\arraybackslash}p{3.15cm}>{\raggedright\arraybackslash}X@{}}
\toprule
Question & Models and experimental settings \\
\midrule
Source-pairing structure & GPT-2-style 34M discovery: 8 stages; 34M / 70M / untied 70M: 1 / 2 / 2 further trajectories, 40 checkpoint evaluations \\
Pairing across training histories & Tied GPT-2-style 70M: 4 additional initialization/data-order trajectories, checkpoints 512/2048, source ages 16/64; four-state pairing comparisons \\
Stability across scale and family & Pythia 1B / 6.9B: 2 data orders and 2 stages per size; Mistral-7B: order 1 at 512 and order 2 at 512/2048 \\
Coverage predictions & Two 70M parameter paths varying $q$; untied Pythia-1B comparison at two stages \\
Direction and persistence & Untied NeoX-style 70M: 2 trajectories, 4 checkpoints at equal radius; 70M long horizon: 2 trajectories, 8 checkpoints \\
Recovery from durable files & Two write schedules, 128 paired crash phases each; 72 disk-recovery branches at 8 checkpoints from 2 trajectories; three phase priors \\
Selective saving and repair & Randomly initialized Pythia-1B: 2 trajectories, 48 state-matrix / 36 end-to-end / 24 envelope records; 8 terminals reevaluated on 2,048 documents \\
Direct native recovery & OLMo-2 1B: five policies; 7B: FULL/REBUILD\_M; original batches, schedules, and data cursors, 128 updates \\
Repeated native recovery and continuation & OLMo-2 1B/7B: FULL/REBUILD\_M/REBUILD\_MV through update 512; faults at 0/128/256. Each policy continues its own earlier 384-update (1B) or 128-update (7B) trajectory (Appendices~\ref{app:native-repeat}, \ref{app:native-repeat-extension}). \\
Longer interval between recoveries & Randomly initialized Pythia-1B, two seeds; 10,000 updates between disk recoveries and 1,024 after the second (Appendix~\ref{app:pythia-longgap}). \\
Recovery across source states & OLMo-2 1B/7B: 6 source states, five policies, 512 recovery updates \\
Composition with precision & Four OLMo-2 1B sources: matched FULL/REBUILD\_M at BF16 and block-wise 8-bit storage, 512 updates \\
\bottomrule
\end{tabularx}
\end{table}

\paragraph{Sampling grids and finite contrasts.}
Scale and Mistral profiles use lags $0,1,2,4,8,16,24,32,48,64,96,128$;
the small-model, direction, and system experiments use
$0,1,2,4,8,16,32,64,128$.
The first row and column of $I$ are zero by definition, yielding nine
structural zeros in its 25-cell profile. We also examine the remaining
16 cells to resolve the nontrivial interaction structure. Rank-two
reconstruction summarizes within-profile matrix structure.

\paragraph{Pairing and evaluation.}
Each original transplant branch is paired with a FULL continuation sharing the same current
parameters, optimizer clock, scheduler, RNG, future batch IDs, validation
examples, and arithmetic path.  The signed primary statistic in
Equation~\ref{eq:outcome} uses the stated lag grid and trapezoidal
integration. Negative values indicate lower NLL than FULL. We use
$\pm0.001$ nats/token as a reference scale for interpreting small differences.

\paragraph{Architectures and restoration controls.}
The small-model experiments use GPT-2-style decoders
\citep{radford2019gpt2} and GPT-NeoX-style decoders
\citep{black2022neox}, with tied or untied input/output weights as indicated.
Serialization round trips, repeated FULL branches, and copy controls check
that restored parameters and optimizer states reproduce the intended continuation.

\noindent\begin{minipage}{\linewidth}
\paragraph{Recorded execution environments.}
The following summarizes retained runtime records for the recovery experiments;
batch sizes, precision, and evaluation protocols are specified with each experiment.
\begin{center}
\footnotesize
\setlength{\tabcolsep}{4pt}
\begin{tabularx}{\linewidth}{@{}p{2.5cm}XX@{}}
\toprule
Experiment & Compute and software & Storage context \\
\midrule
70M durable recovery & RTX PRO 6000 Blackwell; PyTorch 2.7.1, CUDA 12.8; FP32 & Shared host, local block-device filesystem \\
1B native recovery & Single RTX PRO 6000 Blackwell; PyTorch 2.9.1, CUDA 12.8 & Host filesystem; complete serialized recovery payloads \\
7B native recovery & Two-GPU full-shard FSDP; PyTorch 2.9.1, CUDA 12.8 & Local hot state; separate cold archive \\
\bottomrule
\end{tabularx}
\end{center}
Timing measurements are observed end-to-end costs under the recorded shared
workloads, not isolated storage-throughput benchmarks. Timing conditions and
the operations included in each measurement are described in
Appendices~\ref{app:application-timing} and~\ref{app:system-details}.
\end{minipage}

\FloatBarrier
\subsection{Reading NLL and Recovery Responses}
\label{app:nll-guide}

For $N$ evaluated next-token targets, negative log-likelihood is
\begin{equation}
 L=-\frac1N\sum_{i=1}^N\log p_\theta(x_i\mid x_{<i}).
\end{equation}
We use natural logarithms, so the unit is nats/token. Lower NLL means that
the model assigns higher average log-probability to the observed tokens.
Perplexity is $\exp(L)$.

\paragraph{Absolute loss versus recovery difference.}
$L_b(h)$ is a branch's absolute validation loss. Its matched recovery
difference is $\Delta L_b(h)=L_b(h)-L_{\mathrm{FULL}}(h)$ at the same logical
update and on the same targets. Positive differences mean worse performance;
negative differences mean better performance. A curve near zero follows
FULL closely even when FULL itself changes over training. We therefore
report absolute FULL losses for the reduced-batch continuation experiments
(Appendix~\ref{app:native-recovery}) in Table~\ref{tab:native-full}.

\paragraph{Time-integrated response versus late quality.}
Profile response $Y$ is the signed trapezoidal time average over 128 updates
(Equation~\ref{eq:outcome}); the application matrix uses 512 updates
(Equation~\ref{eq:application-outcome}). Early and late effects can cancel in
these signed summaries, so trajectories are shown as well. The reduced-batch
continuation's fixed late statistic instead uses weights $0.25,0.50,0.25$ at
updates 384,448,512: the normalized trapezoidal average over the final
128-update interval. Its endpoint statistic uses update 512 alone. The direct
native-condition experiment instead reports the update-128 endpoint
(Table~\ref{tab:native-direct-main}). Equal-radius
direction tests use the time average of $|\Delta L|$, a different quantity.

\paragraph{Interpreting a small difference.}
On matched targets, an instantaneous NLL difference $\Delta$ corresponds
exactly to a perplexity ratio $e^\Delta$. Thus $0.001$ nats/token is about a
$0.1\%$ relative perplexity increase. This interpretation does not turn a time-averaged statistic into a
single endpoint perplexity. Comparisons across tokenizers retain each
model's native units rather than treating tokens as interchangeable.

\FloatBarrier
\subsection{Moment Sources and Profile Contrasts}
\label{app:pairing-definitions}
At target update $t$, moment-source ages $\Delta_m,\Delta_v$ select
\begin{equation}
 z_t(\Delta_m,\Delta_v)=(\theta_t,m_{t-\Delta_m},v_{t-\Delta_v},t).
 \label{eq:transplant}
\end{equation}
\textsc{Full} uses $(0,0)$; $(d,d)$ uses equally old moments with
current weights. The main profile statistic for environment $e$
(model, data order, and stage) is
\begin{equation}
 Y_e(a,b)=\tavg=\frac1{128}\int_0^{128}
 [L_{(a,b)}(h)-L_{\mathrm{FULL}}(h)]\,dh ,
 \label{eq:outcome}
\end{equation}
evaluated by trapezoidal quadrature on the fixed grid. With the
$5\times5$ age grid $\{0,1,4,16,64\}^2$, the matched-pair benefit is
$B_d=Y(0,d)-Y(d,d)$, and the interaction and joint benefit are
\begin{align}
 I_e(a,b)&=Y(a,b)-Y(a,0)-Y(0,b)+Y(0,0),\label{eq:interaction}\\
 P_d&=Y(0,d)+Y(d,0)-Y(d,d)-Y(0,0)=-I(d,d).\label{eq:pairing}
\end{align}
Across the four matched Pythia scale pairs, full-profile Spearman
correlations are $0.795$--$0.958$; nontrivial $4\times4$ interaction
correlations are $0.868$--$0.935$. The full action comparison and
cross-family profiles are in Appendix~\ref{app:profiles}.

\FloatBarrier
\clearpage
\section{History-Pairing Structure}
\label{app:additional-summaries}
\subsection{Pairing across Independent Training Histories}
\label{app:independent-histories}

The source-pairing asymmetry recurs across independently trained 70M models.
We vary both initialization and data order across four trajectories and compare
the same moment pairings at two checkpoints in each trajectory
(Table~\ref{tab:independent-histories}).

\paragraph{Training histories and interventions.}
Each model is a GPT-2-style decoder with tied input/output weights,
69,997,056 parameters, 14 layers, eight attention heads, hidden width 512,
and feed-forward width 2,048. Seeds 20260921--20260924 determine independent
initializations and hash-ordered FineWeb training streams, using the same
document-role and token-window rules and 48 fixed, disjoint validation
sequences. Parents train for 2,048 updates with batch eight and sequence
length 256. AdamW uses learning rate $3\times10^{-4}$,
$(\beta_1,\beta_2)=(0.9,0.95)$, $\epsilon=10^{-8}$ and weight decay $0.1$;
training is FP32 with zero dropout.

At $t\in\{512,2048\}$ and $d\in\{16,64\}$, we compare FULL,
$(m_t,v_{t-d})$, $(m_{t-d},v_{t-d})$, and $(m_{t-d},v_t)$ at the same
current weights. Each checkpoint shares its FULL branch across the two ages,
giving seven branches per checkpoint and 56 in total. We hold the optimizer
clock, RNG, future batches, and validation sequences fixed within each
comparison. All branches continue for 128 updates and are evaluated at
$h\in\{0,1,2,4,8,16,32,64,128\}$. The response $Y$ and contrasts $B_d,P_d$
use Equations~\ref{eq:outcome}--\ref{eq:pairing}; each trajectory summary
equally averages its two checkpoints and two ages.

\begin{table}[!htbp]
\centering\small
\caption{Pairing across four independent 70M training histories. Contrasts use the time-averaged excess NLL over 128 updates (nats/token). Positive $B_d$ indicates a coherent-pair benefit; positive $P_d$ indicates a gain beyond additive single-component effects. Each trajectory mean equally averages its two checkpoints and two ages.}
\label{tab:independent-histories}
\setlength{\tabcolsep}{6pt}
\begin{tabular}{@{}lrrrrr@{}}
\toprule
Trajectory (seed) & Checkpoint & \multicolumn{2}{c}{Age 16} & \multicolumn{2}{c}{Age 64} \\
\cmidrule(lr){3-4}\cmidrule(l){5-6}
 & & $B_{16}$ & $P_{16}$ & $B_{64}$ & $P_{64}$ \\
\midrule
20260921 & 512 & 5.7687 & 5.7728 & 7.5715 & 7.5748 \\
 & 2048 & 2.5297 & 2.5325 & 2.7320 & 2.7370 \\
 & Mean & \multicolumn{4}{c}{$\bar B=4.6505,\quad\bar P=4.6543$} \\
\addlinespace[3pt]
20260922 & 512 & 7.9470 & 7.9517 & 6.7278 & 6.7315 \\
 & 2048 & 2.5283 & 2.5313 & 2.6699 & 2.6703 \\
 & Mean & \multicolumn{4}{c}{$\bar B=4.9683,\quad\bar P=4.9712$} \\
\addlinespace[3pt]
20260923 & 512 & 6.8768 & 6.8808 & 7.3192 & 7.3213 \\
 & 2048 & 2.2182 & 2.2212 & 1.9805 & 1.9872 \\
 & Mean & \multicolumn{4}{c}{$\bar B=4.5987,\quad\bar P=4.6026$} \\
\addlinespace[3pt]
20260924 & 512 & 7.8619 & 7.8660 & 6.0264 & 6.0299 \\
 & 2048 & 2.6836 & 2.6887 & 2.6374 & 2.6402 \\
 & Mean & \multicolumn{4}{c}{$\bar B=4.8024,\quad\bar P=4.8062$} \\
\bottomrule
\end{tabular}
\end{table}

Both contrasts are positive in every checkpoint--age comparison and in each
trajectory summary. The benefit of a coherent older pair over newer-$m$/older-$v$
therefore persists across the four initialization and data-order choices,
alongside the cross-model pattern in Section~\ref{sec:compatibility}.

\FloatBarrier
\subsection{Complete Local-History Profiles and Sensitivity Checks}
\label{app:profiles}

\paragraph{Exact construction and labels.}
We use Pythia-1B and Pythia-6.9B weights \citep{biderman2023pythia};
optimizer histories start locally from zero moments. The model repository
revisions used for these local-history profiles are listed below.
\begin{center}\small
\begin{tabular}{lll}\toprule
Source & Model / release & Revision (commit)\\\midrule
P1 & Pythia-1B & \texttt{f73d7dcc545c8bd326d8559c8ef84ffe92fea6b2}\\
P7 & Pythia-6.9B & \texttt{c0e3eee36dc47af0c49f361c74cfe459c09f7f23}\\
M7 & Mistral-7B-v0.3 & \texttt{c882233d224d27b727b3d9299b12a9aab9dda6f7}\\\bottomrule
\end{tabular}
\end{center}
Orders 1 and 2 are the
data permutations 2026090701 and 2026090702, shared across sizes.
Pair labels in the appendix are: pair 1 = order 1 / step 2048;
pair 2 = order 1 / step 512; pair 3 = order 2 / step 2048;
pair 4 = order 2 / step 512.
Both sizes use sequence length 256, global batch eight, FP32 parameters and
moments, eager attention, zero dropout, deterministic math, AdamW
$(.9,.95)$, $\epsilon=10^{-8}$, and weight decay $0.1$, with FSDP execution. Historical sources cover
ages $\{0,1,4,16,64\}$ at each target; all 31 branches continue for 128 updates.

\paragraph{Cross-family matching.}
Mistral uses the base \texttt{Mistral-7B-v0.3} release (source M7 above)
\citep{mistral2024v03}, also with locally constructed moment histories.
The 18,000 background and 48 validation FineWeb documents \citep{penedo2024fineweb}
match the Pythia selection. Document roles, order keys, and window rule are
shared, while native Mistral tokenization determines its token IDs and boundaries.
The learning rate is $1.2\times10^{-5}$, shared with Pythia-6.9B.
Profiles cover order 1 / step 512 and order 2 / steps 512, 2048
(Figures~\ref{fig:cross-scale} and~\ref{fig:mistral-order2}).
The original order-1 profile's rank-two relative reconstruction errors are $0.0872$ for
$Y$ and $0.1220$ for $I$.
The 16-cell interaction correlations are $0.824$ against
Pythia-6.9B and $0.915$ against Pythia-1B, respectively.

\paragraph{Definitions of diagnostics.}
The full-profile statistic is Spearman correlation over all 25 cells,
including the zero FULL cell. Interaction correlation uses
25 cells, nine of which are identically zero. The strict-upper and
strict-lower comparisons each use ten cells; the additional interaction summary
uses $I[1:,1:]$ (16 cells). All-zero ties use standard midranks.
For $x=\operatorname{vec}(Y_{1B})$ and $y=\operatorname{vec}(Y_{6.9B})$,
$\alpha=x^\top y/(x^\top x)$ and
$r=\|y-\alpha x\|_2/\|y\|_2$. These give the least-squares amplitude and relative residual. Singular-value
truncation is applied separately to each $Y$ or $I$; a low rank-two residual
can coexist with weak transport between two different matrices. These
diagnostics use native signed values without per-model normalization.

\fullfigure{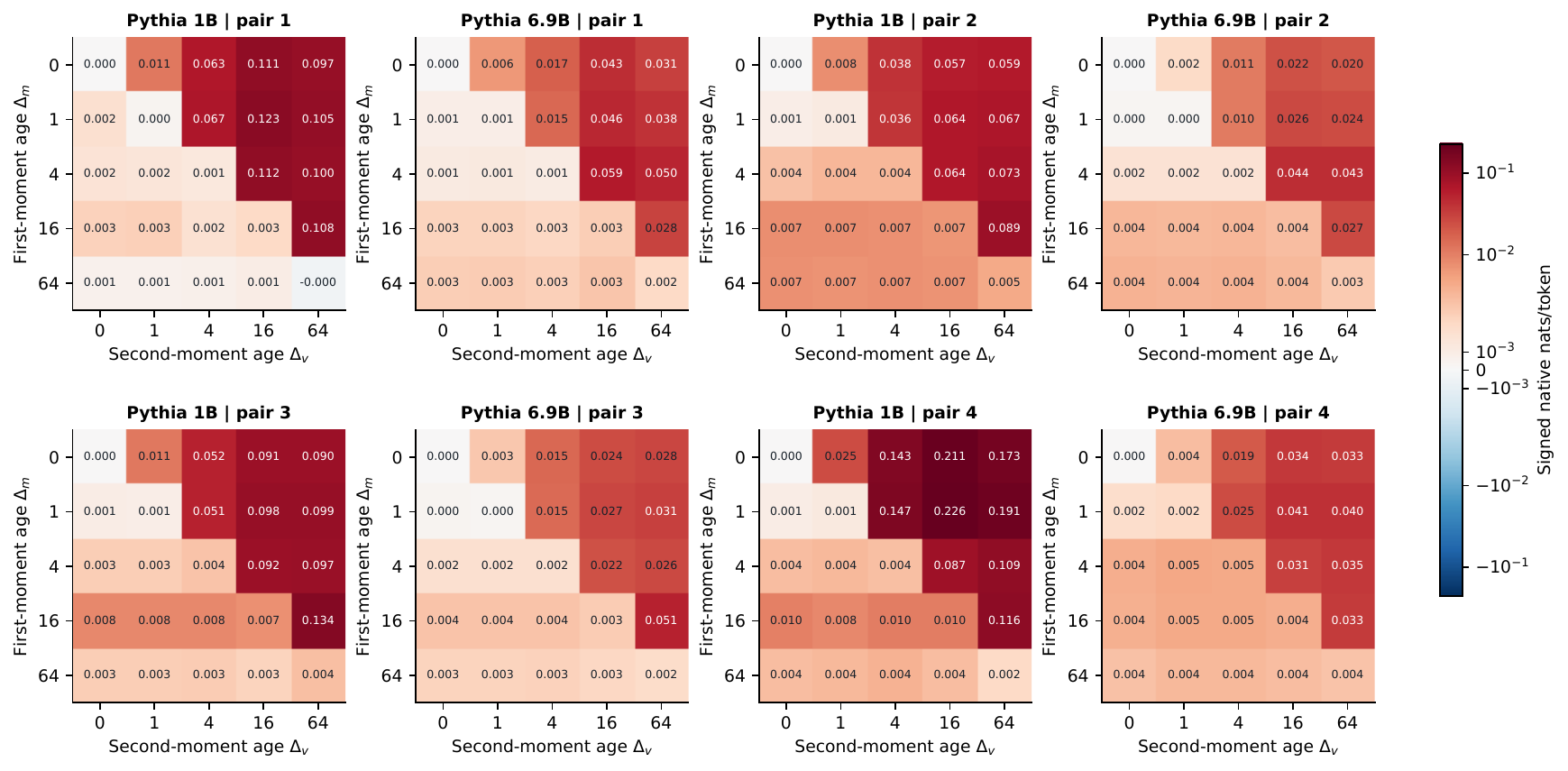}{
\textbf{All eight Pythia response profiles.} Pair identities are defined above.
One common signed symmetric-log color scale covers every panel. Labels are
untransformed native nats/token, rounded only for display.}
{fig:pythia-all}
\fullfigure{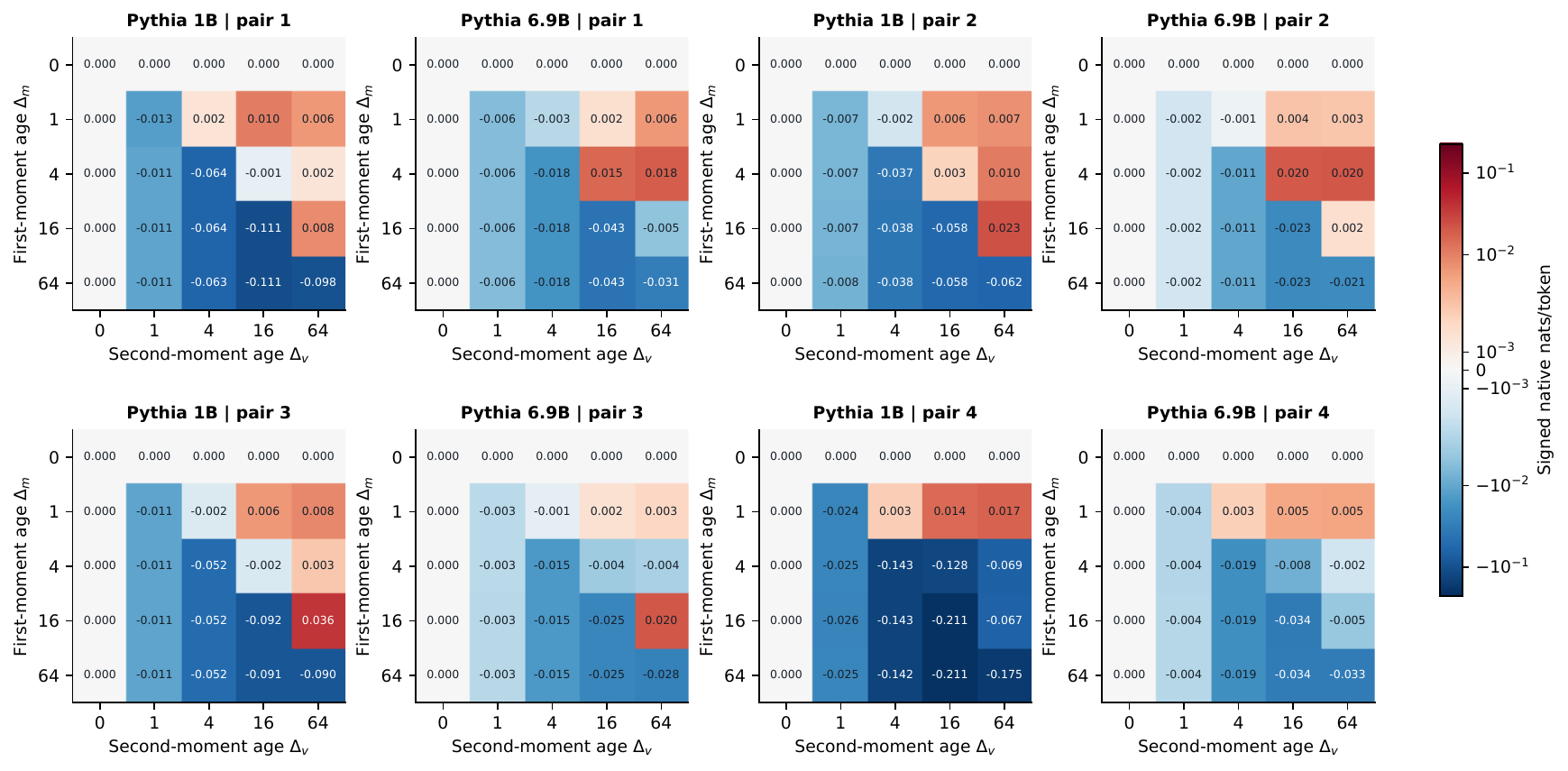}{
\textbf{All eight anchored Pythia interaction profiles.}
The entire first row and column vanish under the anchored contrast
in Equation~\ref{eq:interaction}. The 16-cell correlations summarize
the remaining interaction entries.}
{fig:pythia-i-all}
\begin{table}[t]
\centering\small
\caption{Per-environment pairing contrasts and rank-two relative Frobenius reconstruction error.}\label{tab:pythia-metrics}
\setlength{\tabcolsep}{4pt}
\begin{tabular}{@{}lrrrrrr@{}}
\toprule
Model / pair & $B_{16}$ & $B_{64}$ & $P_{16}$ & $P_{64}$ & $r_2(Y)$ & $r_2(I)$ \\
\midrule
Pythia 1B / 1 & 0.1086 & 0.0976 & 0.1114 & 0.0982 & 0.1550 & 0.2482 \\
Pythia 6.9B / 1 & 0.0401 & 0.0281 & 0.0429 & 0.0312 & 0.1392 & 0.1801 \\
Pythia 1B / 2 & 0.0509 & 0.0546 & 0.0583 & 0.0617 & 0.1495 & 0.2566 \\
Pythia 6.9B / 2 & 0.0184 & 0.0172 & 0.0225 & 0.0215 & 0.1540 & 0.2188 \\
Pythia 1B / 3 & 0.0835 & 0.0865 & 0.0916 & 0.0896 & 0.1347 & 0.2429 \\
Pythia 6.9B / 3 & 0.0213 & 0.0255 & 0.0249 & 0.0283 & 0.1161 & 0.1969 \\
Pythia 1B / 4 & 0.2010 & 0.1709 & 0.2106 & 0.1747 & 0.0904 & 0.1034 \\
Pythia 6.9B / 4 & 0.0297 & 0.0296 & 0.0342 & 0.0333 & 0.1194 & 0.1779 \\
\bottomrule
\end{tabular}
\end{table}

\begin{table}[t]
\centering\small
\caption{All four Pythia scale pairs. Rank correlations use the full response ($\rho_{25}$) and anchored interaction on all cells ($\rho_{I25}$) or its 16-cell nonzero support ($\rho_{I16}$); $\alpha$ and $r$ give the fitted amplitude and relative residual.}\label{tab:all-transport}
\setlength{\tabcolsep}{4pt}
\begin{tabular}{@{}lrrrrr@{}}
\toprule
Family / pair & $\rho_{25}$ & $\rho_{I25}$ & $\rho_{I16}$ & $\alpha$ & $r$ \\
\midrule
Pythia / 1 & 0.795 & 0.806 & 0.903 & 0.377 & 0.247 \\
Pythia / 2 & 0.921 & 0.982 & 0.935 & 0.418 & 0.304 \\
Pythia / 3 & 0.958 & 0.891 & 0.868 & 0.304 & 0.163 \\
Pythia / 4 & 0.869 & 0.981 & 0.932 & 0.198 & 0.277 \\
\bottomrule
\end{tabular}
\end{table}

\begin{table}[t]
\centering\small
\caption{Pythia and Mistral action outcomes, as signed time-averaged excess NLL relative to FULL. Coherent means global first-moment rollback to the age of the second moment; current weights and clock remain fixed.}\label{tab:pythia-actions}
\setlength{\tabcolsep}{4pt}
\begin{tabular}{@{}lrrrrr@{}}
\toprule
Model / row & $d$ & Coherent & Head reset & Head rollback & Raw \\
\midrule
Pythia 1B O1/2048 & 16 & 0.00251 & 0.01572 & 0.01729 & 0.11109 \\
Pythia 1B O1/2048 & 64 & -0.00045 & 0.02295 & 0.02384 & 0.09717 \\
Pythia 1B O1/512 & 16 & 0.00652 & 0.01079 & 0.01113 & 0.05746 \\
Pythia 1B O1/512 & 64 & 0.00470 & 0.01502 & 0.01642 & 0.05935 \\
Pythia 1B O2/2048 & 16 & 0.00718 & 0.01551 & 0.01722 & 0.09063 \\
Pythia 1B O2/2048 & 64 & 0.00373 & 0.02032 & 0.02246 & 0.09026 \\
Pythia 1B O2/512 & 16 & 0.01003 & 0.01792 & 0.02022 & 0.21104 \\
Pythia 1B O2/512 & 64 & 0.00250 & 0.02288 & 0.02402 & 0.17342 \\
Pythia 6.9B O1/2048 & 16 & 0.00306 & 0.00993 & 0.01132 & 0.04320 \\
Pythia 6.9B O1/2048 & 64 & 0.00249 & 0.01097 & 0.01019 & 0.03060 \\
Pythia 6.9B O1/512 & 16 & 0.00385 & 0.00430 & 0.00502 & 0.02227 \\
Pythia 6.9B O1/512 & 64 & 0.00324 & 0.00717 & 0.00800 & 0.02039 \\
Pythia 6.9B O2/2048 & 16 & 0.00320 & 0.00589 & 0.00650 & 0.02448 \\
Pythia 6.9B O2/2048 & 64 & 0.00230 & 0.00825 & 0.00890 & 0.02781 \\
Pythia 6.9B O2/512 & 16 & 0.00448 & 0.00748 & 0.00850 & 0.03421 \\
Pythia 6.9B O2/512 & 64 & 0.00359 & 0.00914 & 0.00995 & 0.03317 \\
\midrule
Mistral 7B O1/512 & 16 & 0.01468 & 0.02909 & 0.03005 & 0.05470 \\
Mistral 7B O1/512 & 64 & 0.00928 & 0.05474 & 0.06513 & 0.09197 \\
Mistral 7B O2/512 & 16 & 0.01697 & 0.05443 & 0.05402 & 0.15568 \\
Mistral 7B O2/512 & 64 & 0.01177 & 0.06634 & 0.06757 & 0.22741 \\
Mistral 7B O2/2048 & 16 & 0.00864 & 0.01770 & 0.01697 & 0.15649 \\
Mistral 7B O2/2048 & 64 & 0.00368 & 0.02825 & 0.02910 & 0.23317 \\
\bottomrule
\end{tabular}
\end{table}

\FloatBarrier

\FloatBarrier
\subsection{Profile construction and full pairing comparisons}
\begin{table}[!htbp]
\centering\small
\caption{Profile experiments. Each environment contains 25 age cells, two
repeat/copy controls, and four head-local actions, continued for 128 updates.}
\label{tab:protocol}
\setlength{\tabcolsep}{4pt}
\begin{tabularx}{\linewidth}{@{}lXX@{}}
\toprule
 & Pythia 1B / 6.9B & Mistral 7B extension \\
\midrule
Orders $\times$ target steps & $2\times\{512,2048\}$ per size & O1: 512; O2: 512, 2048 \\
Environments / branches & 8 / 248 (4 scale pairs) & 3 / 93 \\
Stream matching & Identical token arrays & Same documents; native tokenizer \\
AdamW learning rate & $3\!\times\!10^{-5}$ / $1.2\!\times\!10^{-5}$ & $1.2\!\times\!10^{-5}$ \\
Shared construction & \multicolumn{2}{l}{FP32; $(\beta_1,\beta_2)=(.9,.95)$; sequence 256; batch 8} \\
\bottomrule
\end{tabularx}
\end{table}
\fullfigure{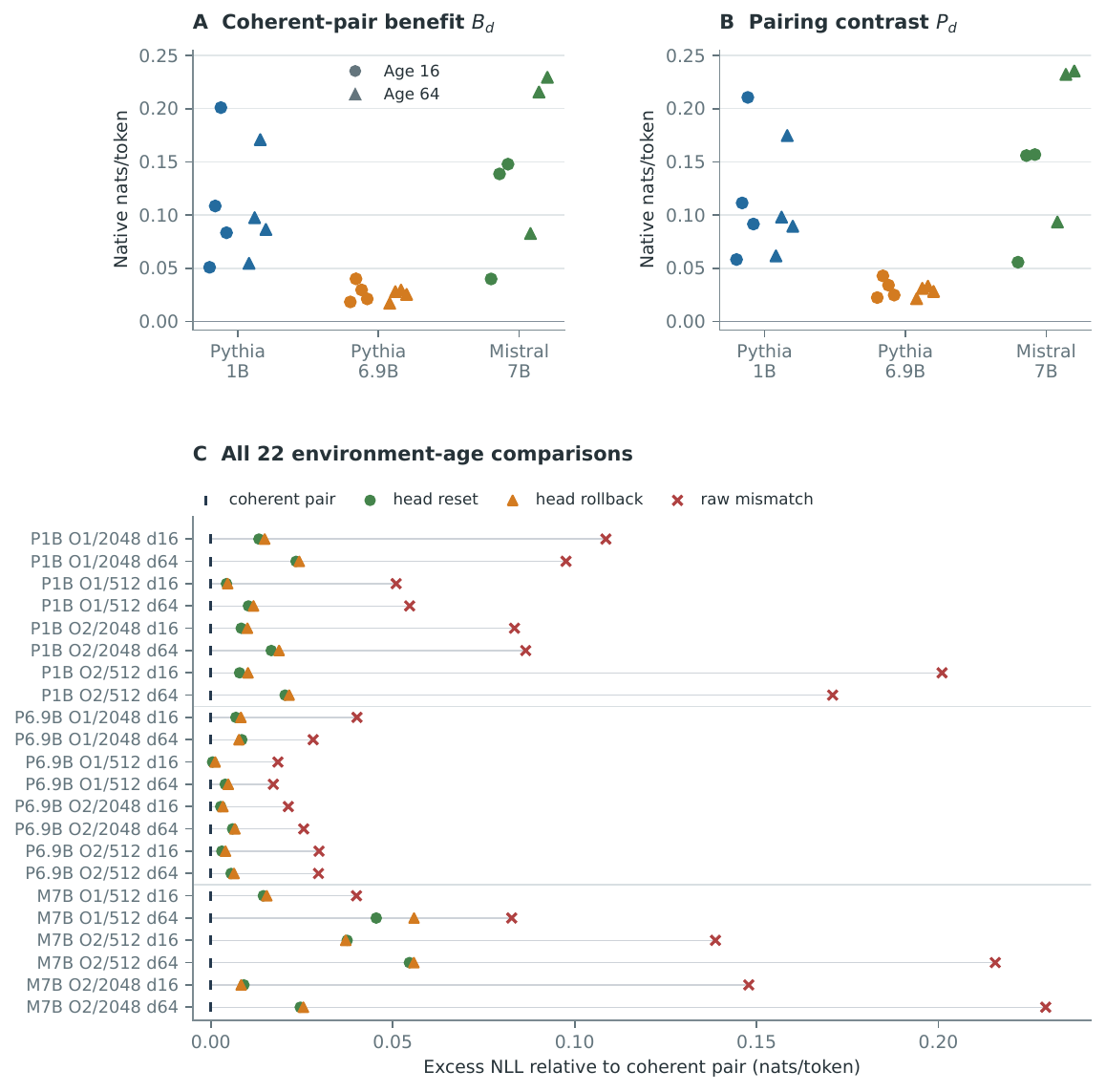}{
\textbf{Pairing benefits are consistent across the tested environments.}
(A--B) Rollback benefit $B_d$ and advantage over additivity $P_d$, for age
16 (circles) and 64 (triangles). (C) Each action row is centered on its
coherent outcome; horizontal distances are signed loss differences.
Rows identify environment--age comparisons: 16 for Pythia and six for Mistral.}{fig:pairing-actions}
\fullfigure{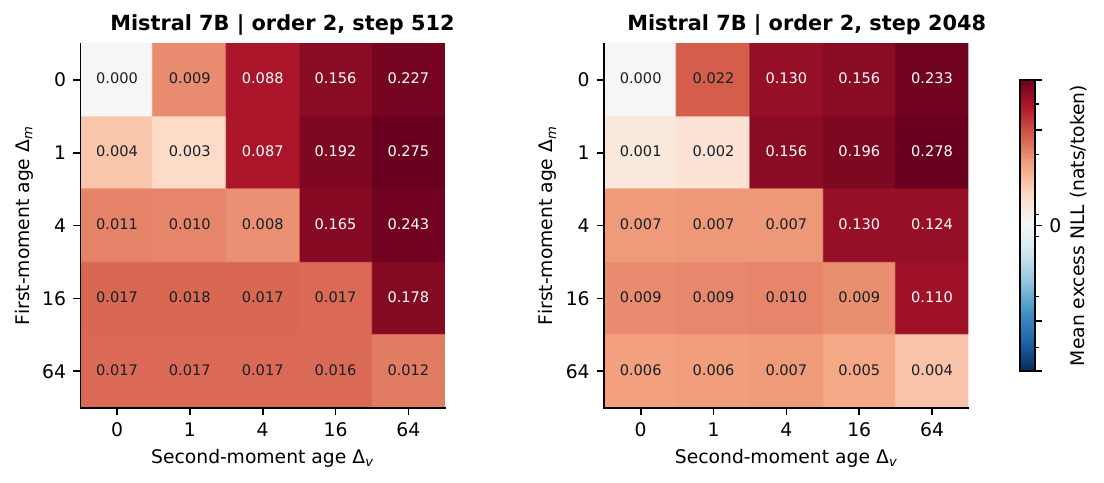}{
\textbf{The Mistral source-pairing structure repeats across stages in a second data order.}
All 25 age cells at each stage use the same response definition and evaluation grid as the original profile.
Both panels share a signed symmetric-log color scale (linear threshold $0.005$).}{fig:mistral-order2}
\begin{table}[!htbp]
\centering\small
\caption{All four Pythia 1B-to-6.9B pairs. Spearman correlations $\rho_{25}$, $\rho_{U10}$, and $\rho_{L10}$ compare all 25 response cells and the ten cells in each strict triangle; $\rho_{I16}$ compares the 16-cell interaction support. $\alpha$ fits $Y_{6.9B}\approx\alpha Y_{1B}$ without an intercept; $r$ is its relative Frobenius residual.}\label{tab:pythia-transport}
\setlength{\tabcolsep}{4pt}
\begin{tabular}{@{}lrrrrrr@{}}
\toprule
Order / stage & $\rho_{25}$ & $\rho_{U10}$ & $\rho_{L10}$ & $\rho_{I16}$ & $\alpha$ & $r$ \\
\midrule
O1 / 2048 & 0.795 & 0.794 & -0.588 & 0.903 & 0.377 & 0.247 \\
O1 / 512 & 0.921 & 0.842 & 0.491 & 0.935 & 0.418 & 0.304 \\
O2 / 2048 & 0.958 & 0.867 & 0.903 & 0.868 & 0.304 & 0.163 \\
O2 / 512 & 0.869 & 0.673 & 0.661 & 0.932 & 0.198 & 0.277 \\
\bottomrule
\end{tabular}
\end{table}

\FloatBarrier

\FloatBarrier
\subsection{Untied Localization and Selective Reset}
\label{app:localization}

Untying input embedding and output head makes role attribution possible.
Across eight seed-by-stage clusters, the output head carries median
\OutputHeadShare{} of absolute group-local response, compared with
\InputEmbeddingShare{} for the input embedding and below $0.1\%$ for each
remaining group (Figure~\ref{fig:localization-repair}A).  

The localization motivates a selective-reset comparison for the
age-16 fault $(m_t,v_{t-16})$.  It zeros only output-head $m$ while retaining
historical $v$ and all non-head state.  After $h$ gradients on the reset
branch,
\begin{align}
 m^R_{t+h}&=(1-\beta_1)\sum_{j=0}^{h-1}\beta_1^j g_{t+h-j},\\
 v^R_{t+h}&=\beta_2^h v_t^{\mathrm{old}}+
 (1-\beta_2)\sum_{j=0}^{h-1}\beta_2^j g_{t+h-j}^2 .
\end{align}
Weighted Cauchy--Schwarz therefore gives
\begin{equation}
 |m^R_{t+h}|^2\le
 \frac{(1-\beta_1)^2}{1-\beta_2}
 \left(\sum_{j=0}^{h-1}q^j\right)v^R_{t+h}.
 \label{eq:reset-coverage}
\end{equation}
The new numerator is covered by denominator mass from the same gradients;
retained historical $v$ only adds nonnegative support.  The statement is valid
on the reset branch's own closed-loop gradient sequence. The following
experiments measure the resulting recovery quality.

On one untied 70M trajectory, head-$m$ reset lowers mean risk from
\SelectiveRepairSeventyFaultMean{} to \SelectiveRepairSeventyMean{} and
removes median \SelectiveRepairSeventyFraction{} of measured fault response.
Across two Pythia-1B trajectories it lowers mean risk from
\SelectiveRepairOneBFaultMean{} to \SelectiveRepairOneBMean{} and removes
median \SelectiveRepairOneBFraction{}.  Input-embedding, non-head, equal-size
non-head, and reset-both controls do not match it
(Figure~\ref{fig:localization-repair}B--C). Several clusters remain above
$0.01$, and global rollback gives a smaller residual response.

\fullfigure{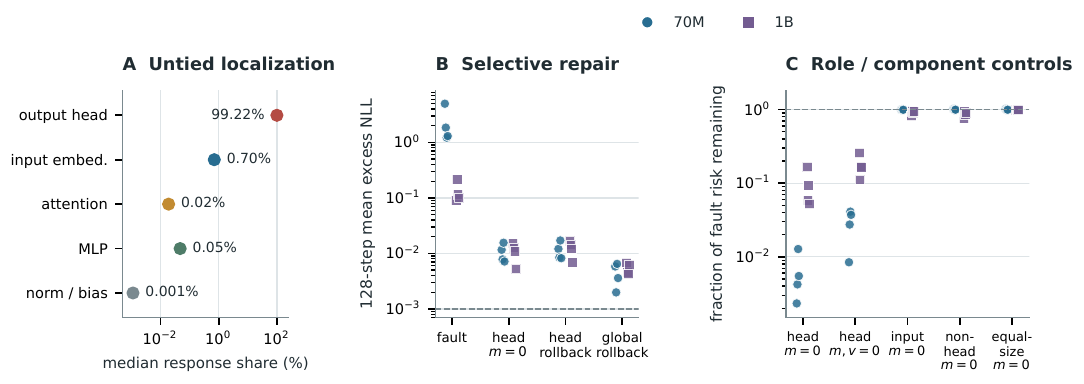}{
\textbf{Output-head localization guides selective reset.}
(A) Median absolute group-local response share in the untied 70M battery.
(B) Absolute 128-update risk for the fault and repair choices at 70M and 1B;
points show the checkpoint stages.  (C) Remaining-fault fractions
for role-, component-, and size-matched controls.}
{fig:localization-repair}

\FloatBarrier
\clearpage
\section{Mechanisms and State Construction}
\label{app:mechanisms}
\subsection{Coverage Bound and Moment-Coherent Companion}
\label{app:coverage}

For one coordinate, define
\[
 a_k=(1-\beta_1)\beta_1^{s-k},\qquad
 b_k=(1-\beta_2)\beta_2^{r-k}.
\]
When $s\le r$, $v_r$ includes every squared gradient indexed by $k\le s$.
Weighted Cauchy--Schwarz gives
\begin{align}
 |m_s|^2
 &=\left|\sum_{k=1}^{s}a_k g_k\right|^2\\
 &\le
 \left(\sum_{k=1}^{s}\frac{a_k^2}{b_k}\right)
 \left(\sum_{k=1}^{s}b_k g_k^2\right)
 \le C_{s,r}v_r ,
\end{align}
where
\begin{align}
 \sum_{k=1}^{s}\frac{a_k^2}{b_k}
 &=\frac{(1-\beta_1)^2}{1-\beta_2}
   \sum_{k=1}^{s}\frac{\beta_1^{2(s-k)}}{\beta_2^{r-k}}\\
 &=\frac{(1-\beta_1)^2}{1-\beta_2}
   \beta_2^{-(r-s)}
   \sum_{j=0}^{s-1}\left(\frac{\beta_1^2}{\beta_2}\right)^j
 =C_{s,r}.
\end{align}
The actual transplants retain the current clock $t$.  With current-clock bias
correction,
\begin{equation}
 \frac{|\widehat m_s|^2}{\widehat v_r}
 \le C_{s,r}\frac{1-\beta_2^t}{(1-\beta_1^t)^2}.
\end{equation}
Adding $\epsilon>0$ to AdamW's denominator can only reduce the corresponding
coordinatewise preconditioned magnitude.  For fixed or bounded $r-s$, the
shared-history sum is bounded by $(1-q)^{-1}$ when $q<1$.  The prefactor
$\beta_2^{-(r-s)}$ prevents an unqualified bound for a source gap that itself
grows without limit.

For $s>r$, choose the gradients up to $r$ and hence $v_r$ as fixed, then scale
one gradient in $(r,s]$ arbitrarily.  It enters $m_s$ but not $v_r$, so no
amplitude-independent bound can depend only on the four scalar indices and
decays.  A data-dependent comparison remains available.  Define
\begin{equation}
 \bar g^2_{r+1:s}=
 \frac{1-\beta_2}{1-\beta_2^{s-r}}
 \sum_{k=r+1}^{s}\beta_2^{s-k}g_k^2 .
\end{equation}
The EMA recurrence yields
\begin{align}
 v_s&=\beta_2^{s-r}v_r+
 (1-\beta_2^{s-r})\bar g^2_{r+1:s},\\
 \frac{v_s}{v_r}
 &=1+(1-\beta_2^{s-r})
 \left(\frac{\bar g^2_{r+1:s}}{v_r}-1\right)
 =\Lambda_{r:s}.
\end{align}
For positive denominators, the fault $(m_s,v_r)$ and companion $(m_s,v_s)$ have the same
numerator, giving
\begin{equation}
 \frac{m_s^2}{v_r}=\frac{m_s^2}{v_s}\Lambda_{r:s}.
 \label{eq:companion}
\end{equation}
$\Lambda_{r:s}$ exceeds one precisely when the missing interval has larger
weighted squared-gradient load than the older $v_r$.  This identity explains
why source order changes the available guarantee, while leaving functional
magnitude dependent on the realized history and current training state.

\FloatBarrier
\subsection{Prospective \texorpdfstring{$q$}{q} Tests and Realized Forcing}
\label{app:q-forcing}
\label{app:q}

\fullfigure{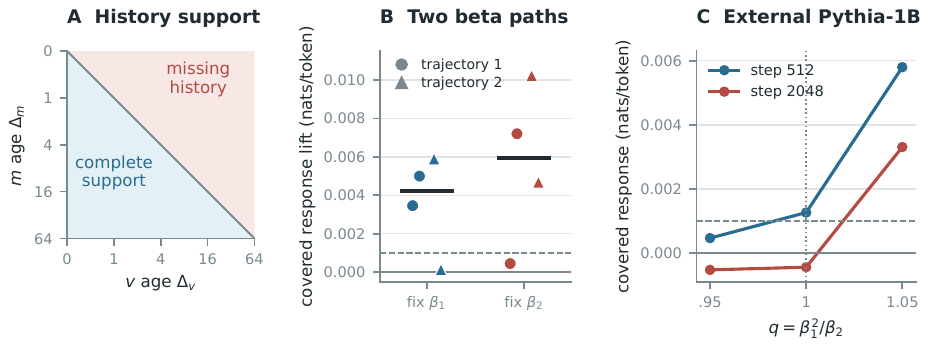}{
\textbf{Covered pairs become more sensitive in the decay-rate test.}
(A) Source ages that give history coverage. (B) Increase in the
14-cell covered median when $q$ rises from $0.95$ to $1.05$, along
two decay-rate paths; each point is a seed--checkpoint comparison.
(C) The covered median over four cells in the separate Pythia-1B test.
The underlying response is signed NLL minus FULL, time-averaged
over the first 128 updates.}
{fig:q-prediction}

\fullfigure{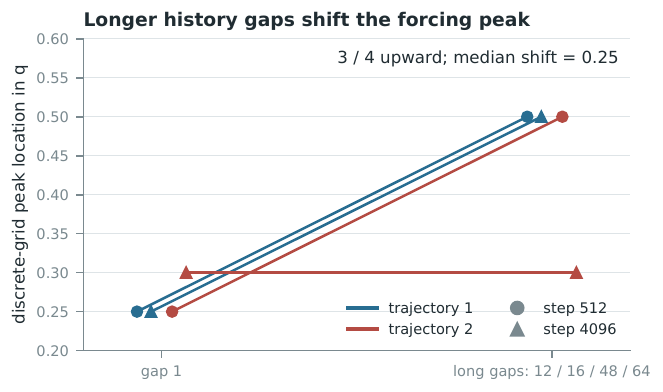}{
\textbf{History gap changes the location of the forcing peak.}
Each line connects the discrete-grid peak at gap one to
the median peak across gaps 12/16/48/64 in the same seed--stage row.
Three of four rows shift upward. This first-update diagnostic complements
the covered-side prediction in Figure~\ref{fig:q-prediction}.}
{fig:coverage-injection}

The first-update output-head forcing statistic in the gap experiment is
\begin{equation}
 F(q,d)=\|u^{\mathrm{head}}_{\mathrm{fault}}(q,d)
 -u^{\mathrm{head}}_{\mathrm{FULL}}(q)\|_2.
 \label{eq:forcing}
\end{equation}

\paragraph{Two independent crossings.}
The prospective 70M experiment varies $\beta_2$ at fixed $\beta_1$ and varies
$\beta_1$ at fixed $\beta_2$.  Both paths cross
$q=\beta_1^2/\beta_2$ from $.95$ to $1.05$.  Covered-side lifts are positive
along both paths; different beta pairs matched on $q$ retain median
surface-profile Spearman \MatchedQSpearman{}.  The uncovered triangle remains
far larger in absolute magnitude but generally moves in the opposite
direction: all four seed-by-stage region medians decline on each path, while
the endpoint cell direction is \FixedBetaOneUpperDecline{} and
\FixedBetaTwoUpperDecline{}.  An untied Pythia-1B anchor declines at
\ExternalUpperStages{} measured stages. Increasing $q$ therefore redistributes
response between the covered and uncovered regions.

\paragraph{History-gap peak shift.}
The two-seed gap experiment uses two stages per trajectory and
tests a $q$ grid concentrated around a predicted forcing maximum.  At each
$(q,d)$, forcing is the first-update output-head update gap
$F(q,d)=\|u^{\mathrm{head}}_{\mathrm{fault}}(q,d)-
u^{\mathrm{head}}_{\mathrm{FULL}}(q)\|_2$.  Long gaps move the
discrete-grid peak upward relative to gap one in
\GapPeakShiftPrevalence{} environments, by median \GapPeakShift{} in $q$.
Across all cells, the exclusive-history kernel has Spearman
\KernelForcingSpearman{} with forcing, but it does not beat a simpler
common-hump baseline in both cross-seed folds. The peak shift and its history
dependence are the robust findings of this comparison.

For a gap $d=s-r>0$, the exclusive-history kernel score is
\[
 K(\beta_1,d)=\left[\frac{\beta_1^2(1-\beta_1)}{1+\beta_1}
 (1-\beta_1^{2d})\right]^{1/2}.
\]
It is the coefficient norm of the missing numerator history after one
further recurrence, $\beta_1(1-\beta_1)\sum_{j=0}^{d-1}\beta_1^j g_{s-j}$.
The common-hump score is $H(\beta_1)=\beta_1(1-\beta_1)$.
Each cross-seed fit predicts $\log_{10}F$ by least squares using an intercept,
stage and source-cell indicators, and either $\log_{10}K$ or $\log_{10}H$;
the other seed supplies the test fold, scored by log-scale RMSE.

\paragraph{Exact first-update factorization.}
Compare a fault $F=(m_s,v_r)$ and moment-coherent companion $C=(m_s,v_s)$ under the
same current gradient, parameters, clock, and learning rate.  Let $\widehat
m_i$ be their common post-gradient bias-corrected numerator and
$d_{F,i},d_{C,i}$ the corresponding denominators.  Weight decay cancels, and
the squared output-head update gap is exactly
\begin{equation}
 E=\lVert u_F-u_C\rVert_2^2
 =\eta^2 L_m\bar D P^\star,\qquad
 L_m=\sum_i\widehat m_i^2,\quad
 \bar D=\frac1n\sum_i(d_{F,i}^{-1}-d_{C,i}^{-1})^2,
 \label{eq:first-step-factorization}
\end{equation}
with normalized coordinate-overlap factor
\begin{equation}
 P^\star=
 \frac{n\sum_i\widehat m_i^2(d_{F,i}^{-1}-d_{C,i}^{-1})^2}
 {(\sum_i\widehat m_i^2)
  (\sum_i(d_{F,i}^{-1}-d_{C,i}^{-1})^2)} .
\end{equation}
$P^\star=1$ is the fixed-marginal random-pairing reference.

Across the fixed-$\beta_1$ endpoints, increasing $q$ raises numerator
load and denominator defect in \QLoadIncrease{} and \QDefectIncrease{} cells,
respectively, but lowers overlap in \QPairingProtective{} and net squared gap
in \QGapDecline{}.  Median log changes are \QLogLoadMedian{},
\QLogDefectMedian{}, \QLogPairingMedian{}, and \QLogGapMedian{}.  The exact
decomposition residual is numerical zero.  The first-step gap has pooled
Spearman \NaturalGapSpearman{} with later natural response
(Figure~\ref{fig:forcing-appendix}A). The matched-impulse experiment in
Section~\ref{app:directions} then isolates directional gain by holding the
perturbation radius fixed.

\fullfigure{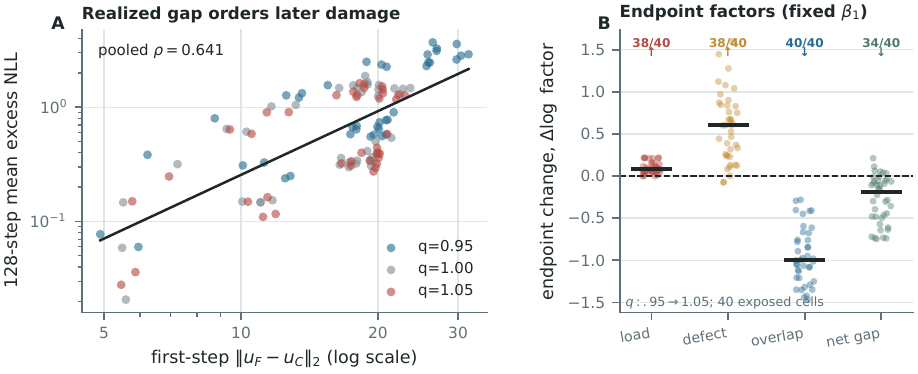}{
\textbf{First-update geometry connects history to later response.}
(A) The realized output-head update gap orders later functional response.
(B) Along the
fixed-$\beta_1$ endpoints, numerator load and denominator defect usually
increase with $q$, coordinate overlap always falls, and the net gap falls in
34/40 cells.  Each point is a grid cell in a seed--stage environment.}
{fig:forcing-appendix}

\FloatBarrier
\subsection{Equal-Radius Directions and the Local Response Expansion}
\label{app:directions}

\paragraph{Direction construction.}
Within each untied NeoX-style 70M seed--stage environment, we compute the output-head
first-update delta of the $q=.4$ upper source cell
$(\Deltam,\Deltav)=(0,16)$ relative to FULL.  This defines the upper unit
direction and its raw norm.  The lower direction uses the corresponding
$(16,0)$ delta, normalized to the same radius.  A deterministic Gaussian
direction is also normalized to that radius.  None uses validation outcomes.
Within that environment, we inject the same fixed vector into every tested
$q$ runtime and continue for 128 updates.  The $\alpha=0$ pair,
$\alpha\in\{.5,1,2\}$ upper scaling, and
matched lower/random branches check endpoint semantics and radius dependence.

For $\alpha=1$, the median absolute functional responses are
\DirectionUpperMedian{} (interquartile range $0.955$--$2.001$),
\DirectionLowerMedian{} (IQR $0.045$--$0.155$), and
\DirectionRandomMedian{} (IQR $0.0067$--$0.0121$).  All four
seed--stage $q$ profiles vary by more than the $0.001$ resolution, but one is
non-monotone. Median parameter-distance retention $\rho_{128}$
(Equation~\ref{eq:retention}) is \DirectionRetentionMedian{}.
The equal-radius contrasts and retained
displacement establish directional sensitivity and persistent trajectory effects.

\fullfigure{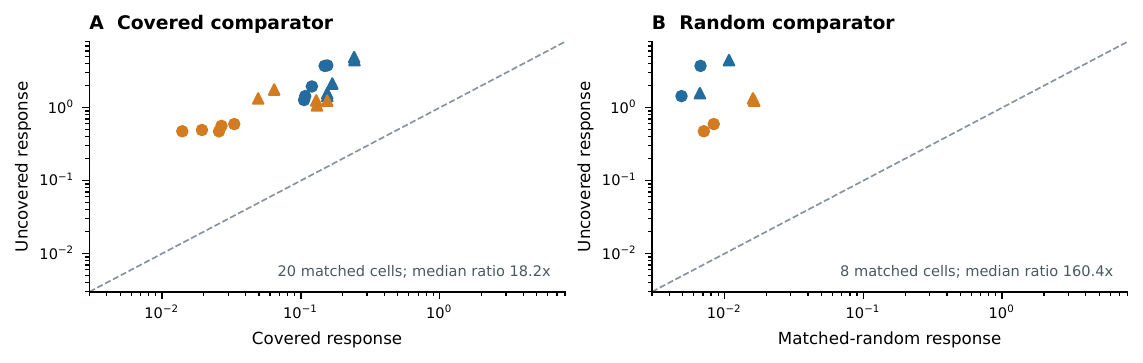}{
\textbf{Complete equal-radius direction comparisons.}
Both panels plot the 128-update time mean of absolute NLL differences
from the matched reference for output-head perturbations at the same radius.
Left: 20 uncovered--covered pairs. Right: eight uncovered--random pairs.
Markers distinguish seeds and colors distinguish source stages.}
{fig:directional-detail}

\paragraph{Local response expansion.}
The directional model contains 70,378,496 parameters.
For augmented state $x=(\theta,m,v,c)$ and fixed exogenous batches and
randomness $\omega_k$, write
\begin{equation}
 x_{k+1}=F_k(x_k;\omega_k),\qquad \delta x_0=E_s\delta s.
 \label{eq:augmented-dynamics}
\end{equation}
Along the reference trajectory, with Jacobian $J_k$ and parameter projection
$P_\theta$, the local readout is
\begin{equation}
 \delta\theta_h\approx P_\theta J_{h-1}\cdots J_0E_s\delta s,
 \qquad \Delta L(h)\approx g_h^\top\delta\theta_h+
 \tfrac12\delta\theta_h^\top\mathcal H_h\delta\theta_h .
 \label{eq:local-response}
\end{equation}
This local approximation separates injection, propagation, and readout;
the experiments measure their combined effect along the actual trajectory.
Here $g_h=\nabla_\theta L_{\mathrm{val}}(\theta_h)$ and
$\mathcal H_h=\nabla_\theta^2L_{\mathrm{val}}(\theta_h)$ are the validation
gradient and Hessian at the reference endpoint, rather than the training-batch gradient.

The linear
readout term is necessary because the outcome is a signed loss difference
that need not be nonnegative; a positive-semidefinite quadratic form alone
cannot represent both signs.  The
quadratic term captures curvature-mediated directional gain.
For the specific operation of completely resetting $m$, Appendix~\ref{app:natural-response}
controls the response-expansion residual through an exact compensated-state representation.

The equal-radius experiment retains the following parameter-distance ratio at update 128:
\begin{equation}
 \rho_{128}=
 \frac{\|\theta^{\mathrm{impulse}}_{128}-\theta^{\mathrm{reference}}_{128}\|_2}
 {\|\theta^{\mathrm{impulse}}_0-\theta^{\mathrm{reference}}_0\|_2},
 \qquad \operatorname{median}(\rho_{128})=\DirectionRetentionMedian{}.
 \label{eq:retention}
\end{equation}

\FloatBarrier
\subsection{Inherited decay and closed-loop forcing}
\label{app:inherited-decay}
Identical gradients imply
\begin{equation}
 \delta m_K=\beta_1^K\delta m_0,\qquad
 \delta v_K=\beta_2^K\delta v_0.
 \label{eq:contraction}
\end{equation}
With each branch following its own gradients, the exact recurrences are
\begin{align}
 \delta m_h&=\beta_1^h\delta m_0+
 (1-\beta_1)\sum_{k=1}^{h}\beta_1^{h-k}\delta g_k,\label{eq:closed-loop-m}\\
 \delta v_h&=\beta_2^h\delta v_0+
 (1-\beta_2)\sum_{k=1}^{h}\beta_2^{h-k}
 \bigl[(g_k^F)^2-(g_k^C)^2\bigr].\label{eq:closed-loop-v}
\end{align}
The first terms describe inherited state; the sums describe state generated by divergent gradients. Appendix~\ref{app:dynamics} decomposes their update effects.

\FloatBarrier
\subsection{Closed-Loop Dynamics and Long-Horizon Evaluation}
\label{app:dynamics}

\fullfigure{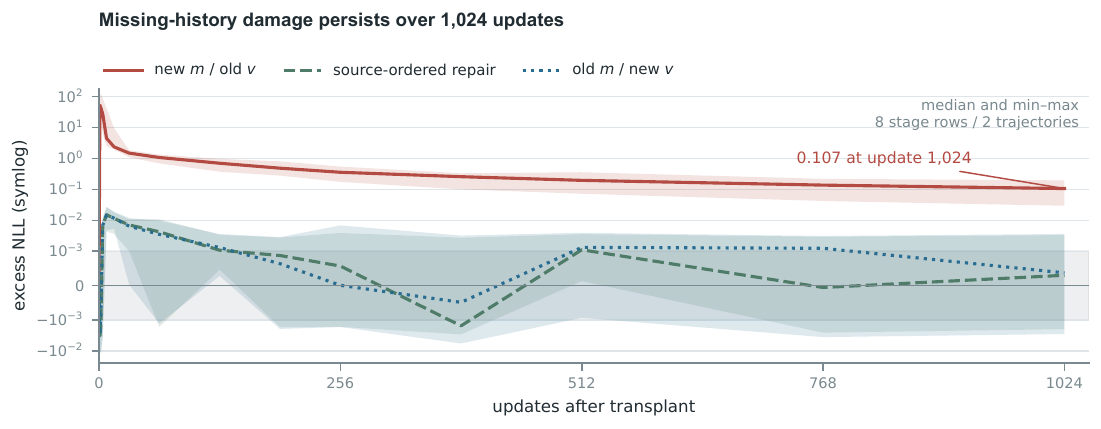}{
\textbf{A mismatched moment pair can affect the loss beyond the first updates.}
An age-16 mismatch and two comparison pairings followed for 1,024
updates on two 70M runs. Lines give the median signed NLL difference
from FULL; shading gives the full range, both pooled over eight
checkpoints (four per run). The loss axis is symmetric-log,
linear in the shaded $\pm0.001$ band.}
{fig:long-horizon}

\paragraph{Endpoint-clamp protocol.}
The duration experiment fixes $K\in\{1,2,4,8,16\}$.  For the first $K$
updates it keeps the fault moments, executes the natural branch, and then
replaces the output-head parameter endpoint with the paired moment-coherent endpoint.
After update $K$ the clamp is released.  Every $K$ receives the same
post-release event-time horizon.
The post-release residual falls from roughly $84\%$ at $K=1$ to $1.6\%$ at
$K=16$ (Figure~\ref{fig:bounded-dynamics}A).  The exact common-gradient
contraction in Equation~\ref{eq:contraction} explains why longer co-evolution
reduces inherited state, while the natural recurrence
Equations~\ref{eq:closed-loop-m}--\ref{eq:closed-loop-v} in
Appendix~\ref{app:inherited-decay} explain why one
corrected endpoint is insufficient.

\paragraph{Exact update-channel decomposition.}
Let $\mathcal A(\xi,g)$ be the adaptive output-head update excluding
decoupled weight decay, with optimizer state $\xi$.  For the natural fault
and moment-coherent branches,
\begin{equation}
\begin{aligned}
 \Delta u_t &= H_t+F_t+P_t,\\
 H_t &= \mathcal A(\xi_t^F,g_t^C)-\mathcal A(\xi_t^C,g_t^C),\\
 F_t &= \mathcal A(\xi_t^F,g_t^F)-\mathcal A(\xi_t^F,g_t^C),\\
 P_t &= -\eta\lambda(\theta_t^F-\theta_t^C).
\end{aligned}
\label{eq:dynamic-decomposition}
\end{equation}
$H_t$ changes moment state under the reference gradient, $F_t$ changes the
gradient at fixed fault state, and $P_t$ is the remaining weight-decay term.
The three terms telescope to the exact update difference.

Reference-gradient replay supplies $g_t^C$ to the fault branch and suppresses
parameter-conditioned gradient adaptation.  It exposes a much larger
open-loop response than the natural trajectory
(Figure~\ref{fig:bounded-dynamics}B). In four paths, the
state-mediated and gradient-adaptation channels have negative cosine at all
\NegativeFeedbackCount{} measured nonzero lags; the combined adaptive-channel
gain is below one at \NetGainCount{} (panel C).  Natural feedback is therefore
opposing over these paths, but not fast enough to erase the accumulated
displacement.

\fullfigure{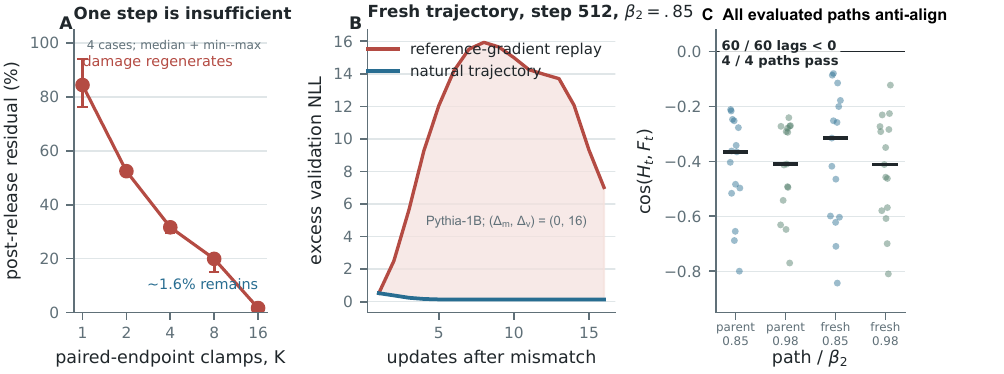}{
\textbf{Bounded interventions distinguish state regeneration from gradient
feedback.} (A) One corrected parameter endpoint is insufficient; longer
clamping lets the hidden moments relax under shared endpoints.  (B)
Reference-gradient replay exposes the state-mediated open-loop response for
one representative path. (C) Measured natural adaptation anti-aligns
with that channel at all 60 measured nonzero lags across four paths.}
{fig:bounded-dynamics}

\paragraph{Long-horizon evaluator.}
The 1,024-update extension preserves target weights, moment sources, clock,
scheduler, RNG, and future stream.  The evaluator contains eight fixed shards,
48 length-256 sequences per shard, and 255 next-token targets per sequence:
\FreshValidationSequences{} sequences and \FreshTargetPositions{} positions.
Each continuation processes \ContinuationPositions{} next-token positions.
The evaluator is shared by eight checkpoints from two training trajectories.

At update one, median absolute NLL is $59.31$ for new-$m$/old-$v$ and $6.37$
for FULL.  At update 1,024 they are $6.267$ and $6.160$; the median signed
excess is \LongEndpointMedian{}.  Updates 128--1,024 contain median
\LongTailSignedMedian{} of signed trapezoidal response area, and updates
512--1,024 contain \LongLateHalfMedian{}.  The expanded versus original
0--128 evaluator has slope \FreshCalibrationSlope{}, concordance
\FreshCalibrationCCC{}, and identity MAE \FreshIdentityMAE{}.  Removing token
types selected on disjoint shards by the top 1\% or 5\% of positive response
mass retains median \TrimOneSignedRetained{} and \TrimFiveSignedRetained{} of
signed mass. The long-horizon response remains visible with wider evaluation
coverage and after removing the most responsive token types.

\FloatBarrier
\subsection{A coherent-moment envelope: invariance and repair}
\label{app:application-envelope}

\paragraph{An invariant for uncorrected moments.}
For fixed $0\le\beta_1<1$, $0<\beta_2<1$, and $\beta_1^2<\beta_2$, define
\begin{equation}
 C=\frac{(1-\beta_1)^2}{(1-\beta_2)(1-\beta_1^2/\beta_2)},\qquad
 \mathcal E_C=\{(m,v):v_i\ge0,\ m_i^2\le Cv_i\ \text{for every }i\}.
 \label{eq:application-envelope}
\end{equation}
With $m^+=\beta_1m+(1-\beta_1)g$ and
$v^+=\beta_2v+(1-\beta_2)g^2$, weighted Cauchy--Schwarz yields
\begin{equation}
 (m^+)^2\le
 \left[\frac{\beta_1^2C}{\beta_2}+\frac{(1-\beta_1)^2}{1-\beta_2}\right]
 [\beta_2v+(1-\beta_2)g^2]=Cv^+.
 \label{eq:application-invariance}
\end{equation}
Thus $\mathcal E_C$ is forward invariant for arbitrary future gradients,
including a repaired branch's own gradients, in exact arithmetic.
Zero-initialized coherent histories satisfy the tighter finite-history constant
$C_t=C[1-(\beta_1^2/\beta_2)^t]\le C$. The chosen betas give $C=19/14$.
This is the same-source specialization of the coverage argument; a covered
pair with a nonzero source gap uses the larger gap-dependent bound in
Equation~\ref{eq:coverage}, and can violate this particular coherent envelope.

\paragraph{Projection and its implementation.}
For fixed valid $v$, the coordinatewise Euclidean projection is
\begin{equation}
 \widetilde m_i=\operatorname{sign}(m_i)
 \min\{|m_i|,\sqrt{Cv_i}\},\qquad \widetilde v_i=v_i.
 \label{eq:application-projection}
\end{equation}
It preserves sign and healthy coordinates, and forces $m_i=0$ where $v_i=0$.
Nonfinite moments or negative $v$ fail validation. The implementation compares
in FP64 chunks and rounds repaired caps inward, leaving healthy coordinates
unchanged. Subsequent finite-precision updates are subject to rounding.
Bias correction uses the preserved clock, and decoupled decay is outside the
adaptive-moment constraint. A sign-reversed first moment can satisfy the
envelope while giving an ascent direction, so it is not a convergence or NLL
guarantee. Empirically, resetting $m$ alone and resetting both moments give
a second illustration: both are inside
the envelope, but retaining $v$ materially changes their response.

The four-corner summary is in Table~\ref{tab:application-matched64}.

\paragraph{Completing the source-order comparison.}
The new-$m$/old-$v$ stress comparison uses
step 512, age 64, for both seeds. Table~\ref{tab:application-matched64} summarizes
all four source combinations on the shared grid $0,1,2,4,8,16,32,64$.
The four source combinations share a 64-update horizon. Both the reversed source
order and old coherent pair stay near FULL compared with the large
new-$m$/old-$v$ response.

Figure~\ref{fig:application-envelope} shows the stress trajectories;
Table~\ref{tab:application-envelope} supplies all healthy-state controls.
\begin{table}[!htbp]
\centering\small
\caption{All 24 envelope-block records: mean signed excess NLL versus FULL over 64 updates. Four envelope actions are exact no-op aliases. Envelope/reset act once; adaptive clipping is applied at every update.}
\label{tab:application-envelope}
\setlength{\tabcolsep}{4pt}
\begin{tabular}{@{}llrr@{}}
\toprule
Initial state & Action & Seed 1 & Seed 2 \\
\midrule
FULL & Unmodified & +0.00000 & +0.00000 \\
FULL & Envelope & +0.00000 & +0.00000 \\
FULL & Reset m & -0.00904 & -0.00862 \\
FULL & Adaptive clip & -0.00060 & +0.00000 \\
Old coherent & Unmodified & +0.00724 & +0.00888 \\
Old coherent & Envelope & +0.00724 & +0.00888 \\
Old coherent & Reset m & -0.00315 & -0.00592 \\
Old coherent & Adaptive clip & +0.00613 & +0.00888 \\
New m / old v & Unmodified & +19.41069 & +24.31780 \\
New m / old v & Envelope & +0.00744 & +0.00962 \\
New m / old v & Reset m & -0.00315 & -0.00592 \\
New m / old v & Adaptive clip & -0.01104 & -0.01041 \\
\bottomrule
\end{tabular}
\end{table}

\paragraph{One-time repairs and continuous clipping.}
The bounded block contains FULL, the old coherent pair, and the stress state, each with unmodified,
one-time envelope projection, one-time $m$ reset, or direct adaptive-update
clipping (Table~\ref{tab:application-envelope}). Unlike projection/reset,
clipping acts at \emph{every} one of the 64 updates. Its fixed threshold is
the L2 norm of FULL's initial bias-corrected moment ratio before the next
gradient; each actual post-gradient adaptive displacement is clipped to that
norm, with decoupled decay retained exactly.

Before intervention, stress violations occupy $2.619\%$ and $2.722\%$ of
coordinates but account for $99.9985\%$ and $99.9989\%$ of the squared
\emph{stored-moment} adaptive ratio. These are pre-gradient diagnostics, not
measurements of the actual first optimizer step. The unmodified curves reach
NLL peaks of $192.77$ and $263.67$ on the evaluation grid and remain above
FULL by $1.161$ and $1.340$ at update 64. Projection removes the large transient
(Figure~\ref{fig:application-envelope}), yet $m$ reset has lower signed mean
excess in both seeds, while projection has smaller endpoint excess.
Projection leaves FULL and the old coherent pair exactly unchanged in both seeds.
Resetting $m$ also lowers FULL's short-window signed mean. Projection
selectively acts on envelope violations, while reset changes admissible and
violating states alike.

\begin{table}[!htbp]
\centering\small
\caption{Mean excess NLL on the common 64-update grid at step 512, age 64, with fixed current weights and clock. The four corners use matched matrix and stress records.}
\label{tab:application-matched64}
\setlength{\tabcolsep}{4pt}
\begin{tabular}{@{}lrr@{}}
\toprule
Moment sources & Seed 1 & Seed 2 \\
\midrule
$m_t,v_t$ & +0.00000 & +0.00000 \\
$m_s,v_s$ & +0.00724 & +0.00888 \\
$m_s,v_t$ & +0.01181 & +0.01141 \\
$m_t,v_s$ & +19.41069 & +24.31780 \\
\bottomrule
\end{tabular}
\end{table}

\fullfigure{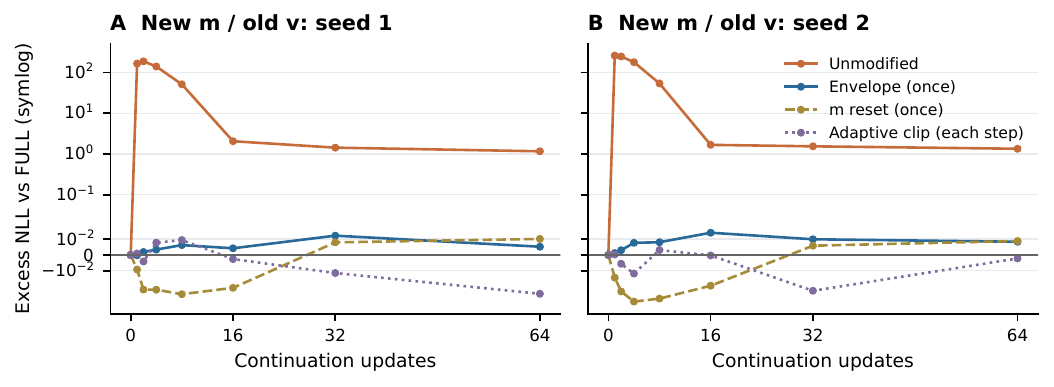}{
\textbf{Coverage-guided constructions remove a large source-mismatch transient.}
Two initialization seeds at step 512, age 64. One-time envelope projection
and one-time $m$ reset both suppress the new-$m$/old-$v$ response. The
continuous update-clipping control acts at every step. Signed symmetric-log
axes (linear threshold $0.02$) resolve both the transient and near-FULL curves.}
{fig:application-envelope}

At step 512, age 64, new $m$/old $v$ yields 64-update mean excess NLL $19.41/24.32$ across the two seeds, versus $0.00724/0.00888$ for the old coherent pair on the same grid. One-time projection reduces it to $0.00744/0.00962$, and resetting $m$ to $-0.00315/-0.00592$. Among envelope-admissible states, keeping $v$ gives 512-update mean excess $-0.00176$, compared with $+0.02973$ after removing both moments (Table~\ref{tab:application-matrix}).

\FloatBarrier
\subsection{Recovery information: state choice and finite-range uncertainty}
\label{app:recovery-information}

The coverage envelope describes coherent source states. We use it to compare
how much of FULL's adaptive-update sequence can be recovered after one moment
is omitted. The analysis isolates source information by supplying the same
future gradients to all branches. Retaining $v$ bounds the lost numerator
history, normalized by its denominator, with the decaying factor $\rho^k$,
where $\rho=\sqrt q$.
This same rate controls the reset input under natural gradient feedback in
Appendix~\ref{app:natural-response}.

\paragraph{Model and recovery information.}
Fix a scalar source $(m_0,v_0)$ at optimizer clock $t\ge2$, with $v_0>0$.
For $k=1,\ldots,H$, let
\begin{equation}
 \begin{aligned}
 m_k&=\beta_1m_{k-1}+(1-\beta_1)g_k,&
 v_k&=\beta_2v_{k-1}+(1-\beta_2)g_k^2,\\
 u_k&=-\eta b_k\frac{m_k}{\sqrt{v_k}+e_k},&
 b_k&=\frac{\sqrt{1-\beta_2^{t+k}}}{1-\beta_1^{t+k}},\quad
 e_k=\epsilon\sqrt{1-\beta_2^{t+k}}.
 \end{aligned}
 \label{eq:ri-filter}
\end{equation}
Here $0<\beta_1,\beta_2<1$, $\rho=\beta_1/\sqrt{\beta_2}=\sqrt q<1$,
$\eta>0$ is constant, and weight decay is zero. Write
$a=1-\beta_2$, $b_-=\sqrt{1-\beta_2^{t+1}}$,
$b_+=(1-\beta_1^{t+1})^{-1}$, $A=\eta b_+$ and
$M=(1-\beta_1)/(1-\rho)$, so $b_-\le b_k\le b_+$.
The constant $C$ in Equation~\ref{eq:recovery-envelope-main} is
$(1-\beta_1)^2/[a(1-q)]$; its finite-history version is $C_t=C(1-q^t)$.

A causal recovery rule $D$ knows the retained moment report $I$, source
parameter, clock, hyperparameters, horizon and declared source class. At step
$k$ it observes $g_{1:k}$ and outputs a displacement $d_k$.
Discarded history is unavailable, including through past-training replay;
reports contain ordinary moment values. Define
\begin{equation}
 L_H(D;s,g)=\sum_{k=1}^H|d_k-u_k(s,g)|,\qquad
 \mathfrak R_H^{\mathrm{keep}\ j}
 =\inf_{D\ \mathrm{causal}}\sup_{\substack{s\in\mathcal S_{l,u}\\g\in\mathbb R^H}}
 \mathbb E_D L_H(D;s,g),\quad I=j(s),
 \label{eq:ri-risk}
\end{equation}
where $j=m$ or $v$, and
$\mathcal S_{l,u}=\{(m,v):l\le v\le u,\ m^2\le C_t v\}$.
Internal randomness is independent of the hidden source. We also use the
conditional risk $\mathcal R_H^*(m;[l,u],\epsilon)$ when $m$ is known and
only $v\in[l,u]$ is hidden. All gradients are finite real numbers; the
worst-case sequence may depend on $H$. These risks measure recovery of
FULL's updates. Natural-training NLL is evaluated in Section~\ref{sec:validation}.

\paragraph{Reachable sources.}
The finite-history envelope is exact. For zero-initialized moments after
$t$ gradients $h_1,\ldots,h_t$, set
$z_j=\sqrt{a\beta_2^{t-j}}h_j$ and
$w_j=(1-\beta_1)\beta_1^{t-j}/\sqrt{a\beta_2^{t-j}}$.
Then $v_0=\|z\|^2$, $m_0=w^\top z$ and $\|w\|^2=C_t$.
For $t\ge2$, a sphere of radius $\sqrt{v_0}$ projects onto the whole interval
$[-\sqrt{C_t v_0},\sqrt{C_t v_0}]$ along $w$.
Thus every state in $\mathcal S_{l,u}$ is attainable by a finite history.
At $\epsilon=0$, one can choose a representative with $h_1\ne0$;
for $t=2$ the two representatives cannot both have first coordinate zero
and the same projection, and for $t>2$ the nonextremal slice is a sphere
not contained in that hyperplane. Extremal representatives are parallel to $w$.
The earlier parameter initialization can be chosen to give the same source
parameter; the source class does not fix that earlier initialization.

The hidden-$v$ witnesses below admit a stronger construction. Set
$h_1=B>0$, $h_2=-\beta_1B$, and all later $h_j=0$. Then
$m_0=0$ and $v_0=a(\beta_2+\beta_1^2)\beta_2^{t-2}B^2$.
At $\epsilon=0$, the first bias-corrected adaptive displacement is independent
of $B$, and all later ones are zero. Different $B$ therefore realize any
fixed $l,u>0$ from the same earlier parameter initialization and with the
same source parameter and clock. Their past gradient histories differ.

\paragraph{Exact recovery with $v$ retained.}
Condition on an observed $v>0$ and $|m_0|\le\sqrt{C_t v}$. For any
$\epsilon\ge0$, the exact minimax risk is
\begin{equation}
 K_H(v,\epsilon)=\sqrt{C_t v}\sum_{k=1}^H
 \frac{\eta b_k\beta_1^k}{\beta_2^{k/2}\sqrt v+e_k}.
 \label{eq:ri-keepv}
\end{equation}
REBUILD\_M attains it. Its difference from FULL in the numerator is
$-\beta_1^k m_0$, its second moment is identical, and
$v_k\ge\beta_2^k v$, giving the upper bound. For the lower bound, take
$m_0=\pm\sqrt{C_t v}$ and $g_{1:H}=0$. The two FULL update sequences
are opposite and have distance $2K_H$; they give any recovery rule identical
observations. The triangle inequality makes its error at least $K_H$ in
one world. Coupling a randomized rule with the same random seed and taking
expectations proves the same lower bound. At $\epsilon=0$,
\begin{equation}
 \mathfrak R_H^{\mathrm{keep}\ v}
 =\eta\sqrt{C_t}\sum_{k=1}^H b_k\rho^k=\Theta(1).
 \label{eq:ri-exact-main}
\end{equation}
The exact value also holds for endpoint parameter error: the upper bound
follows by summation, and the witness updates have constant sign.

\paragraph{The conditional radius when $v$ is uncertain.}
With $m_0$ known, write
$p_k=\beta_1^k m_0+(1-\beta_1)\sum_{j=1}^k\beta_1^{k-j}g_j$,
$s_k=a\sum_{j=1}^k\beta_2^{k-j}g_j^2$ and
$U_k(z)=-\eta b_k p_k/(\sqrt{\beta_2^kz+s_k}+e_k)$.
The exact conditional radius is
\begin{equation}
 \mathcal R_H^*(m_0;[l,u],\epsilon)
 =\frac12\sup_g\sum_{k=1}^H|U_k(l)-U_k(u)|.
 \label{eq:ri-radius}
\end{equation}
For each observed gradient prefix, $U_k(z)$ lies between its endpoint
values. Their midpoint is a causal rule whose error is at most half the
endpoint gap. The same hidden endpoint attains this half-gap at every step.
Conversely, the two endpoint worlds are indistinguishable, so their sequence
distance lower-bounds twice the worst error of any rule, for every fixed $g$.
Taking the supremum proves the formula, also for randomized rules.
This midpoint is a witness for the unrestricted causal class, not generally
one Adam initialization; Equation~\ref{eq:ri-precision} below analyzes the
actual single-state implementation.

\paragraph{Tight joint dependence on horizon and range.}
Let $R=u/l>1$ and define
\begin{equation}
 J(R)=\int_1^\infty\left(S^{-1/2}-(S+R-1)^{-1/2}\right)^2dS
 =4\log\cosh\!\left(\frac{\log R}{4}\right).
 \label{eq:ri-J}
\end{equation}
For $m_0=0$ and $\epsilon=0$,
\begin{equation}
 \mathcal R_H^*(0;[l,u],0)
 \asymp\min\{H,\sqrt{HJ(R)}\}.
 \label{eq:ri-joint}
\end{equation}
Constants depend only on $\beta_1,\beta_2,t,\eta$, not on $H,l,R$.
An explicit upper bound, valid also for $\epsilon\ge0$, is
\begin{equation}
 B_H(R)=\frac A2\min\left\{\sqrt C H,
 \frac M{\sqrt a}\sqrt{HJ(R)}\right\}.
 \label{eq:ri-upper}
\end{equation}
To prove it, normalize
$x_j=g_j/(\sqrt l\beta_2^{j/2})$,
$S_k=1+a\sum_{j\le k}x_j^2$,
$P_k=(1-\beta_1)\sum_{j\le k}\rho^{k-j}x_j$ and
$h_R(S)=S^{-1/2}-(S+R-1)^{-1/2}$.
At $\epsilon=0$, the endpoint gap is $\eta b_k|P_k|h_R(S_k)$.
Since $S_k$ increases and $h_R$ decreases,
\begin{equation}
 \sum_k|P_k|h_R(S_k)
 \le M\sum_j|x_j|h_R(S_j)
 \le M\sqrt{H\sum_jx_j^2h_R(S_j)^2}
 \le\frac M{\sqrt a}\sqrt{HJ(R)}.
 \label{eq:ri-energy}
\end{equation}
The last inequality uses $a x_j^2=S_j-S_{j-1}$ and the right-endpoint
rectangle bound for the decreasing function $h_R^2$.
Also $P_k^2\le C(S_k-1)$, bounding each same-sign endpoint gap by $A\sqrt C$.
Equation~\ref{eq:ri-radius} gives Equation~\ref{eq:ri-upper}.
Positive $\epsilon$ only decreases the reciprocal-denominator gap.
For $\delta=R-1$, an antiderivative in Equation~\ref{eq:ri-J} is
$\log S+\log(S+\delta)-4\operatorname{arsinh}\sqrt{S/\delta}$.
Its endpoints give the stated expression, with
$J(R)\sim(\log R)^2/8$ near one and $J(R)\sim\log R$ at infinity.

Two explicit positive-gradient witnesses give the lower bound.
For $1<R\le2$, choose $x_k=1/\sqrt{aH}$. Then $S_k\le2$,
$P_k\ge(1-\beta_1)x_k$, and
$h_R(S_k)\ge(R-1)/[2(R+1)^{3/2}]$, yielding
\begin{equation}
 L_H^{\mathrm{small}}(R)=
 \frac{\eta b_-(1-\beta_1)(R-1)}{4\sqrt a(R+1)^{3/2}}\sqrt H
 \le\mathcal R_H^*(0;[l,u],0).
 \label{eq:ri-small}
\end{equation}
For $R\ge2$, take $r=R^{1/H}$, $S_k=r^k$ and
$x_k=\sqrt{(r-1)r^{k-1}/a}$.
Here $S_k\le R$ and $h_R(S_k)\ge(1-\sqrt{2/3})/\sqrt{S_k}$, so
\begin{equation}
 L_H^{\mathrm{large}}(R)=
 \frac{\eta b_-(1-\beta_1)(1-\sqrt{2/3})}{2\sqrt a}
 H\sqrt{1-R^{-1/H}}
 \le\mathcal R_H^*(0;[l,u],0).
 \label{eq:ri-large}
\end{equation}
On $1<R\le2$, $J(R)$ is uniformly comparable to $(R-1)^2$ and is less than
one. On $R\ge2$, use $1-e^{-z}\ge(1-e^{-1})\min\{z,1\}$ and
$J(R)\le\log R$. These facts prove the joint order in
Equation~\ref{eq:ri-joint}. Both witnesses have same-sign update gaps, so
the endpoint-parameter minimax risk has the same order.

\paragraph{Comparison on the same source class.}
For known nonzero $m_0$, splitting the inherited and new-gradient numerators
adds at most
\begin{equation}
 I_H(m_0,R)=\frac{\eta|m_0|}{2\sqrt l}(1-R^{-1/2})
 \sum_{k=1}^H b_k\rho^k
 \label{eq:ri-inherited}
\end{equation}
to $B_H(R)$. This follows by maximizing the reciprocal gap at zero new
second-moment mass. When $m_0^2\le C_0l$ for fixed $C_0$, this term is
$O(R-1)$ near one and $O(1)$ for $R\ge2$, and is absorbed by the joint order.
Choosing the witnesses' signs to agree with $m_0$ preserves the lower bound.

For a report $m_0$ from $\mathcal S_{l,u}$, its feasible interval is
$[l_m,u]$, where $l_m=\max\{l,m_0^2/C_t\}$.
Then $m_0^2\le C_t l_m$ and $u/l_m\le R$, giving a uniform upper bound.
The $m_0=0$ subclass supplies the lower bound. Consequently
\begin{equation}
 \mathfrak R_H^{\mathrm{keep}\ m}
 \asymp\min\{H,\sqrt{HJ(R)}\},\qquad
 \mathfrak R_H^{\mathrm{keep}\ v}
 =\eta\sqrt{C_t}\sum_{k=1}^H b_k\rho^k.
 \label{eq:ri-unified}
\end{equation}
This proves Proposition 1. If $l_m=u$, the conditional $v$ is known exactly.
At $R=1$, keeping $m$ therefore recovers FULL exactly; the comparison concerns
nonzero source uncertainty and its horizon dependence, rather than a ranking
at every finite horizon. In the lower witnesses, future gradients decay with
the inherited second moment, maintaining relative denominator uncertainty
despite decreasing absolute moment differences.

\paragraph{Positive $\epsilon$ and the finite window.}
Let $\epsilon>0$, $m_0=0$ and $e_*=\epsilon b_-$. For every $0\le T\le H$,
with $B_0=0$,
\begin{equation}
 \mathcal R_H^*(0;[l,u],\epsilon)
 \le B_T(R)+\frac{A\sqrt C(u-l)}{4e_*^2}
 \sum_{k=T+1}^H\beta_2^k.
 \label{eq:ri-epsilon}
\end{equation}
Indeed $p_k^2\le Cs_k$, and differentiating $U_k(z)$ gives
$|\partial_z U_k(z)|\le A\sqrt C\beta_2^k/(2e_*^2)$.
The mean-value theorem and Equation~\ref{eq:ri-radius} bound the tail;
Equation~\ref{eq:ri-upper} bounds the first $T$ terms.
Taking $T=0$ proves a uniform-in-$H$ bound at fixed $l,u,\epsilon$.
The bounded inherited term in Equation~\ref{eq:ri-inherited} extends this
cutoff to known nonzero $m_0$ and the unified class.
Conversely, if $\epsilon\le\sqrt{l\beta_2^H}$, the normalized witnesses
have $E_k=e_k/(\sqrt l\beta_2^{k/2})\le1$ and $S_k\ge1$.
Their positive-$\epsilon$ reciprocal gap is at least one quarter of the
zero-$\epsilon$ gap, because
\begin{equation}
 \frac{\sqrt{S_k}\sqrt{S_k+R-1}}
 {(\sqrt{S_k}+E_k)(\sqrt{S_k+R-1}+E_k)}\ge\frac14.
 \label{eq:ri-window}
\end{equation}
Thus Equations~\ref{eq:ri-small}--\ref{eq:ri-large} retain their finite-window
lower bounds up to this factor.

\subsubsection{Relative precision and the actual recovery rule}
\label{app:recovery-precision}
Suppose $m_0^2\le C_t v_0$ and a saved $\widehat v>0$ satisfies
$|\widehat v-v_0|\le\chi v_0$, $0\le\chi<1$.
For a single Adam filter initialized at $(0,\widehat v)$, with the original
clock and common future gradients, the following bound holds for $\epsilon\ge0$:
\begin{equation}
 \begin{aligned}
 \sum_{k=1}^H|u_k^{\mathrm{R},\widehat v}-u_k^{\mathrm{FULL}}|
 \le{}& A\sqrt{C_t}\frac{\rho(1-\rho^H)}{1-\rho}\\
 &+\frac{A\chi(1-\beta_1)}{2(1-\chi)^{3/2}(1-\rho)}
 \sqrt{\frac H{2a}}.
 \end{aligned}
 \label{eq:ri-precision}
\end{equation}
The first term comes from omitting $m_0$, the second from approximating $v_0$.
For the latter, normalize by the true $v_0$ as above and put
$\delta=(\widehat v-v_0)/v_0$,
$E_k=e_k/(\sqrt{v_0}\beta_2^{k/2})$.
The two new-gradient denominators are $\sqrt{S_k}+E_k$ and
$\sqrt{S_k+\delta}+E_k$.
For $r_E(S)=(\sqrt S+E)^{-1}$,
$|r_E'(S)|\le1/(2S^{3/2})$ and every intervening point is at least
$(1-\chi)S_k$. Hence the reciprocal gap is at most
$\chi/[2(1-\chi)^{3/2}S_k^{3/2}]$.
The convolution and energy argument now gives
\begin{equation}
 \sum_k\frac{|P_k|}{S_k^{3/2}}
 \le M\sqrt{H\sum_j\frac{x_j^2}{S_j^3}}
 \le M\sqrt{\frac H{2a}},
 \label{eq:ri-precision-proof}
\end{equation}
using $a\sum_jx_j^2/S_j^3\le\int_1^\infty S^{-3}dS=1/2$.
Adding the inherited numerator bound proves Equation~\ref{eq:ri-precision}.

The relative-precision report corresponds to
$l=\widehat v/(1+\chi)$, $u=\widehat v/(1-\chi)$ and
$R_\chi=(1+\chi)/(1-\chi)$.
At $\epsilon=0$, with $m$ omitted, its minimax risk is
\begin{equation}
 \mathcal R_H^{\mathrm{relative}}
 \asymp 1+\min\{H,\sqrt{HJ(R_\chi)}\}.
 \label{eq:ri-relative}
\end{equation}
For the upper bound use the midpoint of the two zero-$m$ endpoint filters
and add Equation~\ref{eq:ri-exact-main}. The class contains both the fixed-$v$
opposite-$m$ pair and the zero-$m$ interval-$v$ pair. Their lower bounds have
maximum at least half their sum, proving Equation~\ref{eq:ri-relative}.
When $\chi\le\chi_{\max}<1$, $J(R_\chi)\asymp\chi^2$ uniformly, giving
$\Theta(1+\chi\sqrt H)$; the actual rule in
Equation~\ref{eq:ri-precision} attains this order.

This corollary concerns one-time moment encoding at the same source parameters,
followed by ordinary arithmetic. Its relative-error condition is coordinatewise;
zeroing tiny positive values need not satisfy $\chi<1$. An exactly zero $v_0$
in the coherent class implies $m_0=0$ and is reproduced by exact zero encoding.
Appendix~\ref{app:precision-composition} evaluates complete BF16 and block-wise
8-bit checkpoints, including their parameter encoding, through matched NLL
comparisons.

\FloatBarrier
\subsection{Loss Perturbation and Response to Complete First-Moment Reset}
\label{app:natural-response}

The information analysis identifies which history is lost. Here the question
is how that loss changes validation NLL during natural continuation.
The connection has three parts: coverage bounds the history-normalized
reset input; joint parameter--moment dynamics propagate it with gradient
feedback; validation sensitivity reads out the resulting displacement.
Equation~\ref{eq:natural-history-loss} expresses this connection as a signed
input--response decomposition.
An exact compensated state handles complete deletion of $m$ without treating
the reset itself as infinitesimal. Under the stated local conditions, complete
deletion produces $O(\eta)$ parameter displacement and loss perturbation over
$h\le T/\eta$, with an $O(\eta^2)$ remainder in the signed response expansion.
Both branches use the same batch and randomness maps $G_k$ evaluated at their
own parameters. All statements in this subsection concern exact arithmetic.

\paragraph{Setup and exact compensation.}
Fix $0<\beta_1<\sqrt{\beta_2}<1$, $\epsilon>0$, the source clock $t_0$,
and a source $(\theta_0,m_0,v_0)$ satisfying $m_{0,i}^2\le Cv_{0,i}$,
with $C\ge C_\infty=(1-\beta_1)^2/[(1-\beta_2)(1-\beta_1^2/\beta_2)]$.
Write $\rho=\beta_1/\sqrt{\beta_2}$, $a=1-\beta_1$, $b=1-\beta_2$, and
\begin{equation}
 A_k=\eta_k\frac{\sqrt{1-\beta_2^{t_0+k}}}{1-\beta_1^{t_0+k}},\qquad
 e_k=\epsilon\sqrt{1-\beta_2^{t_0+k}}.
 \label{eq:natural-clock}
\end{equation}
Assume $0\le\eta_k\lambda\le1$. For fixed positive scales $s_i$, set
$u=m/s$ and $r=\sqrt v/s$, with all vector quotients coordinatewise. Define
\begin{align}
 u^+&=\beta_1u+aG_k(\theta)/s,&
 r^+&=\sqrt{\beta_2r^2+b(G_k(\theta)/s)^2},\nonumber\\
 T_{k,\theta}(x)&=(1-\eta_k\lambda)\theta
 -A_k\frac{u^+-\beta_1^k m_0/s}{r^++e_k/s},&
 T_{k,y}(x)&=(u^+,r^+),\quad x=(\theta,y).
 \label{eq:natural-lift}
\end{align}
The FULL map $F_k$ omits the compensator $\beta_1^k m_0/s$.
Start both lifted branches at $x_0=(\theta_0,m_0/s,\sqrt{v_0}/s)$.

\textbf{Lemma (complete-reset representation).}
The parameter path of $x_k^R=T_k(x_{k-1}^R)$ is exactly REBUILD\_M.
Its physical first moment is $su_k^R-\beta_1^km_0$.
Indeed, $\widetilde m_k=m_k^{R,\mathrm{phys}}+\beta_1^km_0$ starts at $m_0$
and obeys the ordinary first-moment recurrence with $G_k(\theta_{k-1}^R)$.
The second-moment recurrence and source clock are unchanged. Thus the
parameter update is the ordinary lifted update plus
$f_k=A_k\beta_1^km_0/(\sqrt{v_k^R}+e_k)$.
Since $v_k^R\ge\beta_2^kv_0$,
\begin{equation}
 \max_i\sum_{k=1}^H|f_{k,i}|
 \le\overline A\kappa_0\frac{\rho(1-\rho^H)}{1-\rho},\qquad
 \kappa_0=\max_{i:v_{0,i}>0}\frac{|m_{0,i}|}{\sqrt{v_{0,i}}}\le\sqrt C,
 \label{eq:natural-input}
\end{equation}
where $\overline A=\max_{k\le H}A_k$ and an empty maximum is zero.
Zero-$v_0$ coordinates have zero inherited $m_0$. The physical reset may be
order one, while its cumulative parameter input is order $\eta$ when
$\eta_k=\eta\ell_k$ and $0\le\ell_k\le\overline\ell$.

\paragraph{First-order response along FULL.}
Using the source and FULL trajectory, define
\begin{equation}
 b_k=T_k(x^F_{k-1})-x_k^F,\qquad J_k=DT_k(x^F_{k-1}),\qquad
 z_0=0,\quad z_k=J_kz_{k-1}+b_k.
 \label{eq:natural-forecast}
\end{equation}
Here $J_k$ differentiates the compensator's denominator as well as the
ordinary update. This source- and reference-conditioned linear response
uses neither the recovered trajectory nor its gradients.
Joint-state signed propagation is also used for minibatch-gradient shocks
\citep{liu2026finite}; here compensation treats a complete moment reset.

\paragraph{Uniform local conditions.}
Fix $T>0$, the source, betas, scales, and a FULL-centered tube of radius
$R_*>0$ uniformly over the family $H\le T/\eta$. On this tube suppose
\begin{equation}
 \|S^{-1}(G_k(\theta)-G_k(\theta^F_{k-1}))\|_\infty
 \le L_g\|\theta-\theta^F_{k-1}\|_\infty,\qquad
 \max_i\frac{s_i}{\sqrt{v^F_{k,i}}+e_k}\le D,
 \label{eq:natural-regularity}
\end{equation}
where $S=\operatorname{diag}(s_i)$. The maps $T_k$ are $C^2$ throughout the
tube on active coordinates, with positive square-root arguments (inactive
coordinates with $v_{0,i}=0$ and $G_{k,i}\equiv 0$ satisfy exact zero variation
and decouple, while the $O(\eta)$ bound in Equation~\ref{eq:natural-history-difference}
requires no $C^2$ regularity at $v_{k,i}=0$). In block infinity norms require
\begin{equation}
 \|J_{\theta\theta}\|\le1+\eta a_0,\quad
 \|J_{\theta y}\|\le\eta b_0,\quad
 \|J_{y\theta}\|\le c_0,\quad \|J_{yy}\|\le\sigma<1,
 \label{eq:natural-blocks}
\end{equation}
and Taylor remainders
\begin{equation}
 \|N_{k,\theta}(d)\|_\infty\le\eta M_\theta\|d\|_\infty^2,\qquad
 \|N_{k,y}(d)\|_\infty\le M_y\|d\|_\infty^2.
 \label{eq:natural-remainders}
\end{equation}
All constants are independent of $\eta,k,H$ in this family. At nonnegative
reference root states, $J_{yy}$ is diagonal with entries $\beta_1$ and
$\beta_2r_{k-1,i}^F/r_{k,i}^F$, bounded by
$\sigma=\max(\beta_1,\sqrt{\beta_2})<1$. The parameter row carries the
factor $A_k=O(\eta)$; no contraction of parameter dynamics is required.
For clipped gradients, $G_k$ includes the clipping operation: the smooth
conditions apply to tubes within a fixed clipping branch.

\paragraph{Small lifted displacement from a full reset.}
The envelope is invariant for arbitrary gradient sequences because
$(\beta_1m+ag)^2\le(\beta_1^2C/\beta_2+a^2/b)(\beta_2v+bg^2)
\le C(\beta_2v+bg^2)$. It therefore holds for the auxiliary filter driven by
the recovered branch. If $E_h=\max_{j\le h}\|\theta_j^R-\theta_j^F\|_\infty$,
the common initial filters and the reverse triangle inequality for weighted
gradient histories give
\begin{equation}
 |\delta\widetilde m_{k,i}|\le L_gs_i(1-\beta_1^k)E_{k-1},\qquad
 |\delta\sqrt{v_{k,i}}|\le L_gs_i\sqrt{1-\beta_2^k}E_{k-1}.
 \label{eq:natural-history-difference}
\end{equation}
For auxiliary and FULL values denoted by $A,F$, respectively, the identity
\[
 \frac{m_A}{r_A+e}-\frac{m_F}{r_F+e}
 =\frac{m_A-m_F}{r_F+e}
 +\frac{m_A}{r_A+e}\frac{r_F-r_A}{r_F+e}
\]
with unscaled roots bounds the adaptive difference by
$L_gD(1+\sqrt C)E_{k-1}$. Let $\overline\gamma$ bound $A_k/\eta_k$,
$Q=\overline\ell\overline\gamma\kappa_0\rho/(1-\rho)$, and
$K_0=\overline\ell\overline\gamma L_gD(1+\sqrt C)$.
Unrolling the nonexpansive coordinatewise decay and using
Equation~\ref{eq:natural-input} yields
\begin{equation}
 E_h\le Q\eta+\eta K_0\sum_{k\le h}E_{k-1}
 \le Q\eta e^{K_0T}=D_\theta\eta,\qquad
 \|x_h^R-x_h^F\|_\infty\le D_x\eta,
 \label{eq:natural-small-state}
\end{equation}
where $D_x=\max(1,L_g)D_\theta$. For sufficiently small $\eta$ with
$D_x\eta<R_*$, a first-exit induction closes this same tube. This step
derives small auxiliary-state displacement rather than assuming a small
physical reset. The coordinatewise input sum is retained before taking its
maximum, as required by Equation~\ref{eq:natural-input}.

\paragraph{Uniform response theorem and proof.}
Under Equations~\ref{eq:natural-regularity}--\ref{eq:natural-remainders},
there exist $\eta_*>0$ and constants independent of $\eta,h$ such that for
all $0<\eta\le\eta_*$ and $0\le h\le\lfloor T/\eta\rfloor$,
\begin{equation}
 \|\theta_h^R-\theta_h^F-z_{h,\theta}\|_\infty
 \le C_*V_T\eta^2,\quad
 K=a_0+\frac{b_0c_0}{1-\sigma},\quad
 C_*=D_x^2\left(M_\theta+\frac{b_0M_y}{1-\sigma}\right),
 \label{eq:natural-uniform}
\end{equation}
where $V_T=(e^{KT}-1)/K$ for $K>0$ and $V_T=T$ for $K=0$.
To prove it, subtract $z_k$ from the exact Taylor recurrence and
denote parameter and moment residual norms by $p_k,q_k$. Then
\begin{align}
 p_k&\le(1+\eta a_0)p_{k-1}+\eta b_0q_{k-1}+M_\theta D_x^2\eta^3,\nonumber\\
 q_k&\le c_0p_{k-1}+\sigma q_{k-1}+M_yD_x^2\eta^2.
 \label{eq:natural-fast-slow-proof}
\end{align}
With $P_k=\max_{j\le k}p_j$, geometric summation gives
$q_{k-1}\le[c_0P_{k-1}+M_yD_x^2\eta^2]/(1-\sigma)$, hence
$P_k\le(1+\eta K)P_{k-1}+C_*\eta^3$.
Summing from zero proves Equation~\ref{eq:natural-uniform}; substituting back
also bounds the moment residual by
$[c_0C_*V_T+M_yD_x^2]\eta^2/(1-\sigma)$.
The fast-row remainder is order $\eta^2$, but its geometric forgetting and
order-$\eta$ feedback into parameters prevent accumulation into an
order-$\eta$ parameter error over $O(1/\eta)$ updates.

\paragraph{Loss-perturbation bound and signed response.}
If $\|\nabla L(\theta_h^F)\|_1\le G_L$ and
$|w^\top\nabla^2L\,w|\le M_L\|w\|_\infty^2$ throughout the endpoint tube,
Equation~\ref{eq:natural-small-state} and Taylor's theorem immediately give
the following corollary:
\begin{equation}
 \sup_{0\le h\le\lfloor T/\eta\rfloor}
 |L(\theta_h^R)-L(\theta_h^F)|
 \le G_LD_\theta\eta+\tfrac12M_LD_\theta^2\eta^2.
 \label{eq:natural-loss-perturbation}
\end{equation}
Thus an order-one physical moment deletion has a controlled local loss
effect on a growing window. The essential step is obtaining
$D_\theta\eta$ from the summable, coverage-controlled reset input and
closing the tube, rather than assuming a small state intervention.
Combining Taylor's theorem with Equation~\ref{eq:natural-uniform} further yields
\begin{equation}
 \left|L(\theta_h^R)-L(\theta_h^F)
 -\nabla L(\theta_h^F)^\top z_{h,\theta}\right|
 \le\left(G_LC_*V_T+\tfrac12M_LD_\theta^2\right)\eta^2.
 \label{eq:natural-nll}
\end{equation}
The signed linear term is generally order $\eta$. Its sign determines that
of the actual response whenever its magnitude exceeds the displayed remainder.
All bounds concern perturbation relative to FULL, with source- and
geometry-dependent constants; they do not establish optimization convergence
or uniformly accurate finite-step forecasts for arbitrary training runs.
\paragraph{History input, propagation, and loss sensitivity.}
Unrolling Equation~\ref{eq:natural-forecast} makes the connection explicit.
Let $\Phi_{h,k}=J_h\cdots J_{k+1}$, $\Phi_{h,h}=I$, with $\Pi_\theta$
the parameter projection and $\iota_\theta$ its embedding into joint state.
The reset input has only a parameter component, so
\begin{equation}
 \mathcal K_{h,k}=\nabla L(\theta_h^F)^\top\Pi_\theta\Phi_{h,k}\iota_\theta,
 \qquad
 \Delta L_h=\sum_{k=1}^h\mathcal K_{h,k}b_{k,\theta}+r_h,
 \quad |r_h|\le C_L\eta^2,
 \label{eq:natural-history-loss}
\end{equation}
where $C_L$ is the coefficient in Equation~\ref{eq:natural-nll}.
Here $b_{k,\theta}=A_k\beta_1^km_0/(\sqrt{v_k^F}+e_k)$.
As $v_k^F\ge\beta_2^kv_0$, the input bound applies to this reference input too.
Consequently, for $h\ge1$,
\begin{equation}
 |\Delta L_h|\le\Gamma_h B_h+C_L\eta^2,\qquad
 \Gamma_h=\sum_i\max_{1\le k\le h}|\mathcal K_{h,k,i}|,\quad
 B_h=\overline A\kappa_0\frac{\rho(1-\rho^h)}{1-\rho}.
 \label{eq:natural-input-gain}
\end{equation}
Indeed, bound each coordinate's input sum before summing its maximal gain.
Coverage determines $B_h$; the signed kernel $\mathcal K_{h,k}$ retains
direction, gradient feedback, and validation sensitivity. This separation
connects the structural bound to the directional and persistence experiments.

\paragraph{Finite-step nonlinear readout.}
For finite step sizes one can instead evaluate
$\widehat\Delta L_h=L(\theta_h^F+z_{h,\theta})-L(\theta_h^F)$,
retaining validation-loss curvature exactly, and enclose the remaining
parameter approximation error as follows.

Choose FULL-centered boxes of radii $R_k$ and whole-box Hessian bounds
$|\partial_a\partial_bT_{k,i}|\le M_{k,iab}$. Set $w_0=0$,
$\Phi_{h,j}$ as above, and recursively
\begin{equation}
 d_j=|z_{j-1}|+w_{j-1},\qquad
 n_{j,i}=\tfrac12\sum_{a,b}M_{j,iab}d_{j,a}d_{j,b},\qquad
 w_h=\sum_{j=1}^h|\Phi_{h,j}|n_j.
 \label{eq:natural-finite-enclosure}
\end{equation}
If $|z_k|+w_k\le R_k$ for all $k\le H$, then
$|x_h^R-x_h^F-z_h|\le w_h$. Indeed the exact residual is
$\sum_j\Phi_{h,j}N_j$; induction verifies each box before bounding $N_j$.
Absolute values are taken after the signed matrix product, while unknown
remainders at different times are still summed in worst case. This uses
standard variational enclosure principles \citep{vanderhoeven2018certifying}.
For approximating parameters $\theta^P=\theta^F+z_\theta$, logit derivative
bounds $U_{ji}$ on $\theta^P\pm w_\theta$ imply logit radii
$e_j^{\mathrm{out}}=\sum_iU_{ji}w_{\theta,i}$.
For binary NLL with label fraction $y_j$, a response interval is
\begin{equation}
 \widehat\Delta L_h\ \pm\ \frac1N\sum_j
 e_j^{\mathrm{out}}\max_{t\text{ in logit interval}}|\operatorname{sigmoid}(t)-y_j|.
 \label{eq:natural-readout}
\end{equation}

\paragraph{The role of coverage.}
For fixed positive $\epsilon$, a simpler input budget is
$\overline A\|m_0\|_\infty\beta_1/[e_*(1-\beta_1)]$, where
$e_*=\epsilon\sqrt{1-\beta_2^{t_0+1}}$. Both this budget and $B_h$
are valid, so their minimum can be used in Equation~\ref{eq:natural-input-gain}.
Their scale dependence differs: under $(m_0,v_0)\mapsto(c m_0,c^2v_0)$,
$c>0$, $\kappa_0$ and $B_h$ are unchanged, while the epsilon-only budget
grows as $c/\epsilon$. Coverage therefore supplies a history-normalized input
budget. The propagation gain and local geometric constants retain their own
reference dependence. The argument specializes signed-response analysis and
fast--slow sensitivity estimates \citep{liu2026finite,cothren2023online} to
complete moment deletion. Small-learning-rate momentum comparisons over
$O(1/\eta)$ windows have also been studied for SGD \citep{wang2023marginal}.

\paragraph{Nonempty uniform conditions and remainder order.}
A scalar logistic family supplies a concrete example. Take betas $(.9,.95)$,
$\lambda=.1$, $t_0=128$, $|\theta_0|<.35$, $v_0>.06$,
$\eta\le.004$, $T=.512$, and alternating future label fractions $.4,.6$.
The envelope with $C=19/14$ bounds the FULL path by $|\theta_k|<.95$.
Adjacent gradients then differ by more than $.1987$, so one has magnitude
above $.09935$ and
$v_k\ge .05\cdot.95\cdot(.09935)^2>.000468$ for $k\ge2$;
the first step has $v_1\ge.95v_0$. This supplies a compact reference set
with a fixed smooth neighborhood and uniform constants. At sufficiently
small $\eta$, Equation~\ref{eq:natural-small-state} closes that neighborhood.
For a nonzero coherent $m_0$, the first reset step has
$\delta\theta_1=z_{1,\theta}=\eta c\ne0$. Logistic validation curvature is
positive, so its linear NLL readout has remainder
$\tfrac12L''(\theta_0)c^2\eta^2+O(\eta^3)$.
Thus the uniform linear-readout remainder cannot generally be $o(\eta^2)$.

\paragraph{Numerical checks of the response construction.}
Scalar logistic and three-parameter tanh-network checks cover 14 finite-window
configurations; eight additional scalar runs hold $T=.512$ fixed as
$\eta$ decreases from $.004$ to $.0005$ and $H$ grows from 128 to 1,024.
The two source-wise log--log slopes of maximum parameter approximation error
are $1.921$ and $1.940$. Finite-step enclosures use whole-box interval
derivatives; these floating-point evaluations are numerical checks of the
analytic construction, rather than formally rounded execution certificates.
The distinction between the two NLL readouts is visible in a scalar run
with $\eta=.001,H=1024$: for validation label fraction $.5$, maximum actual
response is $1.5815\times10^{-6}$, linear-readout error is
$1.7708\times10^{-6}$, and nonlinear-readout error is
$2.7689\times10^{-12}$. For label fraction $.3$ on the same paths these
are $7.5431\times10^{-4}$, $1.7717\times10^{-6}$, and
$1.3120\times10^{-8}$, respectively. The finite-step interval uses the
nonlinear readout and its residual radius, not the linear term alone.

\paragraph{Componentwise form of the response.}
The first-order response in Equation~\ref{eq:natural-forecast} has the following
componentwise form, without a dense joint-state Jacobian.
In unscaled $(\theta,m,r=\sqrt v)$ coordinates, write
$d_k=r_k^F+e_k$, $c_k=\beta_1^km_0$, and
$\dot g_k=DG_k(\theta_{k-1}^F)z_{k-1,\theta}$. Then
\begin{align}
 z_{k,m}&=\beta_1z_{k-1,m}+(1-\beta_1)\dot g_k,\nonumber\\
 z_{k,r}&=\frac{\beta_2r_{k-1}^F\odot z_{k-1,r}
 +(1-\beta_2)g_k^F\odot\dot g_k}{r_k^F},\nonumber\\
 z_{k,\theta}&=(1-\eta_k\lambda)z_{k-1,\theta}
 -A_k\left(\frac{z_{k,m}}{d_k}-\frac{(m_k^F-c_k)\odot z_{k,r}}{d_k^2}\right)
 +A_k\frac{c_k}{d_k}.
 \label{eq:natural-matrix-free}
\end{align}
There is one gradient-map Jacobian--vector product per update, a training-loss
Hessian--vector product when $G_k$ is an ordinary gradient. Computing this
linear response and bounding derivatives over the entire tube are separate tasks.

\FloatBarrier
\clearpage
\section{Recovery Applications}
\label{app:recovery-applications}
\subsection{Direct Recovery under Native Training Conditions}
\label{app:native-direct}

\paragraph{Five-policy comparison at 1B.}
We use OLMo-2-0425-1B ingredient~1 at stage-2
step~5,000, with no adaptation prefix or additional warmup. All five policies
retain the original effective batch of $512\times4096$ tokens,
the original learning-rate schedule (multiplier $1.0$), and the saved
training-data cursor. The next batches follow the original file order,
shuffle, and repetition filtering. FULL, REBUILD\_M, REBUILD\_V,
V\_FROM\_M, and REBUILD\_MV use the state definitions in
Sections~\ref{sec:system} and~\ref{sec:validation}, retaining the native moments selected by each
policy and constructing omitted moments once on recovery. The inherited
bias-correction clock, CE+$z$ objective, and gradient clipping are shared.

Each policy undergoes a real process kill after checkpoint persistence,
then disk-only recovery for 128 updates, processing 268.4 million tokens
per policy. Gradient accumulation on a single
GPU reproduces the original effective batch, retaining microbatch size~4
and the original rank-based sample grouping. Training uses FP32 master
parameters and moments with BF16 computation.

The primary endpoint is validation NLL at update~128 on the 11 published
OLMo PPL sources listed in Table~\ref{tab:native-direct-sources}.
We take the first 32 sequences of length 4096 per source (352 total), with
equal source weights. The first four sequences per source form a fixed
44-sequence subset evaluated throughout recovery. FineWeb-512 supplies an
additional validation measurement; 64 unused sequences from the subsequent
native training batch form a separate training-distribution probe.

We compute paired 95\% percentile bootstrap intervals with 10,000 draws
(seed 20260920). For the primary set, sequence pairs are resampled within
each source and the 11 source means receive equal weight. FineWeb and the
native-data probe resample sequence pairs within their respective sets.
Table~\ref{tab:native-direct-sources} further breaks down the
REBUILD\_M--FULL primary endpoint by source.

\begin{figure}[H]
\centering
\includegraphics[width=\linewidth]{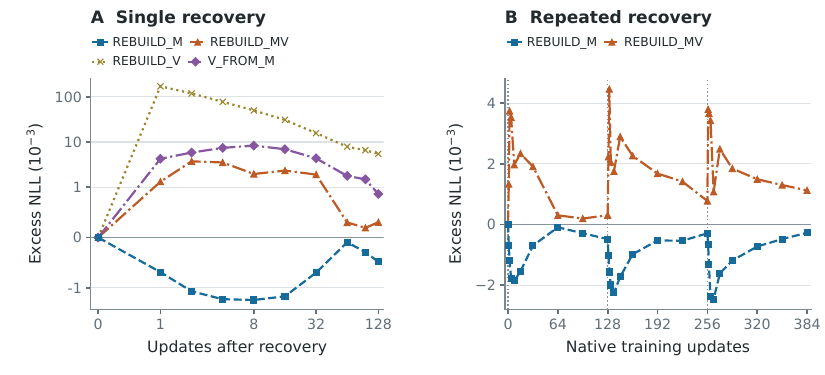}
\caption{\textbf{Native 1B recovery differences relative to FULL.}
(A) Single recovery: each reduced-state policy minus FULL, with a symmetric-log
vertical axis and linear threshold $1$ in the displayed $10^{-3}$ units.
(B) Repeated recovery: REBUILD\_M and REBUILD\_MV minus FULL on a linear
vertical axis; dotted lines mark faults at updates 0/128/256. Both panels
use the same fixed 44 validation sequences, with zero denoting FULL at each
update. Absolute trajectories, including FULL, appear in
Figures~\ref{fig:native-single} and~\ref{fig:native-384-absolute};
the 352-sequence primary estimates and intervals
are in Tables~\ref{tab:native-direct} and~\ref{tab:native-repeat}.}
\label{fig:native-direct}
\end{figure}

Figure~\ref{fig:native-single} shows all five absolute-NLL trajectories,
including FULL, with an inset enlarging the near-FULL region.
In the single-recovery panels (Figures~\ref{fig:native-single}
and~\ref{fig:native-direct}A), the horizontal axis is linear through update~1
and logarithmic thereafter; the repeated-recovery panels use linear update axes.

\begin{table}[!htbp]
\centering
\caption{Five-policy recovery under native training conditions at update 128. NLL is in nats/token; differences from FULL and paired 95\% intervals are in $10^{-3}$ nats/token (lower is better). Payloads are 17.819 GB for FULL, 11.879 GB for REBUILD\_M, REBUILD\_V and V\_FROM\_M, and 5.940 GB for REBUILD\_MV.}
\label{tab:native-direct}
\small
\setlength{\tabcolsep}{4pt}
\begin{tabular}{llrrr}
\toprule
Evaluation & Policy & NLL & $\Delta\times10^3$ & 95\% interval \\
\midrule
Primary (352) & FULL & 2.472503 & --- & --- \\
 & REBUILD\_M & 2.472203 & $-0.300$ & $[-0.479,-0.098]$ \\
 & REBUILD\_V & 2.478181 & $+5.679$ & $[+5.172,+6.303]$ \\
 & V\_FROM\_M & 2.473652 & $+1.149$ & $[+0.940,+1.382]$ \\
 & REBUILD\_MV & 2.473705 & $+1.202$ & $[+0.611,+2.206]$ \\
\midrule
FineWeb (512) & FULL & 2.748819 & --- & --- \\
 & REBUILD\_M & 2.748798 & $-0.021$ & $[-0.219,+0.182]$ \\
 & REBUILD\_V & 2.753636 & $+4.817$ & $[+4.405,+5.237]$ \\
 & V\_FROM\_M & 2.749762 & $+0.942$ & $[+0.753,+1.130]$ \\
 & REBUILD\_MV & 2.749609 & $+0.790$ & $[+0.482,+1.159]$ \\
\midrule
Native probe (64) & FULL & 1.856089 & --- & --- \\
 & REBUILD\_M & 1.855869 & $-0.219$ & $[-0.402,-0.033]$ \\
 & REBUILD\_V & 1.859780 & $+3.691$ & $[+3.204,+4.195]$ \\
 & V\_FROM\_M & 1.856883 & $+0.795$ & $[+0.580,+0.991]$ \\
 & REBUILD\_MV & 1.856340 & $+0.251$ & $[+0.027,+0.483]$ \\
\bottomrule
\end{tabular}
\end{table}

\begin{samepage}
Retaining $v$ preserves recovery quality under these native training
conditions. REBUILD\_M reduces payload from $17.819$ to $11.879$ GB
(33.3\%) and has a primary endpoint difference of $-0.000300$ nats/token
from FULL. Its endpoint NLL is also lower than FULL on FineWeb and the
native-data probe (Table~\ref{tab:native-direct}). At the same payload,
zeroing $v$ yields $+0.005679$ primary excess NLL; constructing $v=m^2/C$
reduces this to $+0.001149$, removing $79.8\%$ of the excess. Removing both
moments gives $+0.001202$, while saving two thirds of the payload.
Thus envelope construction repairs much of the zero-$v$ damage, and
retaining the actual second-moment history further improves recovery.\par
\end{samepage}

The early response shows the same distinction (Figure~\ref{fig:native-direct}A).
At the first update on the fixed 44-sequence set, constructing $v$ reduces
the excess NLL from $0.170240$ to $0.004265$ ($97.5\%$).
REBUILD\_M is below FULL at all nine post-recovery measurements, with
differences from $-0.001859$ to $-0.000095$ nats/token. On the full primary
set, FULL's mean NLL changes from $2.471676$ to $2.472503$; on the native
training-distribution probe, it decreases from $1.856750$ to $1.856089$.

\begin{table}[H]
\centering
\caption{Per-source primary validation at update 128 (32 sequences per source). Differences and paired 95\% intervals are in $10^{-3}$ nats/token.}
\label{tab:native-direct-sources}
\small
\begin{tabular}{lrrrr}
\toprule
Source & FULL & REBUILD\_M & $\Delta\times10^3$ & 95\% interval \\
\midrule
c4\_en & 2.80365 & 2.80346 & $-0.196$ & $[-0.659,+0.181]$ \\
dolma\_books & 2.63394 & 2.63353 & $-0.410$ & $[-0.841,+0.017]$ \\
dolma\_common-crawl & 2.99163 & 2.99134 & $-0.288$ & $[-0.616,+0.037]$ \\
dolma\_pes2o & 2.11511 & 2.11498 & $-0.132$ & $[-0.383,+0.105]$ \\
dolma\_reddit & 3.07996 & 3.08121 & $+1.249$ & $[-0.068,+3.099]$ \\
dolma\_stack & 1.33212 & 1.33203 & $-0.096$ & $[-0.481,+0.295]$ \\
dolma\_wiki & 2.19223 & 2.19205 & $-0.180$ & $[-0.385,+0.023]$ \\
ice & 2.72533 & 2.72439 & $-0.942$ & $[-1.371,-0.520]$ \\
m2d2\_s2orc & 2.87628 & 2.87464 & $-1.643$ & $[-1.991,-1.326]$ \\
pile & 2.21884 & 2.21803 & $-0.807$ & $[-1.628,-0.179]$ \\
wikitext\_103 & 2.22843 & 2.22857 & $+0.141$ & $[-0.210,+0.504]$ \\
\bottomrule
\end{tabular}
\end{table}

\paragraph{Scaling native recovery to 7B.}
We compare FULL and REBUILD\_M at the OLMo-2-7B stage-1 step-500,000
checkpoint, keeping the original $1024\times4096$-token effective batch,
token-based learning-rate schedule (multiplier $1.0$), and saved training
cursor. No adaptation prefix or additional warmup is used. Gradient
accumulation on two GPUs preserves the original two-sequence microbatches:
the sample groups of the original 512 ranks are assigned across the two
execution ranks. The inherited optimizer clock, repetition filtering,
CE+$z$ objective, clipping, and FP32 states/BF16 computation are unchanged.
Each policy undergoes a real process kill and disk-only recovery, followed
by 128 updates (536.9 million tokens).

The primary endpoint uses the fixed 512-sequence OLMo held-out validation
set, with length 4096 per sequence. We resample sequence pairs with 20,000
percentile-bootstrap draws (endpoint seed 20261050).
The fixed first 64 sequences supply the entire plotted trajectory;
the full 512-sequence evaluations at updates 0, 64, and 128 are subsampled
to those same sequence indices for the figure.

\begin{figure}[!htbp]
\centering
\includegraphics[width=\linewidth]{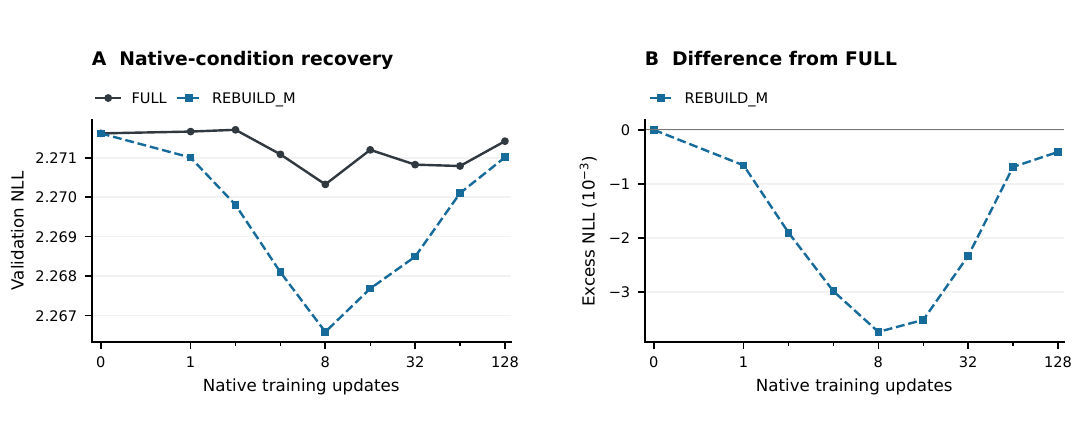}
\caption{\textbf{Native 7B recovery.} Original batch, learning-rate schedule,
and data cursor, with 128 updates after recovery. Both panels use the same
fixed 64 sequences: absolute NLL (left) and REBUILD\_M minus FULL (right).
Horizontal axes are linear through update 1 and logarithmic thereafter.
The full 512-sequence endpoint and its paired interval appear in
Table~\ref{tab:native-direct-main}.}
\label{fig:native7b-direct}
\end{figure}

On the full primary set, FULL changes from $2.272919$ to $2.272864$ NLL,
while REBUILD\_M ends at $2.272495$. The paired endpoint difference is
$-0.000369$ nats/token, with 95\% interval
$[-0.000611,-0.000138]$. Payload falls from $87.584$ to $58.389$ GB.
Thus the same state choice retains near-FULL recovery quality at 7B under
the original training batch, schedule, and data progression.

\FloatBarrier
\subsection{Repeated Recovery under Native Training Conditions}
\label{app:native-repeat}

To compare retained history across repeated recoveries, we continue the
native 1B FULL, REBUILD\_M, and REBUILD\_MV branches from
Appendix~\ref{app:native-direct} to 384 updates. Faults occur at updates
0, 128, and 256 in every branch. Each event writes the policy's payload,
terminates the process, and reloads from disk; REBUILD\_M zeroes $m$,
REBUILD\_MV zeroes both moments, and FULL retains both. The first 128
updates are the same trajectories reported above. Thereafter each branch
continues from its own parameters and history, retaining the original
batch, learning-rate schedule, data order, filtering, and clocks, with
no added warmup. The full window processes 805.3 million tokens per branch.

We retain the 352-sequence primary evaluation (32 per published source),
with the fixed 44-sequence subset for recovery curves. For each fault,
the early statistic is the trapezoidal mean of excess NLL at relative
updates 0/1/2/4/8/16 over the first 16 updates. It measures the evolving
branch difference, including any difference already present at the fault.
Primary and early intervals use paired within-source resampling,
equal source weights, 10,000 draws, and seed 20260920 for each contrast,
as in the single-recovery comparison.

\begin{figure}[!htbp]
\centering
\includegraphics[width=.66\linewidth]{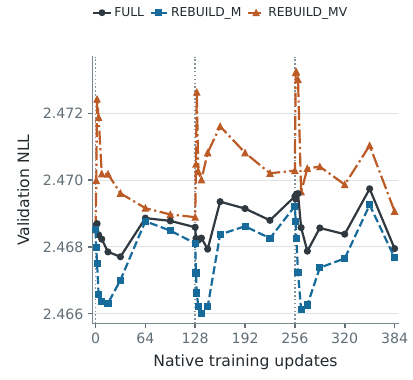}
\caption{\textbf{The original 384-update window of the native 1B run.}
Absolute validation NLL on the same fixed 44 sequences as the main
figure. Both axes are linear; dotted lines mark faults at 0, 128,
and 256. These curves are the 1B prefixes in Figure~\ref{fig:native-repeat-512}.}
\label{fig:native-384-absolute}
\end{figure}

Figure~\ref{fig:native-384-absolute} shows the absolute recovery curves;
Figure~\ref{fig:native-direct}B shows their differences from FULL.
Table~\ref{tab:native-repeat} reports the primary 352-sequence endpoints and
early-response intervals.

\begin{table}[!htbp]
\centering\small
\caption{Repeated native 1B recovery. Differences from FULL and paired 95\% intervals are in $10^{-3}$ nats/token. Endpoints use 352 sequences; early responses integrate the fixed 44-sequence difference over 0--16 updates after each fault and divide by 16.}
\label{tab:native-repeat}
\begin{tabular}{@{}llrl@{}}
\toprule
Measurement & Policy & $\Delta$NLL & 95\% interval \\
\midrule
Endpoint 128 & REBUILD\_M & $-0.300$ & $[-0.479,-0.098]$ \\
Endpoint 128 & REBUILD\_MV & $+1.202$ & $[+0.611,+2.206]$ \\
Endpoint 256 & REBUILD\_M & $-0.515$ & $[-0.646,-0.381]$ \\
Endpoint 256 & REBUILD\_MV & $+0.994$ & $[+0.826,+1.168]$ \\
Endpoint 384 & REBUILD\_M & $-0.427$ & $[-0.582,-0.272]$ \\
Endpoint 384 & REBUILD\_MV & $+1.176$ & $[+1.005,+1.361]$ \\
\midrule
Early, fault 0 & REBUILD\_M & $-1.574$ & $[-1.812,-1.346]$ \\
Early, fault 0 & REBUILD\_MV & $+2.414$ & $[+2.043,+2.773]$ \\
Early, fault 128 & REBUILD\_M & $-1.878$ & $[-2.262,-1.494]$ \\
Early, fault 128 & REBUILD\_MV & $+2.330$ & $[+1.895,+2.769]$ \\
Early, fault 256 & REBUILD\_M & $-1.951$ & $[-2.346,-1.551]$ \\
Early, fault 256 & REBUILD\_MV & $+2.269$ & $[+1.804,+2.741]$ \\
\bottomrule
\end{tabular}
\end{table}

\begin{samepage}
REBUILD\_M remains close to FULL throughout the repeated-recovery
comparison. Its primary differences at updates 128/256/384 are
$-0.000300/-0.000515/-0.000427$ nats/token, compared with
$+0.001202/+0.000994/+0.001176$ for REBUILD\_MV.
FULL's primary NLL falls from $2.472503$ at update 128 to $2.471318$
at update 384. The early comparison has the same ordering at all three
faults: REBUILD\_M's mean excess is between $-0.001951$ and $-0.001574$,
whereas REBUILD\_MV's is between $+0.002269$ and $+0.002414$.
Retaining $v$ therefore improves both early recovery and the measured
endpoints relative to storing parameters alone, at payloads of
$11.879$ versus $5.940$ GB (FULL: $17.819$ GB).
\par\end{samepage}

\begin{table}[!htbp]
\centering\small
\caption{Additional 1B evaluations at update 384. NLL is in nats/token; differences and paired 95\% intervals are in $10^{-3}$ nats/token.}
\label{tab:native-repeat-secondary}
\begin{tabular}{@{}llrrl@{}}
\toprule
Set & Policy & NLL & $\Delta$NLL & 95\% interval \\
\midrule
FineWeb (512) & FULL & 2.748497 & $0$ & --- \\
 & REBUILD\_M & 2.747965 & $-0.532$ & $[-0.740,-0.330]$ \\
 & REBUILD\_MV & 2.749199 & $+0.702$ & $[+0.381,+0.989]$ \\
Native probe (64) & FULL & 1.719742 & $0$ & --- \\
 & REBUILD\_M & 1.719555 & $-0.187$ & $[-0.536,+0.199]$ \\
 & REBUILD\_MV & 1.720744 & $+1.002$ & $[+0.530,+1.531]$ \\
\bottomrule
\end{tabular}
\end{table}

Additional endpoint evaluations use the fixed FineWeb-512 set and a new
64-sequence native-data probe beyond the 384-update training window.
The latter replaces the single-recovery probe, whose samples enter the
extended training stream. These intervals resample paired sequences within
each set (10,000 draws, seed 20260920).
Table~\ref{tab:native-repeat-secondary} gives both estimates and intervals.
The matched fault positions here isolate history choice; the Pythia
experiments in Appendix~\ref{app:application} instead use smaller payloads
to increase checkpoint frequency at matched planned write budgets.

\FloatBarrier
\subsection{Pretrained-State Recovery: Configuration and Results}
\label{app:native-recovery}
\begin{figure}[H]
\centering
\includegraphics[width=\linewidth]{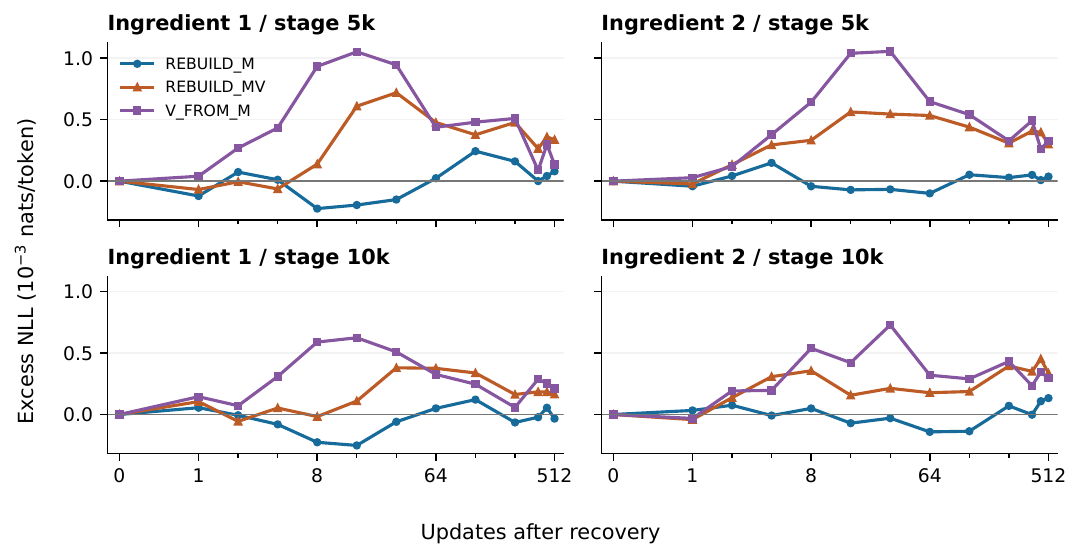}
\caption{
\textbf{Coverage-guided recovery and the value of retained history.}
Fixed-64-document curves at 1B stages 5k/10k: keeping $v$ (REBUILD\_M),
constructing it from $m$ (V\_FROM\_M), or removing both moments (REBUILD\_MV).
Table~\ref{tab:native-main} also includes REBUILD\_V.}
\label{fig:native-recovery}
\end{figure}

The source-wise recovery curves are shown in Figure~\ref{fig:native-recovery}.
\FloatBarrier

\paragraph{Source states and continuation settings.}
The 1B sources are OLMo-2-0425-1B ingredient 1/2 checkpoints \citep{allenai2025olmo1b} at
stage-2 steps 5k and 10k, each with 1,484,916,736 parameters.
The ingredients share earlier training ancestry. A fresh 256-update common
FineWeb continuation \citep{penedo2024fineweb} produces each recovery anchor. We use effective batch
4, sequence length 4096, and the native scheduler multiplied by $0.1$
during both the prefix and recovery. The 7B sources are unaveraged
OLMo-2-1124-7B stage-1 checkpoints \citep{allenai2024olmo7b} at 500k and 800k from one training history.
They enter recovery directly, using effective batch 16, sequence length
4096, and the original token-based scheduler multiplied by $0.1$.
The batch and schedule were fixed from FULL-only continuation diagnostics
before the strategy comparisons and are shared by all policies without extra warmup.
Appendix~\ref{app:continuation-sensitivity} reports these diagnostics and
recovery comparisons with the original schedule.

\paragraph{Computation and clocks.}
Parameters and optimizer moments use FP32 with BF16-autocast computation,
math SDPA attention, and whole-layer activation recomputation. The 1B
runtime is single-device; 7B uses two-rank fully sharded data parallelism.
The original optimizer groups, betas, epsilon, weight decay, clipping,
and bias-correction clocks are inherited. The 1B continuation objective is
shifted cross-entropy. The 7B runtime retains the native cross-entropy plus
z-loss (coefficient $10^{-5}$), instance filtering, and normalization.
At 7B recovery update $j$, the trainer step is $s+j$, the optimizer step is
$s+1+j$, and the token clock is $s\cdot1024\cdot4096+j\cdot16\cdot4096$.
The original one-step trainer/optimizer offset is preserved.

\paragraph{1B data and evaluation.}
The public \href{https://huggingface.co/datasets/HuggingFaceFW/fineweb/tree/9bb295ddab0e05d785b879661af7260fed5140fc}{FineWeb dataset} shard uses revision
\texttt{9bb295ddab0e05d785b}\allowbreak\texttt{879661af7260fed5140fc}.
Canonical-document hash buckets separate training and validation; fixed
salted ordering selects 512 validation documents, each represented by a
1024-token window with the official Dolma2 tokenizer (523,776 prediction
targets). The training stream contains 3,072 nonoverlapping 4096-token
blocks: 1,024 for the prefix and 2,048 for recovery, with order seeds
2026091201/2026091202 for the two ingredients. Training and validation are
disjoint at canonical-document level. Every policy at a source uses the
same data order, RNG initialization, and continuation clock.

\paragraph{7B data and evaluation.}
A fixed seed (2026091507) samples 8,192 complete 4096-token training
sequences without replacement from the configured native data recipe,
retaining repeated source occurrences in that recipe. Native instance
filtering remains active. This produces a fixed continuation stream drawn
from the original recipe.
Validation uses 512 packed 4096-token sequences, equally stratified as
closely as integer counts allow over eleven official held-out sources,
in a fixed round-robin order. All strategies and both stages share this
stream and evaluator. The 1B and 7B absolute NLLs use their respective
evaluation sets.

The published OLMo PPL files use the
\href{https://olmo-data.org/eval-data/perplexity/v3_small_dolma2-tokenizer/c4_en/val/part-0-00000.npy}{\texttt{v3\_small\_dolma2-tokenizer}} release, with file paths
\texttt{SOURCE/val/part-0-00000.npy} under that release directory.
The eleven source identifiers are listed in
Table~\ref{tab:native-direct-sources}. The direct native-condition 1B
experiment in Appendix~\ref{app:native-direct} uses the same release and
source set, with its own balanced sequence selection.

\paragraph{State policies and real faults.}
The four 1B anchors each compare FULL, REBUILD\_M, REBUILD\_MV, REBUILD\_V,
and V\_FROM\_M, plus the matched BF16 pair described below (28 branches).
The two 7B anchors each compare the same five core policies (ten branches).
FULL serializes $(\theta,m,v)$; REBUILD\_M serializes
$(\theta,v)$ and sets $m=0$; REBUILD\_MV saves only $\theta$ and resets both
moments; REBUILD\_V saves $(\theta,m)$ and sets $v=0$; V\_FROM\_M saves
$(\theta,m)$ and reconstructs raw $v_i=m_i^2/C$ using the inherited
parameter-group betas. Bias correction then uses the restored clock.
After saving, one unsaved update precedes an actual SIGKILL; fresh workers
restore only the declared disk payload and metadata and perform all 512
recovery updates. FULL roundtrip and per-policy next-update checks precede
the comparisons. Saved RNG, data position, scheduler, and clocks are
restored, and batches and learning rates match across paired policies.

\paragraph{Payload and evaluation metrics.}
The main precision uses 12 bytes per parameter for FULL, 8 for either
one-moment strategy, and 4 for REBUILD\_MV, plus serialization metadata.
Actual 1B payloads are $17.819$, $11.879$, and $5.940$ GB, respectively;
the corresponding 7B payloads are $87.584$, $58.389$, and $29.195$ GB. These are
serialized checkpoint payloads, not training-memory measurements.
Full-set evaluations occur at updates 0, 128, 256, 384, 448, and 512;
the same first 64 evaluation items are additionally evaluated at
1, 2, 4, 8, 16, 32, and 64. The late statistic is the per-item paired
difference weighted $0.25/0.50/0.25$ at 384/448/512. Intervals use 2,000
paired bootstrap resamples: document resampling for 1B (seed 2026091701),
and packed-sequence resampling within source strata for 7B (seed
2026091508). They quantify evaluation-item variation at each source state.
Tables~\ref{tab:native-late}--\ref{tab:native-full} provide the complete
1B contrasts and absolute FULL trajectories; Table~\ref{tab:native-seven}
provides the complete five-policy 7B comparison.

At 7B, zeroing $v$ while retaining $m$ produces early excess NLL up to
$0.002234/0.001427$ across the sampled updates 1--64 at 500k/800k.
Constructing $v=m^2/C$ suppresses this transient and reduces the late
excess by $87.8\%/93.3\%$ relative to zero initialization.
REBUILD\_MV gives late excess $0.000133/0.000190$ with two-thirds smaller
payloads; retaining $v$ brings these differences to $0.000044/-0.000087$.
The comparison connects envelope-guided construction, retained history,
and the storage--quality trade-off at the larger scale.

\begin{table}[!htbp]
\centering
\caption{1B late excess NLL and paired-document bootstrap intervals ($10^{-3}$ nats/token).}
\label{tab:native-late}
\small
\setlength{\tabcolsep}{4pt}
\begin{tabular}{@{}lrrr@{}}
\toprule
Source & Policy & $\Delta$ & 95\% CI \\
\midrule
I1 / 5k & REBUILD\_M & +0.036 & [-0.029, +0.103] \\
I1 / 5k & REBUILD\_MV & +0.246 & [+0.173, +0.318] \\
I1 / 5k & REBUILD\_V & +22.106 & [+20.394, +23.916] \\
I1 / 5k & V\_FROM\_M & +0.180 & [+0.104, +0.252] \\
I2 / 5k & REBUILD\_M & -0.013 & [-0.069, +0.041] \\
I2 / 5k & REBUILD\_MV & +0.256 & [+0.179, +0.329] \\
I2 / 5k & REBUILD\_V & +37.503 & [+34.825, +40.584] \\
I2 / 5k & V\_FROM\_M & +0.273 & [+0.208, +0.344] \\
I1 / 10k & REBUILD\_M & -0.005 & [-0.065, +0.051] \\
I1 / 10k & REBUILD\_MV & +0.174 & [+0.111, +0.236] \\
I1 / 10k & REBUILD\_V & +13.059 & [+11.971, +14.288] \\
I1 / 10k & V\_FROM\_M & +0.111 & [+0.045, +0.178] \\
I2 / 10k & REBUILD\_M & +0.095 & [+0.047, +0.144] \\
I2 / 10k & REBUILD\_MV & +0.232 & [+0.171, +0.292] \\
I2 / 10k & REBUILD\_V & +14.927 & [+13.424, +16.839] \\
I2 / 10k & V\_FROM\_M & +0.241 & [+0.177, +0.304] \\
\bottomrule
\end{tabular}
\end{table}

\begin{table}[!htbp]
\centering
\caption{1B endpoint excess NLL and paired-document bootstrap intervals ($10^{-3}$ nats/token).}
\label{tab:native-endpoint}
\small
\setlength{\tabcolsep}{4pt}
\begin{tabular}{@{}lrrr@{}}
\toprule
Source & Policy & $\Delta$ & 95\% CI \\
\midrule
I1 / 5k & REBUILD\_M & +0.010 & [-0.070, +0.088] \\
I1 / 5k & REBUILD\_MV & +0.266 & [+0.179, +0.358] \\
I1 / 5k & REBUILD\_V & +20.739 & [+19.148, +22.473] \\
I1 / 5k & V\_FROM\_M & +0.167 & [+0.079, +0.259] \\
I2 / 5k & REBUILD\_M & +0.008 & [-0.068, +0.084] \\
I2 / 5k & REBUILD\_MV & +0.187 & [+0.095, +0.274] \\
I2 / 5k & REBUILD\_V & +34.903 & [+32.377, +37.909] \\
I2 / 5k & V\_FROM\_M & +0.286 & [+0.203, +0.372] \\
I1 / 10k & REBUILD\_M & +0.030 & [-0.050, +0.110] \\
I1 / 10k & REBUILD\_MV & +0.186 & [+0.106, +0.266] \\
I1 / 10k & REBUILD\_V & +12.250 & [+11.185, +13.432] \\
I1 / 10k & V\_FROM\_M & +0.114 & [+0.030, +0.203] \\
I2 / 10k & REBUILD\_M & +0.102 & [+0.032, +0.172] \\
I2 / 10k & REBUILD\_MV & +0.210 & [+0.133, +0.291] \\
I2 / 10k & REBUILD\_V & +14.077 & [+12.642, +15.892] \\
I2 / 10k & V\_FROM\_M & +0.213 & [+0.131, +0.298] \\
\bottomrule
\end{tabular}
\end{table}

\begin{table}[!htbp]
\centering
\caption{Absolute FULL validation NLL at all full-set evaluations (nats/token). Each model uses its own fixed evaluation set.}
\label{tab:native-full}
\small
\setlength{\tabcolsep}{4pt}
\begin{tabular}{@{}lrrrrrr@{}}
\toprule
Source & 0 & 128 & 256 & 384 & 448 & 512 \\
\midrule
1B / I1 / 5k & 2.733005 & 2.732096 & 2.730942 & 2.730730 & 2.730349 & 2.730230 \\
1B / I2 / 5k & 2.733402 & 2.732477 & 2.731192 & 2.730358 & 2.730286 & 2.729888 \\
1B / I1 / 10k & 2.732680 & 2.731840 & 2.730816 & 2.730371 & 2.730006 & 2.729727 \\
1B / I2 / 10k & 2.733326 & 2.732468 & 2.731077 & 2.730137 & 2.729999 & 2.729761 \\
7B / 500k & 2.272912 & 2.271874 & 2.271070 & 2.271980 & 2.271380 & 2.271192 \\
7B / 800k & 2.232247 & 2.232166 & 2.231572 & 2.231799 & 2.231845 & 2.231433 \\
\bottomrule
\end{tabular}
\end{table}

\begin{table}[!htbp]
\centering
\caption{7B paired differences from FULL ($10^{-3}$ nats/token), with source-stratified packed-sequence bootstrap intervals.}
\label{tab:native-seven}
\small
\setlength{\tabcolsep}{4pt}
\begin{tabular}{@{}lrrrrr@{}}
\toprule
Stage & Policy & Late & 95\% CI & Step 512 & 95\% CI \\
\midrule
500k & REBUILD\_M & +0.044 & [-0.017, +0.107] & +0.001 & [-0.092, +0.088] \\
500k & REBUILD\_MV & +0.133 & [+0.062, +0.203] & +0.020 & [-0.065, +0.103] \\
500k & REBUILD\_V & +0.827 & [+0.652, +1.036] & +0.632 & [+0.456, +0.832] \\
500k & V\_FROM\_M & +0.101 & [+0.043, +0.159] & -0.005 & [-0.081, +0.067] \\
800k & REBUILD\_M & -0.087 & [-0.143, -0.035] & +0.108 & [+0.033, +0.176] \\
800k & REBUILD\_MV & +0.190 & [+0.135, +0.248] & +0.231 & [+0.163, +0.295] \\
800k & REBUILD\_V & +0.478 & [+0.376, +0.596] & +0.662 & [+0.549, +0.789] \\
800k & V\_FROM\_M & +0.032 & [-0.028, +0.088] & +0.153 & [+0.074, +0.224] \\
\bottomrule
\end{tabular}
\end{table}

\FloatBarrier

\fullfigure{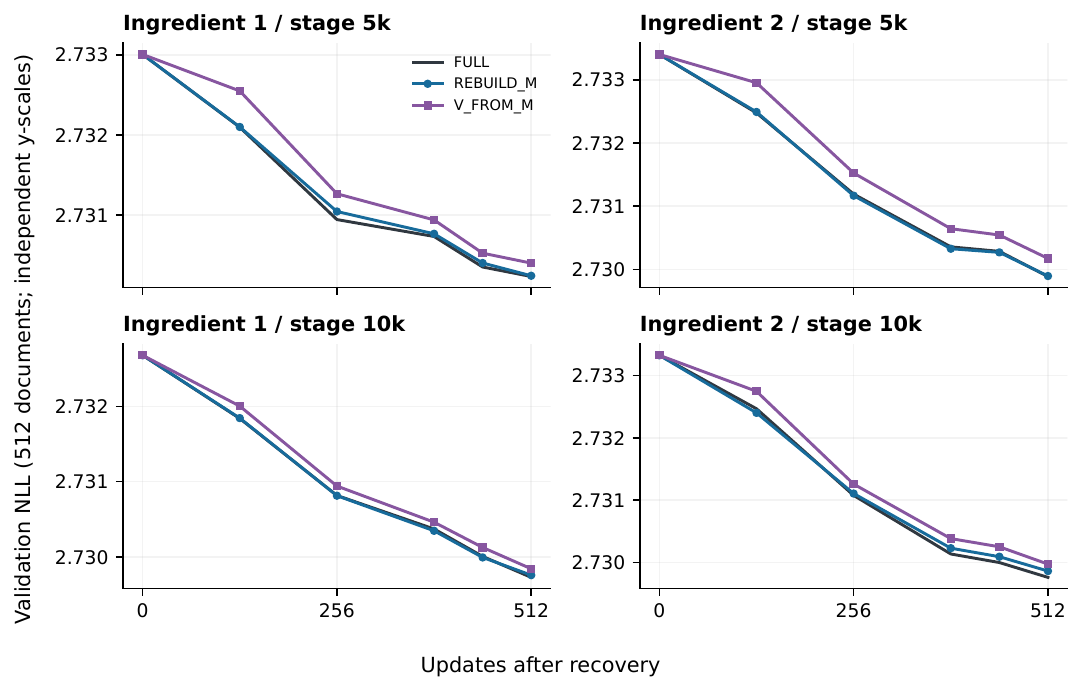}{
\textbf{Selective recovery alongside improving 1B continuation.}
All points use the full 512-document evaluator. FULL, REBUILD\_M, and
V\_FROM\_M are shown for all four source states. Panels have independent
vertical scales to resolve within-state changes.}{fig:native-full-one}

\fullfigure{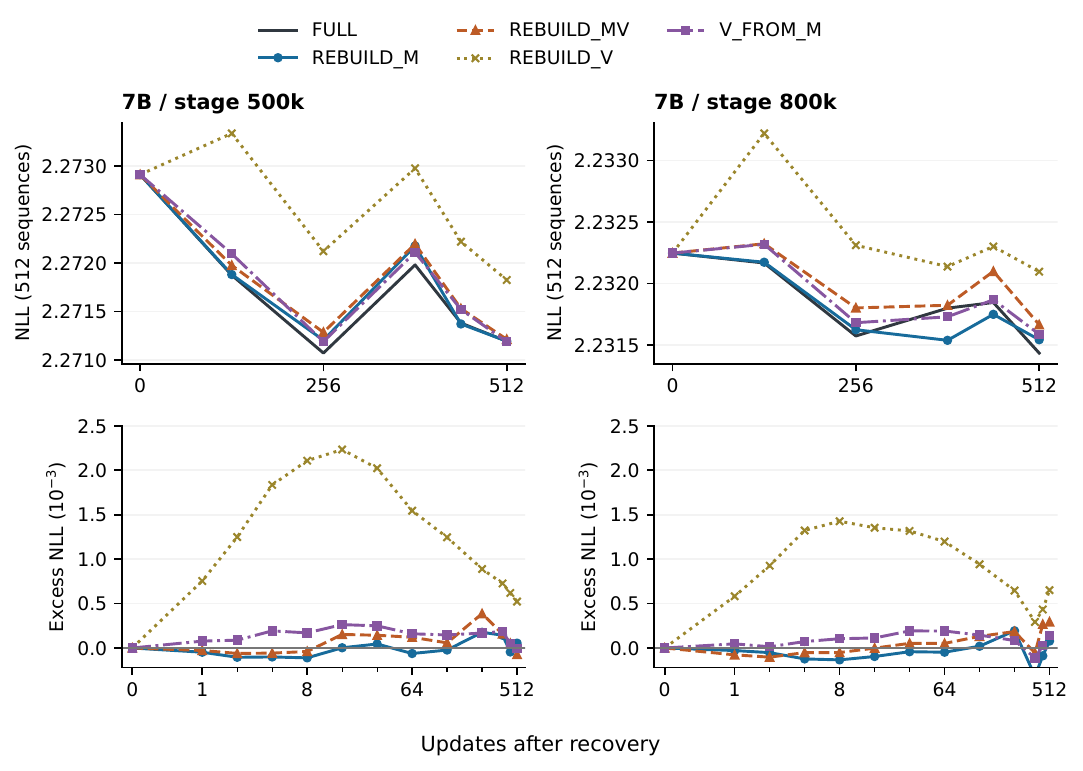}{
\textbf{State construction and retained history at 7B.}
All five policies are shown. Top: absolute NLL on all 512 held-out packed
sequences, with independent vertical scales across stages. Bottom:
differences from FULL on the same first 64 sequences at every recorded
time, with a shared vertical scale. Envelope construction suppresses the
transient caused by zeroing $v$; REBUILD\_M stays close to FULL.
The late primary comparison is in Table~\ref{tab:native-seven}.}{fig:native-seven}

\subsubsection{Envelope reconstruction and retained history}
\label{app:native-strengthening}

\paragraph{Reconstruction at equal payload.}
V\_FROM\_M constructs a state on the envelope boundary without storing
second-moment tensors or extra per-parameter information. At the 5k/10k
states, its late NLL is $0.000116$--$0.000286$ above REBUILD\_M; the
paired-document intervals in Table~\ref{tab:native-pairing} resolve this
additional benefit of actual $v$. Figure~\ref{fig:native-all-policies}
shows the complete policy responses. REBUILD\_V's larger zero-denominator
transient is tabulated separately.

\paragraph{First recovery update.}
The reconstruction initializes $\widetilde v_i=m_i^2/C$ once. Given the first
resumed gradient $g_i$, AdamW first updates the raw moments as
\[
 m_i^+=\beta_1m_i+(1-\beta_1)g_i,\qquad
 v_i^+=\beta_2\frac{m_i^2}{C}+(1-\beta_2)g_i^2.
\]
The adaptive parameter update uses $m_i^+$ and $v_i^+$, with bias correction
at the inherited clock and the original $\epsilon$; decoupled weight decay
is unchanged. Thus the envelope-boundary initialization enters the ordinary
AdamW recurrence before the first parameter update.

\begin{table}[!htbp]
\centering
\caption{V\_FROM\_M minus REBUILD\_M at equal payload ($10^{-3}$ nats/token), with paired-document intervals for the late contrast.}
\label{tab:native-pairing}
\small
\setlength{\tabcolsep}{4pt}
\begin{tabular}{@{}lrrr@{}}
\toprule
Source & Late & 95\% CI & Step 512 \\
\midrule
I1 / 5k & +0.144 & [+0.058, +0.229] & +0.158 \\
I2 / 5k & +0.286 & [+0.210, +0.365] & +0.278 \\
I1 / 10k & +0.116 & [+0.039, +0.193] & +0.085 \\
I2 / 10k & +0.146 & [+0.069, +0.220] & +0.111 \\
\bottomrule
\end{tabular}
\end{table}

\begin{table}[!htbp]
\centering
\caption{REBUILD\_V excess NLL on the same first 64 documents at every displayed update (nats/token).}
\label{tab:native-rebuildv-trajectory}
\small
\setlength{\tabcolsep}{4pt}
\begin{tabular}{@{}lrrrr@{}}
\toprule
Source & 1 & 8 & 64 & 512 \\
\midrule
I1 / 5k & +0.045454 & +0.062898 & +0.046821 & +0.025516 \\
I2 / 5k & +0.768712 & +0.166045 & +0.074321 & +0.032102 \\
I1 / 10k & +0.032442 & +0.040707 & +0.028990 & +0.015945 \\
I2 / 10k & +0.084660 & +0.044454 & +0.023668 & +0.011676 \\
\bottomrule
\end{tabular}
\end{table}

\FloatBarrier
\fullfigure{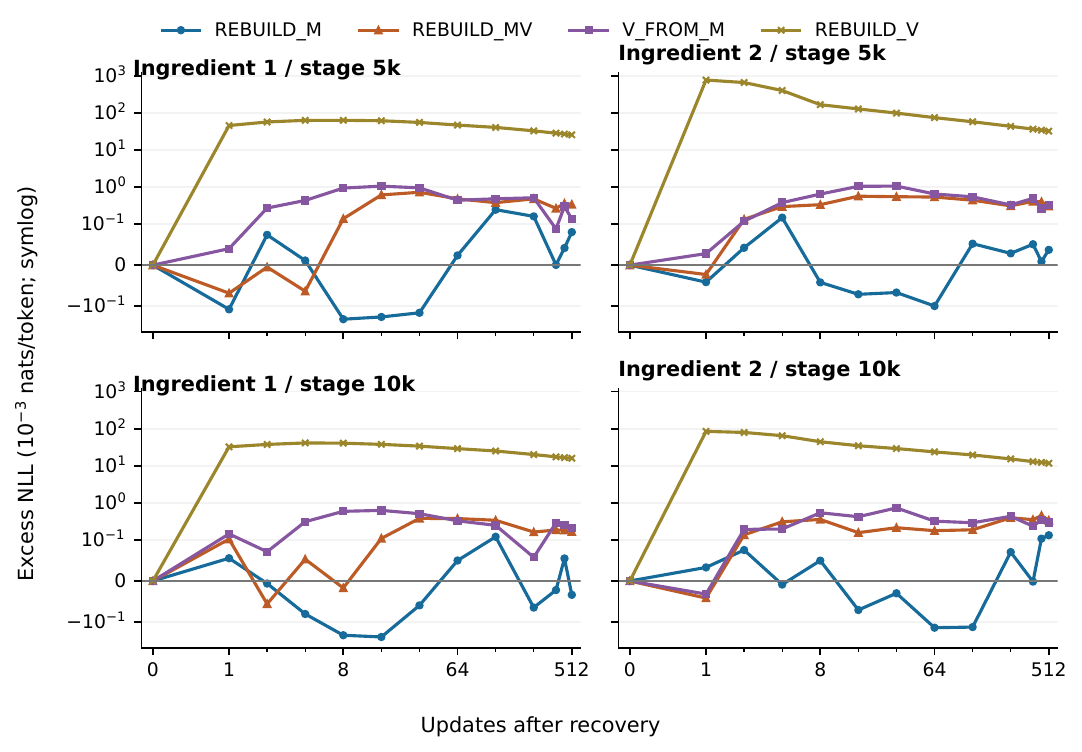}{
\textbf{Envelope reconstruction suppresses the zero-$v$ transient.}
All four 1B states and four reduced-state policies, each relative to FULL
on the same first 64 documents. Symmetric-log vertical scale with linear
threshold $0.1$ in the displayed $10^{-3}$ units; horizontal scale is
linear up to one update, logarithmic thereafter.}{fig:native-all-policies}

\FloatBarrier
\subsection{Composition with low-precision checkpoint storage}
\label{app:precision-composition}
State selection determines which moment histories are retained, while encoding
determines their stored representation. We combine REBUILD\_M with BF16 storage
and block-wise 8-bit moment quantization at the same four 1B anchors, comparing
each with full-state recovery under the same encoding.

\paragraph{Matched BF16 checkpoint storage.}
FULL\_BF16 stores parameters and both moments in BF16 (six bytes per
parameter); REBUILD\_M\_BF16 stores parameters and $v$ in BF16 (four bytes)
and initializes $m=0$. Both restore into the unchanged FP32-parameter,
BF16-autocast runtime. Checkpoint storage precision changes; training
arithmetic does not. The primary pair is REBUILD\_M\_BF16 minus FULL\_BF16;
Table~\ref{tab:native-bf16} also gives FULL\_BF16 minus FULL to expose the
storage-precision effect. All four sources use the same fault protocol,
512-update horizon, data, clocks, and late weights as their core comparisons.
The further one-third saving is $8.910$ to $5.940$ GB, with matched late
NLL differences between $-0.000060$ and $+0.000033$.

\begin{table}[!htbp]
\centering
\caption{Matched BF16 checkpoint comparisons ($10^{-3}$ nats/token). RM denotes REBUILD\_M. FULL$_{BF16}$ -- FULL isolates the storage-precision change; RM$_{BF16}$ uses FULL$_{BF16}$ as its reference.}
\label{tab:native-bf16}
\small
\setlength{\tabcolsep}{4pt}
\begin{tabular}{@{}lrrrr@{}}
\toprule
Source & Comparison & Late & 95\% CI & Step 512 \\
\midrule
I1 / 5k & FULL$_{BF16}$ -- FULL & +0.054 & [-0.013, +0.118] & +0.035 \\
I1 / 5k & RM$_{BF16}$ -- FULL$_{BF16}$ & -0.060 & [-0.123, +0.000] & -0.036 \\
I2 / 5k & FULL$_{BF16}$ -- FULL & +0.087 & [+0.008, +0.177] & +0.078 \\
I2 / 5k & RM$_{BF16}$ -- FULL$_{BF16}$ & -0.008 & [-0.092, +0.064] & +0.017 \\
I1 / 10k & FULL$_{BF16}$ -- FULL & +0.020 & [-0.032, +0.070] & -0.005 \\
I1 / 10k & RM$_{BF16}$ -- FULL$_{BF16}$ & +0.020 & [-0.026, +0.068] & +0.037 \\
I2 / 10k & FULL$_{BF16}$ -- FULL & +0.055 & [-0.004, +0.118] & +0.036 \\
I2 / 10k & RM$_{BF16}$ -- FULL$_{BF16}$ & +0.033 & [-0.019, +0.085] & +0.049 \\
\bottomrule
\end{tabular}
\end{table}

\FloatBarrier
\fullfigure{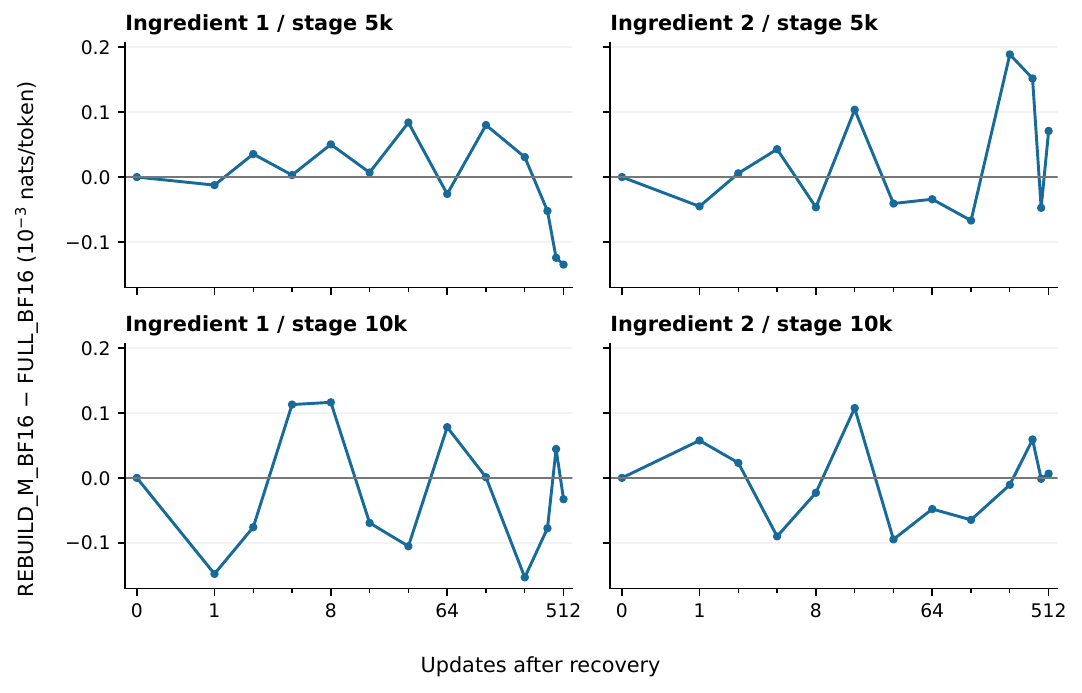}{
\textbf{Selective storage composes with BF16 checkpointing.}
REBUILD\_M\_BF16 minus FULL\_BF16 on the same first 64 documents at every
time. The 512-document late and endpoint comparisons appear in
Table~\ref{tab:native-bf16}.}{fig:native-bf16}
\FloatBarrier

\paragraph{Matched 8-bit moment storage.}
We apply the dynamic block-wise quantizer of \citet{dettmers2022eightbit}
using bitsandbytes 0.49.1, with blocks of 256 elements, signed codes for $m$
and unsigned codes for $v$. Parameters are saved in BF16; retained moments
use 8-bit codes with FP32 block scales and explicit codebooks, without nested
quantization. FULL\_8BIT saves both moments, whereas REBUILD\_M\_8BIT saves
only $v$ and reconstructs $m=0$ once. Both load into the same training runtime
as the BF16 pair and use the same anchors, 512-update recovery protocol,
data, clocks, and evaluations.

Including scales, codebooks, and metadata, the actual payload falls from
$5.987$ to $4.478$ GB, an additional $25.2\%$ reduction. Across the four
anchors, REBUILD\_M\_8BIT minus FULL\_8BIT has late NLL differences from
$-0.000053$ to $+0.000013$ nats/token. Table~\ref{tab:native-eightbit}
reports the paired late and endpoint differences with 2,000 paired-document
percentile bootstrap resamples (seed 2026091701), using the same late weights
as Table~\ref{tab:native-bf16}.

\begin{table}[!htbp]
\centering
\caption{Composition with block-wise 8-bit moment storage. $F_8$ and $R_8$ denote FULL\_8BIT and REBUILD\_M\_8BIT; $R_{16}$ denotes REBUILD\_M\_BF16. Their actual payloads are 5.987, 4.478, and 5.940 GB, respectively. NLL differences are in $10^{-3}$ nats/token (lower is better); intervals are paired-document 95\% bootstrap intervals.}
\label{tab:native-eightbit}
\small
\setlength{\tabcolsep}{3pt}
\begin{tabular}{@{}llrrrr@{}}
\toprule
Source & Comparison & Late & 95\% CI & Step 512 & 95\% CI \\
\midrule
I1 / 5k & $R_8-F_8$ & -0.053 & [-0.115, +0.007] & -0.029 & [-0.107, +0.054] \\
I2 / 5k & $R_8-F_8$ & -0.034 & [-0.092, +0.025] & -0.004 & [-0.081, +0.078] \\
I1 / 10k & $R_8-F_8$ & +0.013 & [-0.039, +0.068] & -0.025 & [-0.100, +0.053] \\
I2 / 10k & $R_8-F_8$ & -0.049 & [-0.096, -0.001] & -0.041 & [-0.108, +0.030] \\
\midrule
I1 / 5k & $F_8-R_{16}$ & +0.043 & [-0.017, +0.106] & +0.024 & [-0.055, +0.105] \\
I2 / 5k & $F_8-R_{16}$ & -0.053 & [-0.115, +0.011] & -0.082 & [-0.170, +0.002] \\
I1 / 10k & $F_8-R_{16}$ & -0.005 & [-0.055, +0.045] & -0.002 & [-0.070, +0.066] \\
I2 / 10k & $F_8-R_{16}$ & -0.006 & [-0.056, +0.041] & +0.044 & [-0.031, +0.114] \\
\bottomrule
\end{tabular}
\end{table}

\FloatBarrier

The table also compares FULL\_8BIT with REBUILD\_M\_BF16 at nearby payloads
of $5.987$ and $5.940$ GB. Their late differences range from $-0.000053$
to $+0.000043$ nats/token. Together, the matched BF16 and 8-bit comparisons
show that choosing which history to retain adds storage savings to either
encoding while keeping late recovery quality close to its full-state counterpart.

\FloatBarrier
\subsection{Selective Checkpoint Application: Protocol and Complete Results}
\label{app:application}

\subsubsection{Independent training histories and evaluation}

\paragraph{Initialization and data provenance.}
The application uses GPTNeoXForCausalLM with the Pythia-1B architecture \citep{black2022neox,biderman2023pythia} and
$1{,}011{,}781{,}632$ randomly initialized parameters. Initialization seeds
2026091001/2026091002 and order keys 2026091011/2026091012 define two trajectories.
The 18,000 background blocks and 48 validation blocks are exact copies of the
Pythia-tokenized FineWeb selection \citep{penedo2024fineweb}. The construction takes one deterministic 256-token
window per selected canonical document and separates document-hash role
buckets. Training and validation have zero exact block intersection; document-level
provenance is retained from the parent construction. Each order uses
two explicit permutation epochs, yielding 4,500 available optimizer updates
without wraparound.

\paragraph{Numerical recipe and outcome.}
Parameters, gradients, and moments are FP32; attention is eager, dropout and
TF32 are disabled, and deterministic algorithms are enabled. A microbatch of
one accumulates to batch eight at sequence length 256. AdamW uses constant
learning rate $0.0003$, betas $(.9,.95)$, $\epsilon=10^{-8}$, weight decay $0.1$,
and neither fused nor foreach kernels; there is no warmup or gradient clipping.
Validation uses all 48 sequences and $48\times255=12{,}240$ next-token targets.
NLL is computed from FP64-cast logits of the FP32 forward pass. Additional
summaries use the first 16 and remaining 32 validation sequences.

The matrix primary statistic is
\begin{equation}
 Y^{\mathrm{app}}_{p,e,d}
 =\frac{1}{512}\operatorname{Trap}_{h\in\{0,16,64,128,256,512\}}
 \bigl[L_{p,e,d}(t+h)-L_{F,e}(t+h)\bigr].
 \label{eq:application-outcome}
\end{equation}
Here $\operatorname{Trap}$ is the trapezoidal integral, not an unweighted
average of sampled losses. The complete matrix evaluation records also
include the early updates $1,2,4,8,32$. The primary 512-update statistic uses
only the grid displayed in Equation~\ref{eq:application-outcome}; the
matched 64-update four-corner comparison uses the recorded grid
$0,1,2,4,8,16,32,64$, including S2, without interpolation.
Positive values are excess NLL; negative values
are retained as signed differences. S0 restores the entire state at $s=t-d$
and executes $d+512$ actual updates. Other policies execute 512 from current
weights and clock. Exact replay makes S0 zero at common logical clocks but
does not remove its extra compute.

Table~\ref{tab:application-matrix} summarizes the policies.
\begin{table}[t]
\centering\small
\caption{State-value matrix: signed mean excess NLL over 512 logical updates (lower is better). Seed columns average nested stages and ages; the range is not a confidence interval. S3/S5 age rows are duplicate interventions.}
\label{tab:application-matrix}
\setlength{\tabcolsep}{4pt}
\begin{tabular}{@{}llrrr@{}}
\toprule
Policy & Restored tensors & Seed 1 & Seed 2 & Cell range \\
\midrule
S0 & $(\theta_s,m_s,v_s)$ + replay & +0.00000 & +0.00000 & +0.00000, +0.00000 \\
S1 & $(\theta_t,m_s,v_s)$ & +0.00341 & +0.00302 & -0.00052, +0.00923 \\
S2 & $(\theta_t,m_s,v_t)$ & +0.00363 & +0.00485 & -0.00382, +0.01047 \\
S3 & $(\theta_t,0,v_t)$ & -0.00430 & +0.00078 & -0.00531, +0.00213 \\
S4 & $(\theta_t,0,v_s)$ & -0.00031 & +0.00363 & -0.00493, +0.00818 \\
S5 & $(\theta_t,0,0)$ & +0.03044 & +0.02903 & +0.02021, +0.03785 \\
\bottomrule
\end{tabular}
\end{table}

\begin{table}[t]
\centering\small
\caption{All 48 matrix cells: 512-logical-update mean excess NLL relative to paired FULL. S3 and S5 construct the same initial recovery state at both source ages.}
\label{tab:application-matrix-all}
\setlength{\tabcolsep}{4pt}
\begin{tabular}{@{}lrr rrrrrr@{}}
\toprule
Seed & Stage & Age & S0 & S1 & S2 & S3 & S4 & S5 \\
\midrule
1 & 512 & 16 & +0.00000 & +0.00264 & +0.00760 & -0.00328 & -0.00151 & +0.02843 \\
1 & 512 & 64 & +0.00000 & +0.00520 & +0.00520 & -0.00328 & +0.00751 & +0.02843 \\
1 & 2048 & 16 & +0.00000 & +0.00322 & -0.00173 & -0.00531 & -0.00231 & +0.03245 \\
1 & 2048 & 64 & +0.00000 & +0.00259 & +0.00347 & -0.00531 & -0.00493 & +0.03245 \\
2 & 512 & 16 & +0.00000 & -0.00052 & -0.00382 & -0.00057 & +0.00818 & +0.02021 \\
2 & 512 & 64 & +0.00000 & +0.00010 & +0.00586 & -0.00057 & +0.00330 & +0.02021 \\
2 & 2048 & 16 & +0.00000 & +0.00923 & +0.01047 & +0.00213 & -0.00200 & +0.03785 \\
2 & 2048 & 64 & +0.00000 & +0.00327 & +0.00689 & +0.00213 & +0.00506 & +0.03785 \\
\bottomrule
\end{tabular}
\end{table}

\paragraph{Complete matrix and nonmonotonicity.}
Table~\ref{tab:application-matrix-all} contains
every tested cell. S3 and S5 have four distinct seed--stage
interventions each because their selected tensors do not depend on $d$.
At zero $m$, S3 improves on S4 in 7/8 age rows, but seed 2 at step 2048,
age 16 reverses the comparison: $+0.00213$ versus $-0.00200$.
Age 64 also improves over age 16 for S4 in two of four seed--stage pairs.
Thus the results favor retaining useful second-moment history without making
temporal proximity a monotone quality rule. Retaining old $m$ in S1 instead
of zeroing it in S4 wins four age rows and loses four: the preferred
first-moment action varies with the recovery state.

\subsubsection{Durable inventories, fault schedules, and byte accounting}

\paragraph{Saved tensor allocation.}
All policies start from the same complete step-2048 anchor. Their subsequent
publication intervals in committed logical updates are:
\begin{center}
\small
\begin{tabular}{@{}llll@{}}
\toprule
Policy & Parameter/core & First moment & Second moment \\
\midrule
S0 & \multicolumn{3}{l}{Complete atomic state every 48 updates} \\
S1 & 24 & 96 & 96 \\
S2 & 40 & 80 & 40 \\
S3 & 32 & omitted; reset on recovery & 32 \\
S4 & 24 & omitted; reset on recovery & 48 \\
S5 & 16 & omitted; reset on recovery & omitted; reset on recovery \\
\bottomrule
\end{tabular}
\end{center}
Each schedule plans 30 parameter-sized tensor writes over 480 uninterrupted
updates, excluding the common anchor. The parameter/core payload also preserves
the optimizer clock, parameter groups and name mapping, scheduler, RNG, and
next data position. Omitting a moment never resets the Adam clock.
Unlike the controlled matrix, E2E recovery loads the latest durable parameter
version, so its actual moment ages and replay costs are determined by the
publication schedule and fault history rather than fixed at 16 or 64.

\paragraph{Publication, reclamation, and recovery.}
All jointly due components are serialized, file-synchronized, and renamed
before one atomic HEAD manifest publishes the transaction. The loader checks
lineage, parameter schema, optimizer-group identity, payload sizes, and hashes,
then reads only those durable files and constructs zero tensors for missing
moments using the parameter shapes.
The newest two versions per required component are retained. Once all required
component heads exist, a lightweight policy can retire the common full anchor.
Only obsolete experiment-owned blobs are reclaimed, after durable replacement,
while the append-only version ledger remains. Peak bytes are measured before
reclamation. Byte counters cover serialized checkpoint blobs, including their
in-file metadata and buffers; separate JSON manifests, operational logs, and physical
filesystem allocation are not counted. GiB denotes $2^{30}$ bytes.

The single fault occurs after committed call 239; repeated faults occur after
119, 239, and 359. Each is consumed once even if loading rolls back logical
progress. The worker is actually killed and replaced by a fresh disk-only
process. Runs stop at 480 net logical updates or 768 actual updates, whichever
comes first; all 36 attain logical step 2528 within this cap. Every policy's
initial full-anchor write and load are charged. The 12 fault-free controls
have identical terminal states within each seed, and all four interrupted S0
terminal states exactly match their corresponding fault-free reference.

\begin{table}[t]
\centering\small
\caption{Every interrupted policy: endpoint excess NLL relative to fault-free FULL at logical step 2528. Columns 1/2 denote initialization seeds. Peak/read columns use repeated faults and include the common full anchor.}
\label{tab:application-all-e2e}
\setlength{\tabcolsep}{4pt}
\begin{tabular}{@{}lrrrrrr@{}}
\toprule
Policy & Single 1 & Single 2 & Repeated 1 & Repeated 2 & Peak GiB & Read GiB \\
\midrule
S0 & +0.00000 & +0.00000 & +0.00000 & +0.00000 & 33.92 & 45.23 \\
S1 & +0.01930 & +0.01048 & +0.01134 & +0.00830 & 33.92 & 45.23 \\
S2 & +0.00480 & +0.01062 & +0.00480 & +0.01062 & 33.92 & 45.23 \\
S3 & -0.00211 & +0.00159 & -0.00501 & +0.00312 & 22.62 & 33.92 \\
S4 & +0.00460 & +0.00565 & -0.01300 & -0.00536 & 22.62 & 33.92 \\
S5 & +0.01285 & +0.01660 & +0.05409 & +0.05507 & 15.08 & 22.62 \\
\bottomrule
\end{tabular}
\end{table}

\paragraph{Quality and costs are reported jointly.}
Table~\ref{tab:application-all-e2e} includes all policies for one and repeated
faults; Figure~\ref{fig:application-all-faults} includes every trajectory.
S3's single-fault endpoint differences are $-0.00211$ and $+0.00159$; repeated
faults yield $-0.00501$ and $+0.00312$. S5 trades still lower storage
for consistently larger interrupted endpoint loss. S0 repeats 47/71 updates
under single/repeated faults; S3 repeats 15/71. Actual publication
totals, not planned rates, yield the near-equal written payload range
$124.3855$--$124.3871$ GiB across all 36 runs.

\fullfigure{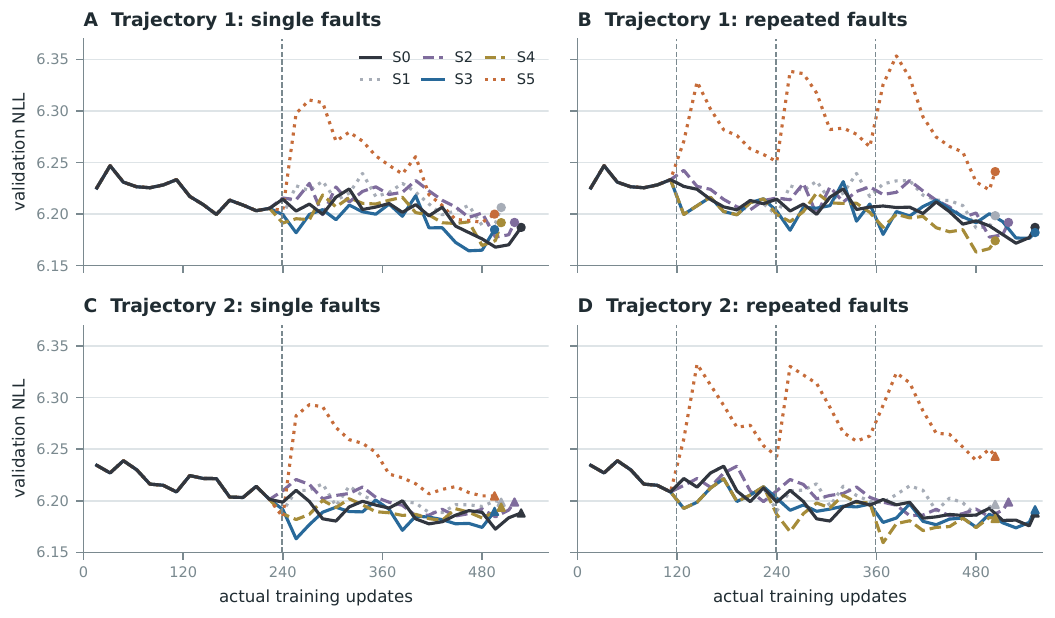}{
\textbf{Recovery policies under single and repeated faults.}
Rows are initialization seeds; columns are single and repeated faults.
All axes use the same scales, and horizontal time is actual committed training
updates, not wall-clock time or net logical progress. Vertical dashed lines
mark the fixed fault calls. The six no-fault curves coincide exactly and
are omitted here. Endpoints are separately marked and all attain logical
step 2528.}
{fig:application-all-faults}

\subsubsection{Quality targets and measured recovery time}
\label{app:application-timing}

\paragraph{Time-to-quality criterion.}
For each seed, the target equals the mean NLL of the final three S0 no-fault
checks plus $0.001$. Time to quality requires three consecutive qualifying
checks strictly after the last fault. If the no-fault baseline cannot meet
that criterion within its observed horizon, the whole seed's time-to-quality
comparison is unavailable. The targets are $6.17765269$ and
$6.18280103$. Seed 1's baseline attains the criterion; seed 2's longest baseline
streak has only two checks, so all its TTQ entries remain unavailable.
For seed 1, only S0/S3 attain the single-fault target, and only S4 attains it
under repeated faults. Other runs are right-censored at their last actual
observation.

\newpage
\paragraph{Quality at fixed time budgets.}
Operational time sums training, snapshot/state copying, durable publication
and hashing/reclamation, and each loader's spawn-to-ready cost. Evaluation
and common experimental anchor preparation are reported separately. Time
budgets are $0.5/1/1.5$ times that seed's S0 no-fault operational endpoint:
$1325.99$ and $1216.47$ seconds at the $1\times$ level. We use the last
evaluation within a cap, retaining both its NLL and logical progress
(Table~\ref{tab:application-fixed-budget}). All $1.5\times$ caps exceed the
observed run endpoints, so their entries retain the endpoint and explicitly
flag that fact.

\begin{table}[!htbp]
\centering\small
\caption{Repeated faults at a time budget equal to each seed's fault-free S0 operational endpoint. We use the last observed evaluation within the budget; progress is net logical updates.}
\label{tab:application-fixed-budget}
\setlength{\tabcolsep}{4pt}
\begin{tabular}{@{}lrrrr@{}}
\toprule
Policy & NLL, seed 1 & Progress 1 & NLL, seed 2 & Progress 2 \\
\midrule
S0 & 6.21178 & 361 & 6.19855 & 329 \\
S1 & 6.23237 & 377 & 6.21454 & 377 \\
S2 & 6.21338 & 393 & 6.19859 & 329 \\
S3 & 6.20035 & 425 & 6.18226 & 377 \\
S4 & 6.19626 & 377 & 6.19792 & 329 \\
S5 & 6.29437 & 393 & 6.31442 & 377 \\
\bottomrule
\end{tabular}
\end{table}

\begin{table}[!htbp]
\centering\small
\caption{All 36 runs: replay updates, operational time, actual written bytes, and time-to-quality status. Timing components and the quality threshold are defined in the text.}
\label{tab:application-timing}
\setlength{\tabcolsep}{4pt}
\begin{tabular}{@{}lllr r r l@{}}
\toprule
Policy & Seed & Faults & Replay & Op. s & Written GiB & TTQ \\
\midrule
S0 & 1 & none & 0 & 1326.0 & 124.3855 & attained \\
S0 & 1 & single & 47 & 1355.3 & 124.3855 & attained \\
S0 & 1 & repeated & 71 & 1639.3 & 124.3855 & censored \\
S0 & 2 & none & 0 & 1216.5 & 124.3855 & unavailable \\
S0 & 2 & single & 47 & 1362.9 & 124.3855 & unavailable \\
S0 & 2 & repeated & 71 & 1584.4 & 124.3855 & unavailable \\
S1 & 1 & none & 0 & 1066.3 & 124.3863 & attained \\
S1 & 1 & single & 23 & 1218.5 & 124.3863 & censored \\
S1 & 1 & repeated & 23 & 1552.9 & 124.3863 & censored \\
S1 & 2 & none & 0 & 1229.1 & 124.3863 & unavailable \\
S1 & 2 & single & 23 & 1309.3 & 124.3863 & unavailable \\
S1 & 2 & repeated & 23 & 1401.4 & 124.3863 & unavailable \\
S2 & 1 & none & 0 & 1058.0 & 124.3856 & attained \\
S2 & 1 & single & 39 & 1356.7 & 124.3856 & censored \\
S2 & 1 & repeated & 39 & 1546.2 & 124.3856 & censored \\
S2 & 2 & none & 0 & 1122.7 & 124.3856 & unavailable \\
S2 & 2 & single & 39 & 1316.5 & 124.3856 & unavailable \\
S2 & 2 & repeated & 39 & 1543.4 & 124.3856 & unavailable \\
S3 & 1 & none & 0 & 1062.5 & 124.3859 & attained \\
S3 & 1 & single & 15 & 1152.4 & 124.3859 & attained \\
S3 & 1 & repeated & 71 & 1428.9 & 124.3859 & censored \\
S3 & 2 & none & 0 & 1015.8 & 124.3859 & unavailable \\
S3 & 2 & single & 15 & 1301.3 & 124.3859 & unavailable \\
S3 & 2 & repeated & 71 & 1403.1 & 124.3859 & unavailable \\
S4 & 1 & none & 0 & 976.6 & 124.3863 & attained \\
S4 & 1 & single & 23 & 1320.8 & 124.3863 & censored \\
S4 & 1 & repeated & 23 & 1556.3 & 124.3863 & attained \\
S4 & 2 & none & 0 & 1116.7 & 124.3863 & unavailable \\
S4 & 2 & single & 23 & 1313.6 & 124.3863 & unavailable \\
S4 & 2 & repeated & 23 & 1510.9 & 124.3863 & unavailable \\
S5 & 1 & none & 0 & 1361.5 & 124.3871 & attained \\
S5 & 1 & single & 15 & 1143.4 & 124.3871 & censored \\
S5 & 1 & repeated & 23 & 1534.4 & 124.3871 & censored \\
S5 & 2 & none & 0 & 1031.3 & 124.3871 & unavailable \\
S5 & 2 & single & 15 & 1183.8 & 124.3871 & unavailable \\
S5 & 2 & repeated & 23 & 1412.8 & 124.3871 & unavailable \\
\bottomrule
\end{tabular}
\end{table}

\paragraph{Timing conditions.}
The host is shared and its resource occupancy varies across runs; the page
cache is retained. Full snapshots additionally compute a model/optimizer/RNG
state witness inside the timed path, while partial snapshots omit this
operation. Both paths hash the published payload. Table~\ref{tab:application-timing}
reports the observed operational costs, including these differences.

\FloatBarrier

\begin{table}[!htbp]
\centering\small
\caption{Repeated-fault recovery at 480 net logical updates on the original 48 sequences. Signed endpoint differences are relative to fault-free FULL. Peak inventory and cumulative loaded-file payload include the common anchor and agree across seeds at the shown precision. All six policies appear in Appendix~\ref{app:application}.}
\label{tab:application-cost}
\setlength{\tabcolsep}{4pt}
\begin{tabular}{@{}lrrrr@{}}
\toprule
Policy & $\Delta L$, seed 1 & $\Delta L$, seed 2 & Peak GiB & Read GiB \\
\midrule
S0 & +0.0000 & +0.0000 & 33.92 & 45.23 \\
S3 & -0.0050 & +0.0031 & 22.62 & 33.92 \\
S4 & -0.0130 & -0.0054 & 22.62 & 33.92 \\
S5 & +0.0541 & +0.0551 & 15.08 & 22.62 \\
\bottomrule
\end{tabular}
\end{table}

\FloatBarrier
\subsection{Fresh-Document Reevaluation of Repeated-Fault Terminals}
\label{app:fresh-holdout}

We reevaluate the eight S0/S3/S4/S5 terminals at logical step 2528 from
the two fresh-initialization Pythia trajectories. The original 48-sequence
NLLs reproduce exactly. The new evaluation uses 2,048 canonical documents,
the original Pythia tokenizer, one 256-token window per document
(522,240 targets), and the same paired-document bootstrap convention.
It evaluates the existing terminals and shares 448 canonical documents
with the OLMo evaluation set; the two studies are reported separately.

\begin{table}[!htbp]
\centering
\caption{Fresh-document terminal-only reevaluation (2,048 documents): policy minus FULL NLL in nats/token and paired-document intervals.}
\label{tab:fresh-holdout}
\small
\setlength{\tabcolsep}{4pt}
\begin{tabular}{@{}llrr@{}}
\toprule
Seed & Policy & Mean & 95\% interval \\
\midrule
2026091001 & S0 & $+0.000000$ & $[+0.000000,+0.000000]$ \\
2026091001 & S3 & $+0.000605$ & $[-0.001476,+0.002548]$ \\
2026091001 & S4 & $-0.006656$ & $[-0.008523,-0.004747]$ \\
2026091001 & S5 & $+0.062811$ & $[+0.060539,+0.064972]$ \\
2026091002 & S0 & $+0.000000$ & $[+0.000000,+0.000000]$ \\
2026091002 & S3 & $-0.001504$ & $[-0.003514,+0.000528]$ \\
2026091002 & S4 & $-0.004429$ & $[-0.006556,-0.002239]$ \\
2026091002 & S5 & $+0.050402$ & $[+0.048139,+0.052624]$ \\
\bottomrule
\end{tabular}
\end{table}

S3's first interval has an upper endpoint above $+0.001$, while its second
straddles zero. S4 has negative mean differences for both seeds, and S5
has large positive differences. These results complement the original
trajectory measurements with wider document coverage. Time-to-quality
statistics continue to use the original evaluator and threshold.

\FloatBarrier
\subsection{Recovery from Durable Files and Crash-Phase Sensitivity}
\label{app:system-details}

\paragraph{Component sources.}
The 70M disk-recovery experiment tests how durable file selection affects
moment pairing. The 1B application in Appendix~\ref{app:application}
then measures selective saving and checkpoint costs.
Source-order comparisons require components to agree on the first three
fields of the provenance tuple
\begin{equation}
 (\text{lineage id},\ \text{optimizer-config hash},\
 \text{parameter/shard-manifest id},\ \text{source step}).
 \label{eq:provenance-tuple}
\end{equation}
If identity validation or admissible source selection fails, the loader uses
an atomic/common fallback.

\fullfigure{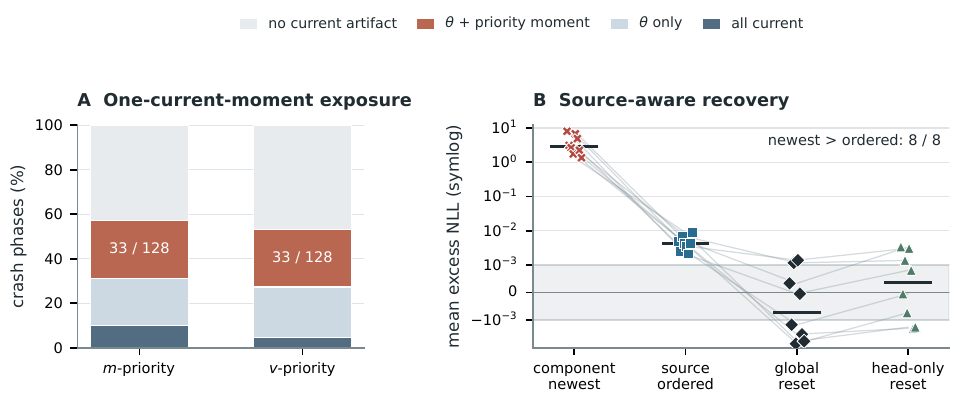}{
\textbf{Actual disk recovery preserves the controlled compatibility effect.}
(A) In 256 real kills, each schedule exposes current weights plus its priority
moment in 33/128 phases. (B) Across two trajectories with four checkpoints each,
component-newest is separated by orders of magnitude from ordered and reset
actions; lines connect actions within a stage and black bars mark medians.
The symmetric-log axis has a $0.001$-nat linear region.
Disk-only recovery reproduces all 56 matching parent continuations.}
{fig:random-crash}

\paragraph{Durability path.}
The writer uses real PyTorch serialization followed by file \texttt{fsync},
atomic rename, and directory \texttt{fsync}.  Parameters and each moment
component have independently published version metadata; a global-atomic
control publishes a manifest only after all current components are durable.
The crash controller chooses one of 128 fixed phase fractions for a 16-update
publication window, observes the phase witness, and sends
\texttt{SIGKILL}.  A new process scans only durable artifacts and records the
selected inventory.  Schedule fractions are paired, so write order is the only
designed difference between the $m$- and $v$-priority executions.

\paragraph{Observed inventory and a same-population metric.}
Inventory prevalence is measured directly from 256 crash executions.
Conditional risk maps these inventories to the measured 70M responses
for phases where current parameters are durable.  To compare risk
and lost progress over the same population, we also report
\begin{equation}
 \bar R(\pi)=\sum_{u\in\mathcal U}p(u)
 R\!\left(\pi(I_u)\right),
 \label{eq:same-pop-risk}
\end{equation}
where $I_u$ is the crash-visible inventory at phase $u$, $p(u)=1/128$ for the
primary analysis, and branches without a mapped mismatch contribute zero
mismatch risk.  Table~\ref{tab:system-map} reports both risk views and computes
lost progress over the same 128 phases.

\begin{table}[h]
\caption{Primary random-crash mapping.  Both priority schedules contain 33/128
current-$\theta$/priority-moment inventories.  ``All-phase risk'' and lost
updates use the same uniform population.}
\label{tab:system-map}
\centering
\small
\begin{tabular}{@{}llrrr@{}}
\toprule
Schedule & Loader & Cond. risk & All-phase risk & Lost upd. \\
\midrule
$m$-priority & component-newest & 1.406711 & 0.802265 & 6.875 \\
$m$-priority & source-ordered    & 0.002082 & 0.001188 & 6.875 \\
$m$-priority & atomic/common     & 0        & 0        & 14.375 \\
$v$-priority & component-newest & 0.001867 & 0.000992 & 7.500 \\
$v$-priority & source-ordered    & 0.001867 & 0.000992 & 7.500 \\
$v$-priority & atomic/common     & 0        & 0        & 15.250 \\
\bottomrule
\end{tabular}
\end{table}

Within one verified provenance lineage, the source-ordered action is
\begin{equation}
 \mathcal R(m_{t_m},v_{t_v})=
 \begin{cases}
  (m_{t_m},v_{t_v}), & t_m\le t_v,\\
  (m_{s^\star},v_{t_v}),\quad
  s^\star=\max\{s\in\mathcal M:s\le t_v\}, & t_m>t_v,
 \end{cases}
 \label{eq:source-loader}
\end{equation}
where $\mathcal M$ is the durable set of compatible first-moment versions.
If no such version exists, or the lineage/config/manifest fields differ, the
loader uses an atomic/common fallback.

\paragraph{Recovery from durable state.}
The closure protocol materializes eight inventories spanning two training
trajectories and four checkpoints each.  Two actual process kills are used
per inventory. Each continuation starts in a fresh process and loads only
durable state. State identity, future batches, and evaluation are checked
against the paired reference. The full matrix contains 72 branches: two FULL repeats, a disk-copy
sham, component-newest and source-ordered actions for both priority directions,
and global/head-reset actions for the high-risk direction. All 56
parent-equivalent branches reproduce the parent curve and risk with zero error.
Each selected moment-payload pair is 534.1 MiB; the median combined read,
hash, and deserialization time on this host is 0.764 seconds for source-ordered
branches.

\begin{table}[h]
\caption{End-to-end recovery actions on the high-risk $m$-newer inventory.
Rows summarize the eight checkpoints.  Positive-part and
catastrophic counts use thresholds $0.001$ and $0.01$, respectively.}
\label{tab:e2e-actions}
\centering
\small
\begin{tabular}{@{}lrrrrr@{}}
\toprule
Action & Median & Mean & Endpoint med. & $>{}.001$ & $>{}.01$ \\
\midrule
component-newest & 2.866482 & 3.833457 & 0.690657 & 8/8 & 8/8 \\
source-ordered   & 0.004251 & 0.004683 & 0.001317 & 8/8 & 0/8 \\
global $m$ reset & $-0.000714$ & $-0.001288$ & 0.003786 & 2/8 & 0/8 \\
head-only $m$ reset & 0.000380 & 0.000560 & 0.002038 & 3/8 & 0/8 \\
\bottomrule
\end{tabular}
\end{table}

The paired component-newest minus source-ordered mean is 3.860744 on one
trajectory and 3.796804 on the other.  Global and head reset are slightly below source
ordering in integrated risk (median differences
$-0.005206$ and $-0.003768$). Negative signed risk denotes lower measured
NLL than the paired FULL branch.

\paragraph{Relation to recovery interfaces.}
ByteCheckpoint and DeepSpeed Universal Checkpointing support consistent
distributed state reconstruction \citep{wan2025bytecheckpoint,lian2025ucp}.
Here, component-newest selection exposes the effect of combining different
moment sources, while source-ordered selection enforces history coverage.

\paragraph{Phase-prior and environment sensitivity.}
We recompute the inventory map over the same eight 70M environments using
three crash-phase priors:
here $u$ is the fraction of the persistence schedule elapsed at the crash,
and $\mathcal U$ contains the 128 sampled crash phases for that schedule.
\begin{equation}
 p_\lambda(u)=
 \frac{\exp[\lambda(u-\tfrac12)]}
 {\sum_{u'\in\mathcal U}\exp[\lambda(u'-\tfrac12)]},
 \qquad \lambda\in\{-2,0,2\}.
\end{equation}
Effective sample sizes are 96.9, 128, and 93.2. Source ordering
improves \SystemSensitivityComparisons{} environment--prior comparisons; the
median and minimum relative reductions are
\SystemSensitivityMedianReduction{} and
\SystemSensitivityMinimumReduction{}, with zero lost-progress change
(Figure~\ref{fig:boundaries}A--B).

\fullfigure{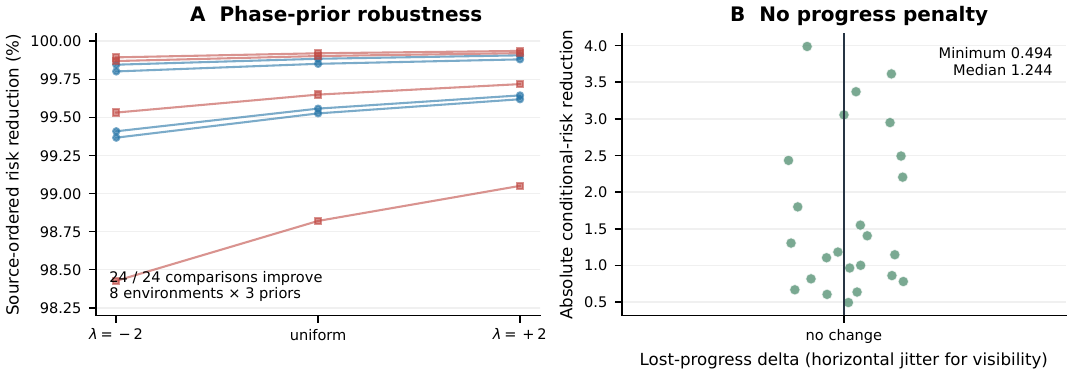}{
\textbf{Source-ordered recovery under different crash-phase priors.}
(A) Source-ordered improvement remains above $98.4\%$ for all eight
functional environments under three crash-phase priors. Lines connect priors
within one environment.
(B) All 24 mappings reduce absolute conditional risk with zero expected
lost-progress change.}{fig:boundaries}

\FloatBarrier

\FloatBarrier
\subsection{Continuation Settings and Recovery Sensitivity}
\label{app:continuation-sensitivity}

\paragraph{Matching the schedule to the continuation batch.}
The continuation experiments use smaller effective batches than the source
pretraining runs to keep the multi-policy comparisons within the available
compute budget. We select the batch--schedule combination using FULL alone,
then hold it fixed across recovery policies. Table~\ref{tab:sensitivity-diagnostics}
shows the diagnostic from the 1B ingredient-1 10k state, entered directly
without the common prefix, and the corresponding 7B 500k state.
At 1B, reducing the scheduler multiplier from $1$ to $0.1$ at batch 4
changes the 128-update NLL movement from $+0.05591$ to $-0.01237$.
Increasing batch to 16 at the original schedule also reduces the rise,
to $+0.01937$. At 7B, the lower rate removes most of the batch-4 rise;
increasing batch to 16 at that rate yields a decreasing NLL.

\begin{table}[!htbp]
\centering
\caption{FULL-only continuation diagnostics: absolute validation NLL (nats/token). $B$ counts 4096-token sequences per update; $\lambda$ multiplies the source scheduler. Each model uses the same evaluation items across conditions and times. The 1B source is ingredient 1; 7B comparisons use the common first 64 sequences. The 7B short runs end at update 64.}
\label{tab:sensitivity-diagnostics}
\small
\setlength{\tabcolsep}{4pt}
\begin{tabular}{@{}llrrrrr@{}}
\toprule
Source & $B/\lambda$ & $N$ & 0 & 32 & 64 & 128 \\
\midrule
1B / 10k & 4 / 1.0 & 512 & 2.746802 & 2.783770 & 2.791749 & 2.802709 \\
1B / 10k & 4 / 0.1 & 512 & 2.746802 & 2.739037 & 2.736567 & 2.734434 \\
1B / 10k & 16 / 1.0 & 512 & 2.746802 & 2.759632 & 2.762992 & 2.766168 \\
7B / 500k & 4 / 1.0 & 64 & 2.271613 & 2.443487 & 2.489929 & -- \\
7B / 500k & 4 / 0.1 & 64 & 2.271613 & 2.273946 & 2.274345 & -- \\
7B / 500k & 16 / 0.1 & 64 & 2.271613 & 2.271163 & 2.270865 & -- \\
\bottomrule
\end{tabular}
\end{table}

The batch effect is also visible at matched input-token budgets.
On the full 512-sequence 7B evaluator, batch 16 at update 16 improves
NLL by $0.00310$ relative to batch 4 at update 64, with both using the
$0.1$ schedule multiplier. Each condition processes 1,048,576 input tokens.
The native 7B scheduler advances by consumed tokens, while the 1B schedule
advances by updates. These diagnostics motivate batch 4 for 1B and batch 16
for 7B, both at multiplier $0.1$, as used in the main recovery comparison.

\paragraph{Recovery with the original learning-rate schedule.}
Table~\ref{tab:sensitivity-original} reports the same recovery policies with
the unscaled source scheduler and effective batch 4. The 1B experiments use
both ingredients at 10k/20k, with a 256-update common prefix at this same
unscaled rate; the 7B experiments start directly from 500k/800k.
Within each setting, the policies share their recovery anchor, data order,
clocks, evaluator, and 512-update horizon. Thus the two settings compare
complete continuation configurations: the 1B prefix follows its respective
schedule, and the 7B effective batch changes from 4 to 16.

REBUILD\_M tracks the broad trajectory of matched FULL under these
reduced-batch continuations with the unscaled source schedule, while saving
one third of the checkpoint payload. With the original schedule,
its four 1B late differences range from $-0.000435$ to $-0.000062$
nats/token. At 7B, the late differences are $-0.010998$ and $+0.003023$,
and the 512-update differences are $+0.002275$ and $+0.000125$.
Figure~\ref{fig:original-schedule} shows how the recovered branches follow
FULL even when the continuation NLL itself rises. The absolute trajectories
show the continuation dynamics; paired differences quantify the additional
effect of state reconstruction under each configuration. Together with the
improving-continuation results in Table~\ref{tab:native-main}, these
measurements show that retaining $v$ gives a practical recovery policy
across both tested batch--schedule settings.

The 1B alternatives also clarify the value of retained history at the
original rate. Reconstructing $v=m^2/C$ reduces the large REBUILD\_V
late excess from $0.0979$--$0.5364$ to $0.00091$--$0.00479$;
retaining the actual $v$ brings recovery still closer to FULL.

\begin{table}[!htbp]
\centering
\caption{Recovery with the unscaled source scheduler ($\lambda=1$, effective batch 4). Entries are differences from matched FULL in $10^{-3}$ nats/token, using all 512 evaluation items. Late means use the same 384/448/512 weighting as the main comparison. Intervals use 2,000 paired document resamples (1B) or within-source sequence resamples (7B). RM, RV, RMV, and VFM denote REBUILD\_M, REBUILD\_V, REBUILD\_MV, and V\_FROM\_M.}
\label{tab:sensitivity-original}
\small
\setlength{\tabcolsep}{4pt}
\begin{tabular}{@{}llrrr@{}}
\toprule
State & Policy & Late & Late 95\% interval & 512 \\
\midrule
1B I1 / 10k & RM & $-0.337$ & $[-0.774,+0.247]$ & $-0.782$ \\
1B I1 / 10k & RV & $+536.377$ & $[+519.712,+552.555]$ & $+502.795$ \\
1B I1 / 10k & VFM & $+4.522$ & $[+3.988,+5.256]$ & $+3.334$ \\
1B I1 / 10k & RMV & $+3.235$ & $[+2.760,+3.796]$ & $+2.657$ \\
1B I1 / 20k & RM & $-0.118$ & $[-0.222,-0.017]$ & $-0.151$ \\
1B I1 / 20k & RV & $+97.907$ & $[+92.572,+103.389]$ & $+92.447$ \\
1B I1 / 20k & VFM & $+0.910$ & $[+0.809,+1.017]$ & $+0.842$ \\
1B I1 / 20k & RMV & $+0.614$ & $[+0.480,+0.751]$ & $+0.541$ \\
1B I2 / 10k & RM & $-0.435$ & $[-0.808,-0.030]$ & $-0.627$ \\
1B I2 / 10k & RV & $+497.361$ & $[+481.431,+513.498]$ & $+461.071$ \\
1B I2 / 10k & VFM & $+4.790$ & $[+4.342,+5.261]$ & $+4.219$ \\
1B I2 / 10k & RMV & $+2.861$ & $[+2.428,+3.344]$ & $+2.463$ \\
1B I2 / 20k & RM & $-0.062$ & $[-0.155,+0.024]$ & $-0.097$ \\
1B I2 / 20k & RV & $+121.414$ & $[+116.360,+127.007]$ & $+112.899$ \\
1B I2 / 20k & VFM & $+1.020$ & $[+0.918,+1.116]$ & $+0.990$ \\
1B I2 / 20k & RMV & $+0.614$ & $[+0.508,+0.714]$ & $+0.590$ \\
7B / 500k & RM & $-10.998$ & $[-14.896,-7.666]$ & $+2.275$ \\
7B / 500k & VFM & $-10.736$ & $[-14.999,-6.330]$ & $+3.986$ \\
7B / 800k & RM & $+3.023$ & $[+1.129,+5.143]$ & $+0.125$ \\
7B / 800k & VFM & $+5.722$ & $[+3.794,+7.988]$ & $-1.946$ \\
\bottomrule
\end{tabular}
\end{table}

\FloatBarrier
\clearpage
\fullfigure{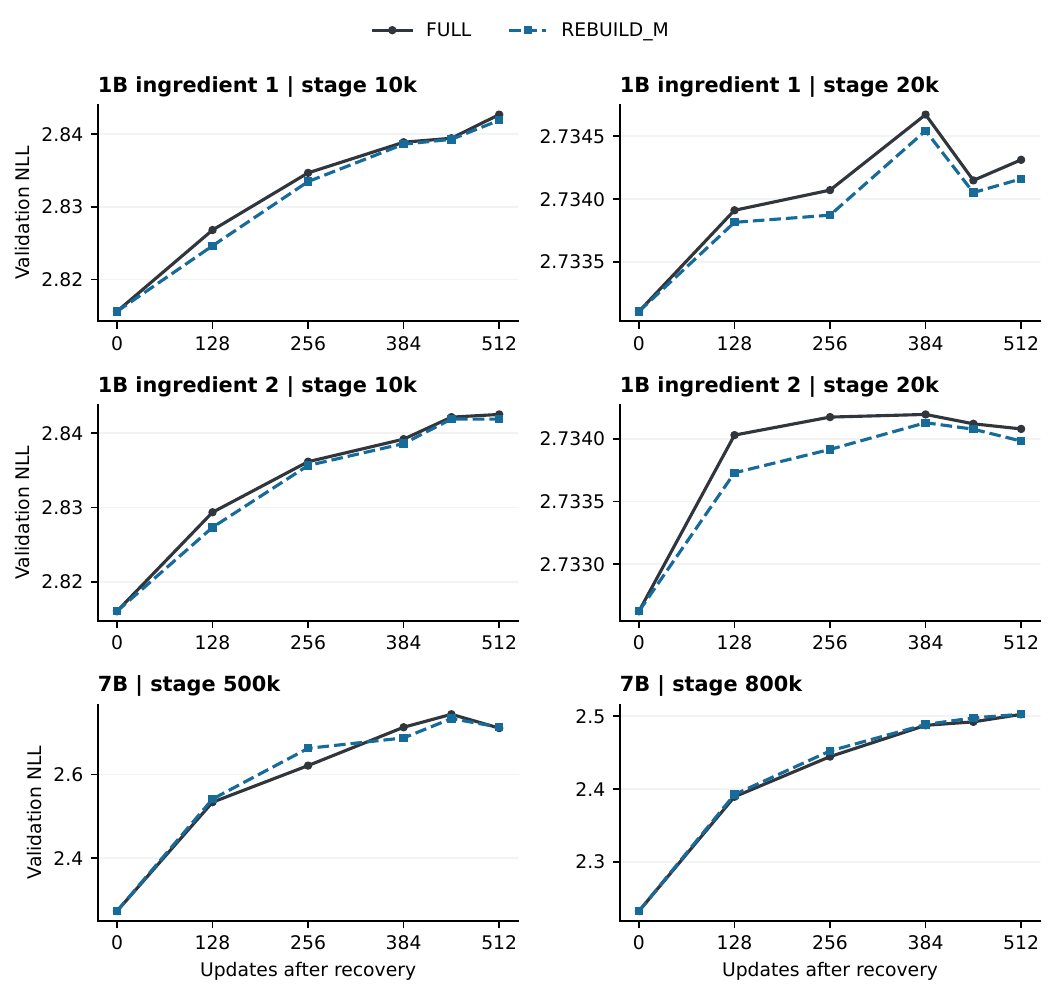}{
\textbf{Selective recovery tracks FULL under the original schedule.}
All panels use effective batch 4 and the unscaled source scheduler.
Solid lines show FULL and dashed lines show REBUILD\_M; every point uses
all 512 evaluation items. Each panel has its own vertical scale to show
within-state trajectories. Table~\ref{tab:sensitivity-original} reports
the paired late and endpoint differences.}{fig:original-schedule}

\FloatBarrier
\clearpage
\subsection{Repeated native recovery and extended continuation}
\label{app:native-repeat-extension}

\paragraph{Sources, fault schedule, and continuation.}
The 1B source is the OLMo-2 ingredient-1 stage-2 step 5,000 checkpoint;
the 7B source is the OLMo-2 stage-1 step 500,000 checkpoint. We retain
the native batch sizes ($512\times4096$ and $1024\times4096$ tokens),
learning-rate schedules, and data cursors, with no added warmup.
All arms undergo scheduled
process kills and fresh disk loads at updates 0, 128, and 256. FULL
restores both moments; REBUILD\_M preserves $v$ and clears $m$;
REBUILD\_MV clears both. The optimizer clock is preserved. After
recovery at update 256, each arm continues for another 256 updates
without another moment reset. In the common window through update 512,
the 1B curves retain their own 384-update
prefixes and show 128 further updates; the 7B curves retain their own
128-update prefixes and show 384 further updates. Prefix reuse is not a
new training replicate.

\paragraph{Matched evaluation.}
Both rows of Figure~\ref{fig:native-repeat-512} use the same 44-sequence
subset at every plotted 1B update and the same ordered 64-sequence
subset at every plotted 7B update. At 7B updates with 512 saved losses,
the plotted 64 are the first 64 sequences in the same frozen evaluation
order. The larger-set comparisons below use the full 352- and
512-sequence sets for 1B and 7B, respectively. We subtract matched
FULL losses by sequence and report the mean signed difference.
The intervals are the 2.5th and 97.5th percentiles of 10,000 paired
bootstrap draws: at 1B, resampling within each of 11 groups of 32
sequences (seed 20260922); at 7B, resampling from the 512 matched
sequence pairs (seed 20260927). The intervals measure evaluation-sample
variation, not variation across training seeds.

\def\NativeRepeatExtensionRows{1B & 512 & 352 & $-0.537$ & $[-0.705, -0.381]$ & $+0.965$ & $[+0.791, +1.139]$ \\
7B & 512 & 512 & $-0.874$ & $[-1.292, -0.501]$ & $+0.620$ & $[+0.280, +0.956]$ \\
}

\begin{table}[!htbp]
\centering\small
\caption{\textbf{Larger-set validation comparisons at the end of
continuation.} Both rows are read at update 512. Values and paired 95\%
intervals are in $10^{-3}$ nats/token
relative to FULL. Positive values indicate higher NLL.}
\label{tab:native-repeat-extension}
\begin{tabular}{@{}lrrr l r l@{}}
\toprule
 & & & \multicolumn{2}{c}{REBUILD\_M} & \multicolumn{2}{c}{REBUILD\_MV} \\
\cmidrule(lr){4-5}\cmidrule(lr){6-7}
Model & Update & Sequences & $\Delta$NLL & 95\% interval & $\Delta$NLL & 95\% interval \\
\midrule
\NativeRepeatExtensionRows
\bottomrule
\end{tabular}
\end{table}

\FloatBarrier
\clearpage
\subsection{Repeated Recovery with a 10,000-Update Gap}
\label{app:pythia-longgap}

\paragraph{Training and first recovery.}
We train the Pythia-1B architecture \citep{biderman2023pythia} from two
random initializations with separately fixed data orders. Training uses
64 blocks of 1,024 tokens per update from four fixed FineWeb shards
\citep{penedo2024fineweb}. AdamW uses $(\beta_1,\beta_2)=(0.9,0.95)$,
$\epsilon=10^{-8}$, weight decay $0.1$, and gradient clipping at norm
$1$. The learning rate reaches $3\times10^{-4}$ at update 1,024 and
stays there. At update 2,048, we branch each run from the same checkpoint
into two disk recoveries: F (\textsc{Full}) restores both moments;
M (\textsc{Rebuild\_M}) clears only $m$. Both preserve the optimizer
clock and use the same subsequent batches and learning rate for
10,000 updates.

\paragraph{Isolating the second reset.}
At update 12,048, we restart each of the two histories in both ways,
yielding FF, FM, MF, and MM. The two letters denote the policies at
the first and second recoveries, respectively. All four runs
continue for 1,024 more updates on the same batches. Within each
history, the two runs start the second recovery at the same weights.
Thus $\mathrm{FM}-\mathrm{FF}$ and $\mathrm{MM}-\mathrm{MF}$, measured
in validation NLL, give the effect of clearing $m$ at the second
recovery after F and M, respectively. Subtracting the former contrast
from the latter isolates how the prior reset changes that effect.
A positive difference means the second reset is less favorable
after a prior reset.

\begin{figure}[H]
\centering
\includegraphics[width=\linewidth]{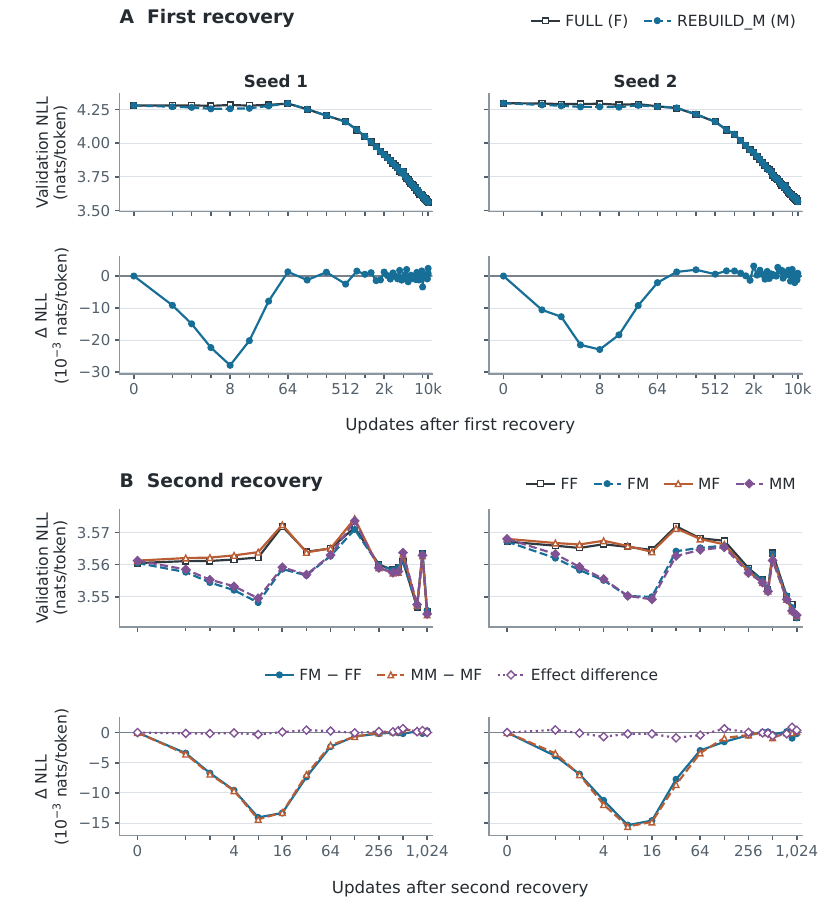}
\caption{\textbf{Both seeds of the Pythia-1B long-gap experiment.}
Each column follows one seed. A shows validation NLL and the M-minus-F
gap during the 10,000 updates after the first recovery. B shows
all four histories after the second recovery and the within-history
effects of clearing $m$. The effect difference is
$(\mathrm{MM}-\mathrm{MF})-(\mathrm{FM}-\mathrm{FF})$.
Markers are measured points. Step axes are linear through update 1
and logarithmic thereafter; all NLL axes are linear.}
\label{fig:pythia-longgap}
\end{figure}

\paragraph{Evaluation.}
We use one fixed 1,024-token window from each of 512 held-out FineWeb
documents at every evaluation. Figure~\ref{fig:pythia-longgap} shows
all 51 evaluation points per long branch and all 16 per final branch.
Table~\ref{tab:pythia-longgap} reports the two seeds separately.
Time means use the trapezoidal rule on the fixed evaluation grids.
We form 95\% percentile intervals with 10,000 paired bootstrap
resamples of held-out documents within each training seed.

\begin{table}[!htbp]
\centering\small
\caption{\textbf{Validation NLL after widely spaced disk recoveries.}
Signed values and paired 95\% intervals are in $10^{-3}$ nats/token.
The first two rows compare M with F over the gap. The remaining rows
compare the effects of the second reset and their difference.}
\label{tab:pythia-longgap}
\begin{tabular}{@{}lrr@{}}
\toprule
Readout & Seed 1 & Seed 2 \\
\midrule
\multicolumn{3}{@{}l}{\textit{Between recoveries}} \\
\quad M minus F, time mean \PythiaGapMeanCells \\
\quad M minus F, at update 10,000 \PythiaGapEndCells \\
\addlinespace
\multicolumn{3}{@{}l}{\textit{After the second recovery}} \\
\quad FM minus FF, time mean \PythiaTailFCells \\
\quad MM minus MF, time mean \PythiaTailMCells \\
\quad Effect difference, time mean \PythiaTailDiffCells \\
\quad Effect difference, at update 1,024 \PythiaTailEndCells \\
\bottomrule
\end{tabular}
\end{table}

\paragraph{Result.}
At the end of the gap, M is within $0.001$ nats/token of F in both
seeds. The second reset slightly lowers time-averaged validation NLL
on both histories. A prior reset makes that reduction a little
smaller in seed 1, with almost no change in seed 2.

\clearpage

\end{document}